%% file: final.tex
\documentclass{article} % For LaTeX2e
\usepackage{iclr2027_conference,times}

\input{math_commands.tex}

\usepackage{hyperref}
\usepackage{url}
\usepackage{amssymb}
\usepackage{amsthm}
\usepackage{subcaption}
\usepackage{enumitem}
\usepackage{tabularx}

\usepackage{algorithm}
\usepackage{algpseudocode}

\usepackage{booktabs}
\usepackage[table]{xcolor}
\usepackage{graphicx}
\usepackage{wrapfig}
\usepackage{multirow}
\usepackage{mathtools}
\usepackage{dashrule}

\usepackage{makecell}

\newcommand{\pemp}{\pi_{\mathrm{emp}}}
\newcommand{\ppool}{\pi_{\mathrm{pool}}}
\newcommand{\ptgt}{\pi_{\mathrm{tgt}}}
\newcommand{\Rtgt}{L_{\mathrm{tgt}}}

\newcommand{\gtgt}{g_{\mathrm{tgt}}}
\newcommand{\gemp}{g_{\mathrm{emp}}}
\newcommand{\ghat}{\widehat g}

\newcommand{\norm}[1]{\left\lVert #1 \right\rVert}
\newcommand{\inner}[2]{\left\langle #1, #2 \right\rangle}

\definecolor{tasamblue}{RGB}{210,228,247}

\newcommand{\rev}[1]{{\color{black}#1}}

\theoremstyle{plain}
\newtheorem{theorem}{Theorem}
\newtheorem{proposition}[theorem]{Proposition}
\newtheorem{lemma}[theorem]{Lemma}
\newtheorem{corollary}[theorem]{Corollary}
\theoremstyle{definition}
\newtheorem{assumption}{Assumption}

\title{FalOTS: Orthogonal Target-Aware SAM for Federated Active Learning Under Global Class Imbalance}

\author{Dinh Phu Tran \hspace{10mm}
Seon Kwon Kim
\hspace{10mm}
Thao Do
\hspace{10mm}
Dam Hoang Phuong
\AND
Minh Son Hoang
\hspace{10mm}
Saad Wazir
\hspace{10mm}
Seungmin Yang
\hspace{10mm}
Daeyoung Kim
\AND
\hspace{30mm} School of Computing, KAIST, Republic of Korea
\AND
\hspace{34mm} Contact: \texttt{phutx2000@kaist.ac.kr}
}

\iclrfinalcopy % Uncomment for camera-ready version, but NOT for submission.
\begin{document}

\maketitle

%%%%%%%%%%%%%%%%%%%%%%%%%%%%%%%%%%%% 0. ABSTRACT %%%%%%%%%%%%%%%%%%%%%%%%%%%%%%%%%%%%
\input{sections/0-abstract}
%%%%%%%%%%%%%%%%%%%%%%%%%%%%%%%%%%%% 0. ABSTRACT %%%%%%%%%%%%%%%%%%%%%%%%%%%%%%%%%%%%

%%%%%%%%%%%%%%%%%%%%%%%%%%%%%%%%%%%% 1. INTRODUCTION %%%%%%%%%%%%%%%%%%%%%%%%%%%%%%%%%%%%
\input{sections/1-intro}
%%%%%%%%%%%%%%%%%%%%%%%%%%%%%%%%%%%% 1. INTRODUCTION %%%%%%%%%%%%%%%%%%%%%%%%%%%%%%%%%%%%

%%%%%%%%%%%%%%%%%%%%%%%%%%%%%%%%%%%% 3. PRELIMINARY %%%%%%%%%%%%%%%%%%%%%%%%%%%%%%%%%%%%
\input{sections/3-preliminary}
%%%%%%%%%%%%%%%%%%%%%%%%%%%%%%%%%%%% 3. PRELIMINARY %%%%%%%%%%%%%%%%%%%%%%%%%%%%%%%%%%%%

%%%%%%%%%%%%%%%%%%%%%%%%%%%%%%%%%%%% 4. METHOD %%%%%%%%%%%%%%%%%%%%%%%%%%%%%%%%%%%%
\input{sections/4-method}
%%%%%%%%%%%%%%%%%%%%%%%%%%%%%%%%%%%% 4. METHOD %%%%%%%%%%%%%%%%%%%%%%%%%%%%%%%%%%%%

%%%%%%%%%%%%%%%%%%%%%%%%%%%%%%%%%%%% 5. ANALYSIS %%%%%%%%%%%%%%%%%%%%%%%%%%%%%%%%%%%%
\input{sections/5-analysis}
%%%%%%%%%%%%%%%%%%%%%%%%%%%%%%%%%%%% 5. ANALYSIS %%%%%%%%%%%%%%%%%%%%%%%%%%%%%%%%%%%%

%%%%%%%%%%%%%%%%%%%%%%%%%%%%%%%%%%%% 6. EXPERIMENT %%%%%%%%%%%%%%%%%%%%%%%%%%%%%%%%%%%%
\input{sections/6-experiment}
%%%%%%%%%%%%%%%%%%%%%%%%%%%%%%%%%%%% 6. EXPERIMENT %%%%%%%%%%%%%%%%%%%%%%%%%%%%%%%%%%%%

%%%%%%%%%%%%%%%%%%%%%%%%%%%%%%%%%%%% 2. RELATED WORK %%%%%%%%%%%%%%%%%%%%%%%%%%%%%%%%%%%%
\input{sections/2-related}
%%%%%%%%%%%%%%%%%%%%%%%%%%%%%%%%%%%% 2. RELATED WORK %%%%%%%%%%%%%%%%%%%%%%%%%%%%%%%%%%%%

%%%%%%%%%%%%%%%%%%%%%%%%%%%%%%%%%%%% 7. CONCLUSION %%%%%%%%%%%%%%%%%%%%%%%%%%%%%%%%%%%%
\input{sections/7-conclusion}
%%%%%%%%%%%%%%%%%%%%%%%%%%%%%%%%%%%% 7. CONCLUSION %%%%%%%%%%%%%%%%%%%%%%%%%%%%%%%%%%%%

\section*{AI use statement}

In this work, we used generative AI tools for language polishing and grammar correction, and we have reviewed all AI-assisted work.
We have not used generative AI tools for generating the core scientific content of this
study. We take responsibility for the final content of this work,
including text, claims, or artifacts produced with the aid of generative AI.

\section*{Ethics statement}

We acknowledge that all datasets used in this work are publicly available and comply with relevant licensing terms. No personally identifiable information (PII) or sensitive data was collected or used.  We believe this technology holds significant potential for beneficial applications. We are committed to the responsible advancement of this field and encourage continued research to establish clear ethical guidelines for deployment.

\section*{Reproducibility statement}

To facilitate reproducibility, we describe the proposed method and its theoretical and experimental settings in the main paper and appendix. Sec.~\ref{sec:method} details the target-aware gradient construction and orthogonal correction, with the client-side update procedure provided in Appx.~\ref{sec:algorithm_appx}. Our implementation builds on the original SAM~\citep{sam}\footnote{\url{https://github.com/google-research/sam}} and FairFAL~\citep{fairfal}\footnote{\url{https://github.com/chenchenzong/FairFAL}} repositories. Appx.~\ref{sec:experiment_appx} describes the benchmark datasets, client partitioning, class-imbalance settings, annotation budgets, model architectures, training hyperparameters, baseline configurations, and computational environment. We also report the implementation details for the SAM-based algorithm baselines, including hyperparameter selection, in Appx. \ref{sec:baseline_imp_appx}.
We report the main experimental results averaged over five random seeds and provide the numerical results underlying the main comparison figure in Appx~\ref{sec:numerical_appx}. For the theoretical results, Appx.~\ref{sec:proof_appx} provides complete proofs of the propositions and the first-order target-risk comparison, while Appx.~\ref{sec:convergence_appx} states the assumptions and proofs for within-phase convergence under exact and stochastic local-gradient updates. We believe that these details enable practitioners to implement our ideas straightforwardly.
We will release our code upon acceptance to support independent reproduction and further research.

\bibliography{iclr2027_conference}
\bibliographystyle{iclr2027_conference}

\appendix

%%%%%%%%%%%%%%%%%%%%%%%%%%%%%%%%%%%% 7. CONCLUSION %%%%%%%%%%%%%%%%%%%%%%%%%%%%%%%%%%%%
\input{sections/appendix}

%%%%%%%%%%%%%%%%%%%%%%%%%%%%%%%%%%%% 7. CONCLUSION %%%%%%%%%%%%%%%%%%%%%%%%%%%%%%%%%%%%

\end{document}

%% file: math_commands.tex
\usepackage{amsmath,amsfonts,bm}

\def\eqref#1{equation~\ref{#1}}
\def\1{\bm{1}}

\DeclareMathAlphabet{\mathsfit}{\encodingdefault}{\sfdefault}{m}{sl}
\SetMathAlphabet{\mathsfit}{bold}{\encodingdefault}{\sfdefault}{bx}{n}

\newcommand{\E}{\mathbb{E}}

\newcommand{\R}{\mathbb{R}}

%% file: sections/0-abstract.tex
\begin{abstract}

Federated active learning (FAL) reduces annotation costs by selectively labeling data distributed across clients. However, under global class imbalance, the class proportions in the aggregate labeled data may differ substantially from those desired for evaluation (target prior), limiting the global model's performance. Existing FAL methods mainly improve sample acquisition, leaving this mismatch insufficiently addressed during local training. Sharpness-aware minimization (SAM) offers a promising foundation for local training by seeking parameters whose loss remains low under nearby perturbations. Yet, its empirical-gradient perturbation does not explicitly account for the mismatch between global labeled and target class priors. To address this limitation, we propose \texttt{FalOTS}, a target-aware SAM optimizer for local training within FAL loop. At each acquisition phase, \texttt{FalOTS} constructs class weights from the ratio between the target prior and current global labeled prior. It computes a target-aware gradient on each labeled mini-batch and adds its normalized orthogonal residual to SAM perturbation. This correction preserves SAM empirical-gradient component while adding a complementary direction.
The subsequent descent step uses the original unweighted loss. Our analysis characterizes the correction's geometric properties and provides sufficient conditions for a lower target risk after one update than SAM. \texttt{FalOTS} improves global model accuracy under limited labeling budgets, outperforming FAL baselines using SGD- and SAM-based optimizers across diverse benchmarks and settings\footnote{Code: \url{https://github.com/PhuTran1005/FalOTS}.}

\end{abstract}

%% file: sections/1-intro.tex
\vspace{-5mm}
\section{Introduction}
\label{sec:intro}
\vspace{-1mm}

In many federated learning (FL) applications, labeled data is scarce~\citep{fedavg}. Federated active learning (FAL) tackles this by allowing clients to select examples worth annotating using acquisition criteria \citep{beluch2018power, badge} from active learning (AL) and to train a shared model on a small fraction of labeled data without centralizing the data ~\citep{kafal, logo}.
% which examples are worth annotating, training a shared model on a small fraction of labeled data, without centralizing it~\citep{kafal, logo}, using acquisition criteria \citep{beluch2018power, badge}
% % like uncertainty~\citep{beluch2018power}, gradient diversity~\citep{badge} 
% in active learning (AL). 
Because labeled data is limited and grows through acquisition phases, FAL relies on both example selection and model training strategies. Yet, prior FAL studies mainly improve acquisition through the choice of query signals and models. In contrast, we focus on local training to enhance generalization rather than acquisition.
To this end, sharpness-aware minimization (SAM)~\citep{sam} offers a useful local training objective by seeking parameters within low-loss neighborhoods to improve model generalization. SAM can be potentially applied to many other domains such as image segmentation \cite{tran2022trans2unet, wazir2026medcagd}, super-resolution \cite{tran2025vsrm, tran2024channel, tran2026sat}, RAG \cite{do2026encomp}.
This motivates us to adapt SAM to the evolving, globally imbalanced labeled sets in FAL problem, a direction that remains largely unexplored.
% SAM has only been used in FL.

% Because the labeled dataset is limited and built through a few queries at a time, the challenge is ensuring generalization from this small set. Sharpness-aware Minimization (SAM)~\citep{sam} serves as a useful tool in this context. Instead of minimizing loss at the current weights, SAM seeks parameters in neighborhoods with uniformly low loss, thereby enabling the model to generalize better to new data. To the best of our knowledge, no study has considered SAM approach for the FAL problem; SAM has only been used in FL so far.
% This principle suggests that a solution robust to its worst-case scenarios will be more effective when applied to unseen data.

SAM studies in FL have focused on a challenge: clients have different data distributions, so a locally computed perturbation may not reflect the aggregate training objective~\citep{fedsam1,fedlesam,fedscar}. Yet, a second obstacle remains in FAL: even when all clients are conceptually combined, the overall labeled dataset can exhibit class imbalance relative to the distribution on which the model is evaluated~\citep{shen2021agnostic}. This global prior mismatch is distinct from client heterogeneity. Client heterogeneity concerns differences among local distributions, while global class imbalance concerns class frequencies in their aggregate. Making clients similar does not resolve this mismatch. Moreover, active acquisition changes the aggregate labeled prior across phases; thus, the distribution used for local training can change even when the target prior remains fixed. 
% Recent findings in FL reinforce our observation: \citet{fedscar} show that absolute flatness correlates minimally with test accuracy. Conversely, the disparity between flatness attained by a particular method and flatness specified by the evaluated objective reveals a robust correlation. Thus, we argue that flatness should be understood as a distribution-dependent property, rather than merely a scalar quantity.

\begin{figure}[t]
\centering
\includegraphics[width=0.8\textwidth]{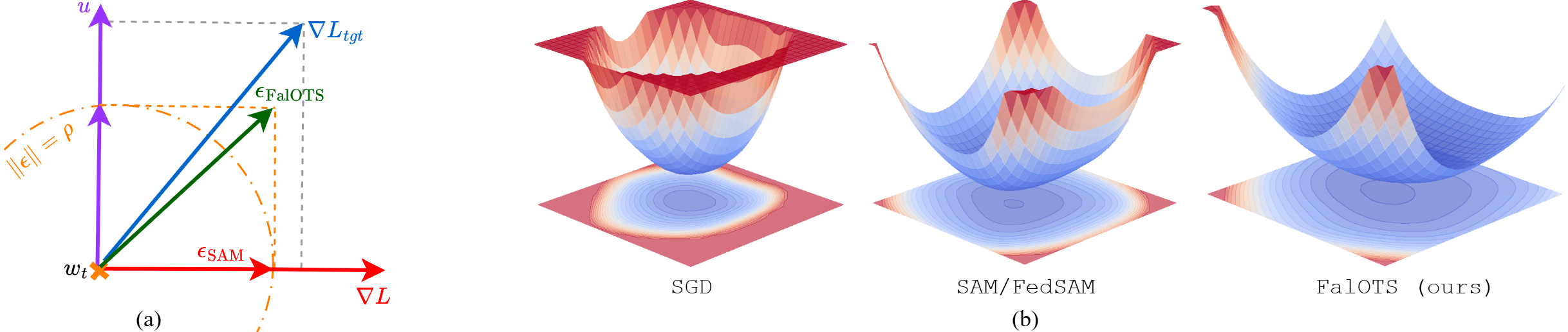}
\vspace{-3mm}
% \caption{a) SAM perturbation $\epsilon_{\mathrm{SAM}}$ lies along the empirical gradient $\nabla L$ for any radius $\rho$. The direction $u$ is the normalized component of the target-weighted gradient orthogonal to $\nabla L$, which cannot be reached by changing $\rho$ alone. \texttt{FalOTS} retains SAM's perturbation and adds this complementary direction: $\epsilon_{\mathrm{\texttt{FalOTS}}}=\epsilon_{\mathrm{SAM}}+\rho u$.
% b) In the plotted CIFAR-10 loss landscapes, SGD's solution lies in the sharpest region, while SAM and \texttt{FalOTS} exhibit progressively flatter surfaces.
% }
\caption{a) For a nonzero empirical gradient $\nabla L$, SAM perturbation $\epsilon_{\mathrm{SAM}}$ lies along that gradient, which can be substantially mismatched with the target-weighted gradient $\nabla L_{tgt}$. When $\nabla L_{tgt}$ has a nonzero orthogonal component, its normalized direction $u$ cannot be reached by changing $\rho$. \texttt{FalOTS} retains $\epsilon_{\mathrm{SAM}}$ and adds this complementary direction: $\epsilon_{\texttt{FalOTS}}=\epsilon_{\mathrm{SAM}}+\rho u$.
b) In the global loss landscapes on CIFAR-10, \texttt{FalOTS} reaches the flattest minimum compared to others.
}
\label{fig:teaser}
\vspace{-3mm}
\end{figure}

This mismatch matters for SAM because its practical perturbation follows the empirical training gradient $\nabla L$, as illustrated in Fig.~\ref{fig:teaser}a. Consequently, frequent classes dominate the loss gradient, causing local SAM perturbations to align with dominant classes rather than the target class mixture. Increasing the perturbation radius scales this empirical perturbation, but cannot recover a target-gradient component. The research question is how to incorporate the current global prior mismatch into local perturbations while retaining SAM empirical-gradient component.

% This is important for SAM in a specific way, as illustrated in Fig. \ref{fig:teaser}a. SAM determines where to apply perturbations by following the gradient of the training loss~\citep{sam}, meaning it probes in the direction indicated by the distribution that loss represents. Under global class imbalance, frequent classes dominate that gradient, and the perturbation reflects sharpness with respect to the training mixture rather than the mixture on which the model will be evaluated. While the radius controls how far the perturbation extends, SAM does not control which distribution it targets.

In this paper, we propose \texttt{FalOTS} (\texttt{F}ederated \texttt{a}ctive \texttt{l}earning with \texttt{O}rthogonal \texttt{T}arget-aware \texttt{S}AM), a local optimizer for FAL under global class imbalance. At each acquisition phase, the server aggregates labeled class counts and broadcasts weights based on the desired target prior. Each client uses these weights to compute a target-aware gradient on the same mini-batch as its empirical gradient. We retain SAM perturbation and add only the normalized orthogonal residual of the target-weighted gradient. The correction is first-order neutral to the empirical loss. When class priors align, the correction vanishes and \texttt{FalOTS} reduces to SAM. By integrating global class information into local optimization, \texttt{FalOTS} requires no changes to FAL acquisition rules or server aggregation algorithms. It consistently outperforms FAL baselines using SGD- and SAM-based optimizers, even under nearly independent and identically distributed (i.i.d.) client partitions where global class imbalance persists. Moreover, \texttt{FalOTS} yields noticeably global flatter loss surfaces (Fig.~\ref{fig:teaser}b).

\vspace{-2mm}
\paragraph{Our main contributions are as follows:}
\begin{enumerate}\itemsep2pt
\item We distinguish global class imbalance from client heterogeneity and address it as a key FAL challenge. We also identify a limitation of empirical SAM perturbations: merely changing their perturbation radius cannot recover an orthogonal target-aware direction (Sec.~\ref{sec:preliminary}).

% and identify a limitation of empirical SAM perturbations: changing their radius cannot recover an orthogonal target-aware direction (Sec.~\ref{sec:preliminary}).
% We tackle one of the most troublesome FAL challenges, i.e., the distributional discrepancies in training and testing caused by global class imbalance. By rethinking current federated SAM-based algorithms, we uncover that these methods mainly focus on the heterogeneous clients issue, which is a distinct aspect compared to global class imbalance (Sec. \ref{sec:preliminary})

\item We propose \texttt{FalOTS} to address the global class imbalance problem in FAL by adding an orthogonal, target-aware correction to SAM perturbation while preserving its first-order training-loss increase (Sec.~\ref{sec:method}). We further isolate its first-order effect relative to SAM and characterize when the one-step target-risk comparison is favorable (Sec.~\ref{sec:analysis}).

% \item We evaluate \texttt{FalOTS} on six benchmarks under heterogeneous and nearly i.i.d. client partitions. Comparisons with FAL and SAM-based baselines show improved global-model accuracy, while ablations examine orthogonality, global imbalance, perturbation magnitude, and correction scope (Sec.~\ref{sec:experiment}).

\item We conduct experiments across eight benchmarks spanning both image and text modalities under severe global class imbalance to show the superior performance of our \texttt{FalOTS} algorithm for FAL and its ability to reduce global sharpness (Sec. \ref{sec:experiment}).

% \item We evaluate \texttt{FalOTS} on six benchmarks under heterogeneous and nearly i.i.d. client partitions. The results show that \texttt{FalOTS} improves global-model predictive performance over FAL methods using SGD- and SAM-based algorithms with limited labeling budgets (Sec. \ref{sec:experiment})
\end{enumerate}

%% file: sections/3-preliminary.tex
\vspace{-1mm}
\section{Revisiting SAM-Based Algorithms}
\label{sec:preliminary}
\vspace{-1mm}

In this section, we formally describe the federated active learning (FAL) setup, review SAM and its variants that alter its perturbation, and outline our observation and motivation.
\vspace{-2mm}
% A detailed related work is in
% Section~\ref{sec:related}.

\subsection{Preliminaries}
\label{sec:pre}

% \paragraph{Federated Active Learning (FAL).}
% In a system with $K$ clients, client $k$ holds a data pool $\mathcal P_k$ and a labeled subset $\mathcal L_k\subseteq\mathcal P_k$, with the number of labeled examples in client $k$ being $n_k=|\mathcal L_k|>0$. The remaining examples $\mathcal P_k\setminus\mathcal L_k$ are unlabeled. The shared model $\theta\in\mathbb R^P$ is trained on labeled data using \texttt{FedAvg}~\citep{fedavg}, with the aggregate empirical objective in Eq. \ref{eq:fal-objective}.
% Unlike FL with a fixed labeled set, FAL periodically selects examples for annotation. The resulting training phases are indexed by labeled budget $b=\sum_k|\mathcal L_k|/\sum_k|\mathcal P_k|$. In each phase, $\mathcal L_k$ is fixed while $T$ communication rounds are executed; acquisition then expands them for the next phase.
% \begin{equation}
% L(\theta)=\sum\nolimits_{k=1}^{K}q_k L_k(\theta),
% \qquad q_k=n_k /\sum_j n_j,
% \qquad L_k(\theta)=\frac{1}{n_k}\sum\nolimits_{(x,y)\in\mathcal L_k}\ell(\theta;x,y).
% \label{eq:fal-objective}
% \vspace{-2mm}
% \end{equation}

\paragraph{Federated Active Learning (FAL).}
Consider a system with $K$ clients, each holding a data pool $\mathcal P_k$ and a labeled subset $\mathcal L_k\subseteq\mathcal P_k$, with $n_k=|\mathcal L_k|>0$ labeled examples. Clients collaboratively train a shared model $\theta\in\mathbb R^P$ without centralizing raw data using the aggregate empirical objective in Eq. \ref{eq:fal-objective}.
FAL alternates between training and acquisition. Each training phase comprises $T$ communication rounds on fixed labeled sets: in each round, the server distributes the current global model, clients perform local updates, and the server aggregates their updates. At an acquisition step, clients select examples from the unlabeled remainder $\mathcal U_k=\mathcal P_k\setminus\mathcal L_k$ for annotation, expanding the labeled sets for the next training phase. Communication rounds update the model, while acquisition steps expand the training data. We index training phases by the labeled fraction $b=\sum_k|\mathcal L_k|/\sum_k|\mathcal P_k|$.
\begin{equation}
L(\theta)=\sum\nolimits_{k=1}^{K}q_k L_k(\theta),
\qquad q_k=n_k /\sum_j n_j,
\qquad L_k(\theta)=\frac{1}{n_k}\sum\nolimits_{(x,y)\in\mathcal L_k}\ell(\theta;x,y).
\label{eq:fal-objective}
\vspace{-4mm}
\end{equation}

\begin{table}[t]
\caption{Overview of SAM-based algorithms. \emph{Client}: explicit correction of local-global perturbation mismatch; \emph{Class}: class-dependent treatment; \emph{Target}: \rev{takes an explicit target prior $\ptgt$ as input and shapes the perturbation by $\ptgt/\pemp$ ($\triangle$: implicit uniform target via class-frequency weights, no configurable $\ptgt$).}
% The federated family's ``global'' perturbation is global over \emph{clients};
% it targets $\nabla L$, which is exactly $\hat g$. Only
% \texttt{FalOTS} carries a target prior. 
$\theta^{\mathrm{old}}$ is global model of previous round, while $L_{\mathrm{tail}}$ is loss on tail classes.
% Other notations are provided in Appx. \ref{sec:notation_appx}
}
\vspace{-4mm}
\label{tab:sam-overview}
\begin{center}
\scalebox{0.65}{%
\begin{tabular}{lllccc}
\toprule
Category & Method & Perturbation direction & Client & Class & Target \\
\midrule
\multirow{4}{*}{Federated} 
& \texttt{FedSAM}~\citep{fedsam1, fedsam2}    & $\rho\,\nabla L_k/\norm{\nabla L_k}$ (local)         & $\times$ & $\times$ & $\times$ \\
& \texttt{FedLESAM}~\citep{fedlesam} & $\rho(\theta^{\mathrm{old}}\!-\!\theta)/\norm{\theta^{\mathrm{old}}\!-\!\theta}$ & \checkmark & $\times$ & $\times$ \\
& \texttt{FedGMT}~\citep{fedgmt} & global-trajectory guidance (EMA) & \checkmark & $\times$ & $\times$ \\
& \texttt{FedScar}~\citep{fedscar} & historical geometric-bias correction & \checkmark & $\times$ & $\times$ \\
\midrule
\multirow{2}{*}{Class-aware} 
& \texttt{ImbSAM}~\citep{imbsam} & $\rho\,\nabla L_{\mathrm{tail}}/\norm{\nabla L_{\mathrm{tail}}}$ & $\times$ & \checkmark & \rev{$\triangle$} \\
% & \texttt{CC-SAM}~\citep{ccsam}  & class-conditional perturbations                   & $\times$ & \checkmark & $\times$ \\
& \texttt{Focal-SAM}~\citep{focalsam} & class-weighted sharpness                           & $\times$ & \checkmark & \rev{$\triangle$} \\
\midrule
\rowcolor{tasamblue}
FAL & \texttt{FalOTS} (ours)              & $\rho\,\hat g + \rho\,u$, \ $u\perp\hat g$   & $\times$ & \checkmark & \checkmark \\
\bottomrule
\end{tabular}%
}
\end{center}
\vspace{-4mm}
\end{table}

% \paragraph{Class Priors.} A class prior is a distribution over $C$ labels. Let $\pi_k$ be the prior of client $k$'s labeled set, $\ppool$ the prior of the pooled data $\bigcup_k\mathcal P_k$, and $\ptgt$ the desired evaluation prior. The aggregate labeled prior is $\pemp(y)=\sum_kq_k\pi_k(y)$. These quantities serve different roles: $\ppool$ describes the available data, $\pemp$ describes the labels acquired so far, and $\ptgt$ specifies the target class mixture. We use $\ppool$ for the experimental data distribution; computing \texttt{FalOTS} weights requires only the current labeled counts and $\ptgt$.
% The empirical loss $L$ averages over the labeled data, whereas the target surrogate risk is $\Rtgt(\theta)=\mathbb E_{(x,y)\sim P_{\mathrm{tgt}}}\ell(\theta;x,y)$, where $P_{\mathrm{tgt}}$ specifies both the prior and class-conditionals. A uniform $\ptgt$ assigns equal importance to each class. Class-balanced accuracy equals ordinary accuracy when the test class frequencies are uniform.
% % ; the surrogate risk itself is distinct from either accuracy metric.
% The client partition controls heterogeneity, acquisition changes $\pemp$, and the evaluation objective determines $\ptgt$. Thus, nearly identical client priors can coexist with a global labeled-target mismatch.

\paragraph{Class Priors.}
A class prior is a distribution over $C$ labels. Let $\pi_k$ be the client $k$'s labeled set prior, $\ppool$ the prior of the full pooled data $\bigcup_k\mathcal P_k$, and $\ptgt$ the desired evaluation prior. The aggregate labeled prior is $\pemp(y)=\sum_kq_k\pi_k(y)$. These serve different roles: $\ppool$ defines the fixed available data, $\pemp$ defines the labels acquired so far, and $\ptgt$ specifies the target class mixture. We use $\ppool$ for the experimental data distribution; computing \texttt{FalOTS} weights needs only current labeled class counts and $\ptgt$, without access to labels of unqueried examples.
The empirical loss $L$ averages over the labeled data, while the target surrogate risk is $\Rtgt(\theta)=\mathbb E_{(x,y)\sim P_{\mathrm{tgt}}}\ell(\theta;x,y)$, where $P_{\mathrm{tgt}}$ specifies both target prior and class-conditionals. A uniform $\ptgt$ assigns equal importance to each class. Class-balanced accuracy equals ordinary accuracy when test class frequencies are uniform.
The client partition controls heterogeneity, acquisition changes $\pemp$, and the evaluation objective defines $\ptgt$. Thus, nearly identical client priors can coexist with a global labeled-target mismatch.

% We define
% $\pi_k$ as the class prior for the labeled set of client $k$:
% \begin{equation}
% \underbrace{\pi_k}_{\text{local labeled prior}},
% \qquad
% \underbrace{\pemp(y)=\sum\nolimits_{k}\tfrac{n_k}{\sum_j n_j}\,\pi_k(y)}_{\text{aggregate labeled prior}},
% \qquad
% \underbrace{\ptgt}_{\text{target (evaluation) prior}} ,
% \label{eq:three-priors}
% \end{equation}
% where $\ppool$ denotes the aggregate prior of the unlabeled pools. The objective Eq. \ref{eq:fal-objective}  is averaged over data with distribution $\pemp$, while the model is evaluated based on the target risk $\Rtgt(\theta)=\E_{\ptgt}\,\ell(\theta;x,y)$. In benchmarks, $\ptgt$ is set to uniform, yielding the best performance.
% % because the test sets are balanced.

\paragraph{Sharpness-aware Minimization (SAM).}
SAM~\citep{sam} is motivated by minimizing the neighborhood objective
$\mathcal M_\rho(\theta)=\max_{\norm e\le\rho}L(\theta+e)$.
Its practical one-step approximation is:
\begin{equation}
\widetilde L^{\mathrm{SAM}}(\theta)=L(\theta+\epsilon_{\mathrm{SAM}}),
\qquad
\epsilon_{\mathrm{SAM}}=\rho\ghat,
\quad
\ghat=\nabla L(\theta) / \norm{\nabla L(\theta)}
\quad (\nabla L(\theta)\ne0).
\label{eq:sam-eps}
\end{equation}
We set $\ghat=0$ when $\nabla L(\theta)=0$. The perturbation maximizes
the linearized loss over the radius-$\rho$ ball; it need not maximize the
nonlinear loss. For a locally Lipschitz gradient,
\begin{equation}
S(\theta)\triangleq L(\theta+\epsilon_{\mathrm{SAM}})-L(\theta)
=\rho\norm{\nabla L(\theta)}+O(\rho^2).
\label{eq:sharpness}
\end{equation}
Here, $S$ is the loss increase along the chosen perturbation.
The practical descent direction is
$\nabla L(\theta+\epsilon_{\mathrm{SAM}})$, with the perturbation held fixed
(stop-gradient); it is not the total derivative of
$\widetilde L^{\mathrm{SAM}}(\theta)$ through $\epsilon_{\mathrm{SAM}}(\theta)$.
SAM requires one extra forward and backward pass compared with SGD.

\vspace{-1mm}
\subsection{Limitations of Empirical SAM Perturbations}
\label{sec:rethinking}
\vspace{-1mm}

Current refinements of SAM perturbation can be divided into two groups (Tab. \ref{tab:sam-overview}). 
% These methods tackle different quantities, and neither corrects the quantity discussed in this paper.
1) The \textit{federated family} addresses local-global differences in optimization. \texttt{FedSAM}~\citep{fedsam1} constructs a perturbation from each client's empirical loss. Since local flatness need not reflect global flatness, \texttt{FedLESAM}~\citep{fedlesam} estimates a global perturbation from previously received global models. \texttt{FedGMT}~\citep{fedgmt} uses global model trajectory information, while \texttt{FedScar}~\citep{fedscar} maintains a historical geometric-bias correction. These methods address client heterogeneity but do not explicitly specify the desired evaluation class (target) prior.
2) The \textit{class-aware family} changes how classes contribute to sharpness-aware training. \texttt{ImbSAM}~\citep{imbsam} constructs perturbations from a tail-class loss, while \texttt{Focal-SAM}~\citep{focalsam} assigns different penalties to class-wise sharpness. \rev{Both target the standard long-tailed setting and handle the train--test prior discrepancy implicitly via class-frequency weights, lacking configurable target priors or adaptation to shifting priors.} Our focus is the evolving global labeled-target prior mismatch in FAL, which is not addressed in the above SAM-based algorithms, by using an explicit target prior while keeping SAM empirical-gradient component. 
In AL, SAM is adopted only in \texttt{SAAL}~\citep{saal} that uses sharpness for an acquisition score; thus, we also include it in the comparison.
% The class-aware family modifies $\epsilon$ based on the class axis. \texttt{ImbSAM}~\citep{imbsam} constructs perturbations from the tail loss using a class count threshold. 
% \texttt{Focal-SAM}~\citep{focalsam} aims for finer control at a lower cost. While these methods mitigate class imbalance, they rely on fixed class counts or validation thresholds. None of these methods incorporate $\ptgt$, adapt poorly to a strongly unbalanced distribution, or reduce to SAM when the two priors are already aligned. In AL, the SAM-based algorithm appears only in SAAL \citep{saal}, which targets the acquisition function; we report it in the comparison section as well.

\paragraph{Motivation.}
% The quantity controlled by SAM in Eq. \ref{eq:sharpness} is the gradient norm of $L$
% computed as an expectation under the empirical distribution $\pemp$. But performance is evaluated using $\Rtgt$ under target distribution $\ptgt$. Under matched class-conditionals, equal priors imply equal risk gradients; unequal priors can produce a directional mismatch, so SAM addresses a worst-case scenario defined for a distribution that differs from the one used to evaluate the model. This discrepancy is directional, not simply a magnitude matter. For $\nabla L(\theta)\ne0$, we decompose target-risk gradient relative to $\ghat$:
% To see why global labeled-target prior mismatch in FAL matters for SAM, recall from
% % The leading loss increase in 
% Eq.~\ref{eq:sharpness} depends on the empirical gradient $\nabla L(\theta)$. The target risk $\Rtgt$, however, uses the desired class mixture $\ptgt$. Under matched class-conditionals, equal priors imply equal risk gradients; unequal priors can, but need not, produce a directional mismatch. To isolate the gradient component that standard empirical SAM perturbations fail to capture, for $\nabla L(\theta)\ne0$  we decompose the target-risk gradient into components parallel and orthogonal to $\ghat$:
To see why global labeled-target prior mismatch matters, recall that SAM constructs its perturbation from the empirical gradient $\nabla L(\theta)$, which determines the leading loss increase in Eq.~\ref{eq:sharpness}. Yet, the target risk $\Rtgt$ reflects the desired class mixture $\ptgt$. Even under matched class-conditionals, a mismatch between the aggregate labeled prior $\pemp$ and $\ptgt$ can cause the empirical and target-risk gradients to differ in direction. To identify component that SAM perturbations cannot capture, we decompose the target-risk gradient into components parallel and orthogonal to $\ghat$:
\begin{equation}
\nabla\Rtgt(\theta)
=\inner{\nabla\Rtgt}{\ghat}\,\ghat + v,
\qquad
v=\nabla\Rtgt-\inner{\nabla\Rtgt}{\ghat}\,\ghat,
\qquad
v\perp\ghat,
\label{eq:motiv-decomp}
\end{equation}
The first term ($\inner{\nabla\Rtgt}{\ghat}\,\ghat$) is collinear with SAM perturbation, while the second term ($v$) is orthogonal to it. Adjusting perturbation radius $\rho$ only rescales SAM perturbation along its original direction, making it impossible to recover the orthogonal residual $v$. 
% This is a limitation of radius-only changes to the empirical SAM direction. 
Conversely, reweighting or replacing the perturbation direction introduces an orthogonal component but destroys the original empirical-gradient SAM component.
This motivates our formulation in Sec.~\ref{sec:method}: use the current global labeled prior to form a target-aware gradient, then add its orthogonal residual to SAM perturbation.
% Sec.~\ref{sec:setting} establishes that \(\pemp \neq \ptgt\) arises by design in federated active learning and persists under both acquisition and near-i.i.d. partitions, while Sec.~\ref{sec:method} develops our correction term.

% By Eq. \ref{eq:sam-eps}, the perturbation lies within the span of $\hat g$ for
% every radius $\rho$, meaning that component $v$ remains unreachable by SAM at any $\rho$. This limitation affects all SAM variants in FL, as they rescale or reweight gradients without providing a direction orthogonal to them. Simply increasing $\rho$ cannot recover $v$; it merely amplifies existing elements.
% To overcome this, we estimate $\nabla\Rtgt$ from class priors, isolate the unreachable component $v$, and add it to SAM's own perturbation (Sec.~\ref{sec:method}).

%% file: sections/4-method.tex
\section{Methodology}
\label{sec:method}

Motivated by Sec.~\ref{sec:preliminary}, we present \texttt{FalOTS} as a local training optimizer within FAL loop. After initial labeling and each acquisition step, the server aggregates labeled class counts and broadcasts the resulting class weights. Clients use these fixed weights throughout the training phase to construct a target-aware gradient (Sec. \ref{sec:target_gradient}) and retain its component orthogonal to their empirical SAM direction (Sec. \ref{sec:ortho_correcion}) before assembling the final perturbation (\ref{sec:final_pertur}). 
% Local models are aggregated using \texttt{FedAvg} weights $q_k$. 
The correction adapts to the newly acquired labels while leaving the acquisition rule and aggregation formula unchanged. 
% Algorithm~\ref{alg:falots} details the client-side update.

\subsection{Target-aware gradient estimation from class priors}
\label{sec:target_gradient}

\begin{assumption}[Label shift with support overlap]
\label{ass:labelshift}
Let $P_{\mathrm{emp}}$ and $P_{\mathrm{tgt}}$ be fixed joint distributions
of $(x,y)$, with $y\in\{1,\ldots,C\}$ and class priors $\pemp$ and $\ptgt$.
For every $y$ with $\ptgt(y)>0$,
\[
\pemp(y)>0,\qquad
P_{\mathrm{emp}}(\cdot\mid y)=P_{\mathrm{tgt}}(\cdot\mid y).
\]
% \vspace{-2mm}
\end{assumption}
The priors may be equal or different and do not depend on $\theta$.
Class-wise subsampling that is independent of $x$ conditional on $y$
maintains the class-conditional distributions at the population level. Active acquisition
can create within-class selection bias. Therefore, Assumption~\ref{ass:labelshift}
is an idealization, not a result of FAL. 
$P_{\mathrm{emp}}$ is the aggregate labeled-data law, and we do not assume that finite-sample class-conditionals equal deployment class-conditionals.
We then define the fixed class weights as:
\begin{equation}
w(y)=\frac{\ptgt(y)}{\pemp(y)}\quad\text{if }\pemp(y)>0,
\qquad w(y)=0\quad\text{otherwise}.
\label{eq:weights}
\end{equation}
The second convention concerns classes absent from both supports under
Assumption~\ref{ass:labelshift}.

\begin{proposition}[Target-gradient identity]
\label{prop:target-gradient}
Under Assumption~\ref{ass:labelshift}, suppose $\ell(\theta;x,y)$ is
differentiable in a neighborhood of $\theta$, its gradient is dominated
there by an integrable envelope under each relevant source and target
class-conditional, and the corresponding risks are finite. Then,
\begin{equation}
\E_{\mathrm{emp}}[w(y)\nabla_\theta\ell(\theta;x,y)]
=\nabla\Rtgt(\theta).
\label{eq:target-gradient}
\end{equation}
\end{proposition}
This identity applies to the unnormalized weighted gradient with exact
population ratios. For a shared model parameter, aggregating client expectations
weighted by $q_k=n_k/\sum_i n_i$ recovers the source expectation when
$P_{\mathrm{emp}}=\sum_kq_kP_k$. 
% A single client's weighted gradient need
% not be an unbiased target-gradient estimate. 
Furthermore, projecting and
normalizing client gradients does not commute with aggregation.
In practice, the server computes the aggregate labeled histogram once per
acquisition phase and broadcasts the corresponding class ratios. For a
mini-batch $\mathcal B=\{(x_i,y_i)\}_{i=1}^{n}$ with a normalization factor
$S_w=\sum_iw(y_i)>0$, we define:
\begin{equation}
L_w(\theta)=\frac{\sum_iw(y_i)\ell(\theta;x_i,y_i)}{S_w},
\qquad \gtgt=\nabla_\theta L_w(\theta).
\label{eq:weighted-loss}
\end{equation}
The unweighted objective on the same batch is
$L_{\mathcal B}(\theta)=n^{-1}\sum_i\ell(\theta;x_i,y_i)$.
% For $S_w>0$, 
Self-normalization rescales unnormalized weighted gradient by a positive scalar, leaving the normalized orthogonal residual directionally invariant in exact arithmetic, though this property does not imply finite-batch unbiasedness.
If $S_w=0$, we omit the target correction.
Moreover, the population identity in Proposition~\ref{prop:target-gradient} relies on label shift and support overlap assumptions. If a target class is absent globally, its gradient cannot be recovered from the available labels. Thus, $\gtgt$ serves as a target-aware reweighted gradient whose exact population interpretation depends on these constraints, while its subsequent geometric properties require only a well-defined, finite correction.

\subsection{Orthogonal target-aware correction}
\label{sec:ortho_correcion}

For the following geometric statements, $L$ is the objective used to compute the empirical direction: the aggregate objective for aggregate analysis, $L_k$ for exact local analysis, or $L_{\mathcal B}$ for a realized mini-batch. 
% We use the target-weighted gradient from Sec.~\ref{sec:target_gradient} to correct SAM perturbation. 
Simply replacing the empirical gradient with the target-weighted gradient $\gtgt$ from Sec.~\ref{sec:target_gradient} would alter SAM ascent direction and its empirical-gradient component. Thus, we extract only information in $\gtgt$ that is absent in the empirical SAM direction. We define:
\begin{equation}
\gemp=\nabla L(\theta),
\qquad
\ghat=\begin{cases}\gemp/\norm{\gemp},&\gemp\ne0,\\0,&\gemp=0,\end{cases}
\qquad
v=\gtgt-\inner{\gtgt}{\ghat}\ghat.
\label{eq:residual}
\end{equation}
For $v\neq0$, we define $u=v/\norm{v}$; otherwise we set $u=0$. When $\gemp=0$, this convention yields $v=\gtgt$, rendering every direction first-order neutral to $L$ at that stationary point.
By construction, $u\perp\gemp$.
We call $\ghat$ the sharpness direction (matching the standard SAM perturbation path) and $u$ the target-residual direction (which is orthogonal to $\ghat$). Normalizing $v$ decouples direction from magnitude, ensuring that the intensity of the target-aware correction is governed explicitly by the perturbation budget rather than the variable scale of the importance-weighted gradient. This normalization also renders $u$ invariant to any positive rescaling of $\gtgt$, including the self-normalization used in Eq.~\ref{eq:weighted-loss}. The following proposition characterizes this vector as a constrained ascent direction.

\begin{proposition}[Optimal target-aware direction under first-order neutrality]
\label{prop:orth-opt}
At a fixed $\theta$, if $v\neq0$, then $u$ is the unique solution of
\begin{equation}
u
=
\arg\max_{d\in\R^P}
\left\{
\inner{\gtgt}{d}
:
\norm{d}=1,\;
\inner{\gemp}{d}=0
\right\}.
\label{eq:orth-opt}
\end{equation}
Moreover, $\inner{\gemp}{u}=0$. Hence, if $L$ has a locally Lipschitz gradient,
\begin{equation}
\left|L(\theta+t u)-L(\theta)\right|\le\frac{M_L}{2}t^2
\end{equation}
for sufficiently small $|t|$, where $M_L$ is a Lipschitz constant of $\nabla L$
on the segment in question. If $v=0$, we choose $u=0$ by convention; no
uniqueness of a unit maximizer is asserted.
\end{proposition}
% Among all unit directions that are first-order neutral to the empirical loss, $u$ maximizes the first-order increase of the target-weighted loss. This property represents an ascent guarantee for the target-weighted gradient on the current mini-batch, rather than a guarantee of target-risk reduction following the subsequent descent step. At a mini-batch level, this neutrality applies specifically to $L_{\mathcal B}$, not necessarily to the full local or aggregate empirical risk.
Here, $u$ maximizes the first-order increase of the target-weighted loss among all unit directions that are first-order neutral to the empirical loss. This first-order ascent optimality concerns the target-aware reweighted mini-batch loss; it does not guarantee target-risk reduction after descent step. On a mini-batch, neutrality holds as regards $L_{\mathcal B}$, not necessarily full local or aggregate empirical risk.

\subsection{Assembling the perturbation}
\label{sec:final_pertur}

We now have two components: the sharpness direction
$\ghat$
and the target-residual direction $u$.
$u$ is orthogonal to $\nabla L$, ensuring it does not change the training loss to first order. We use a single scalar $\rho\ge0$ to allocate an equal perturbation budget to each active direction:
\begin{equation}
\epsilon_{\texttt{FalOTS}}
=
\rho\ghat+\rho u,
\qquad
\theta^+
=
\theta-\eta\nabla L(\theta+\epsilon_{\texttt{FalOTS}}),
\label{eq:tasam-perp}
\end{equation}
with $u=0$ when the orthogonal residual vanishes.
The subsequent descent step evaluates the gradient at the displaced parameter vector while holding the perturbation fixed.
Assigning the same $\rho$ to both directions keeps SAM's interpretation of the radius along $\ghat$. The equal-budget choice also yields a straightforward geometric characterization. The total perturbation norm increases to $\rho\sqrt2$ when both $\gemp\ne0$ and $u\ne0$. We examine the role of this larger norm through radius-scaling controls in Fig.~\ref{fig:impact_beta}. Proposition~\ref{prop:preserve} formalizes these exact geometric properties.

\begin{proposition}[Preservation and reduction]
\label{prop:preserve}
Under the conventions above, for $\rho \ge 0$:
\begin{enumerate}[leftmargin=1.2em]
\item $\inner{\nabla L}{\epsilon_{\texttt{FalOTS}}} =\rho\norm{\nabla L}$, equal to SAM linearized empirical-loss increase with budget $\rho$.
\item If $\ptgt=\pemp$ and both gradients use the same objective and
examples with exact ratios in Eq.~\ref{eq:weights}, then $L_w=L$, $v=0$, $u=0$, and the update equals SAM with the same zero-gradient convention.
\item $\norm{\epsilon_{\texttt{FalOTS}}}^2
=\rho^2(\norm{\ghat}^2+\norm u^2)\le2\rho^2$.
If $\nabla L\ne0$, the norm is $\rho\sqrt2$ when $u\ne0$ and $\rho$
otherwise. If $\nabla L=0$, the norm is $\rho\norm u$.
\end{enumerate}
\end{proposition}
These equalities concern exact normalization. Numerical safeguards must
preserve the unit projector and explicitly handle zero residuals; in particular, adding a smoothing constant $\delta > 0$ to the denominator ($\Vert{}\gemp\Vert{} + \delta$) in Eq.~\ref{eq:residual} generally destroys exact orthogonality. 
% The zero-gradient and zero-weight conventions in Secs.~\ref{sec:target_gradient} and~\ref{sec:ortho_correcion} complete the update definition.

\paragraph{\rev{Vanishing residual and the parallel component.}}
\rev{On a mini-batch, $\gemp$ and $\gtgt$ are positive combinations, with weights $\pi_{\mathcal B}(y)$ and $w(y)\pi_{\mathcal B}(y)$, of the same per-class mean gradients, so $v=0$ only if $w$ is constant over the classes present (the labeled prior already matches the target) or if these gradients are collinear, a measure-zero event in $\R^P$; the projection removes one direction out of $P$, so the global information in $w$ survives (Appx.~\ref{sec:residual_geometry_appx}). We discard the parallel component $\inner{\gtgt}{\ghat}\ghat$ deliberately: a positive part only rescales $\rho$, while a negative part would cancel SAM ascent exactly when head- and tail-class gradients disagree; its sign still enters $\norm v^2=\norm{\gtgt}^2-\inner{\gtgt}{\ghat}^2$, and under full anti-alignment \texttt{FalOTS} conservatively reduces to SAM.}

%% file: sections/5-analysis.tex
\section{First-Order Analysis}
\label{sec:analysis}
\vspace{-1mm}

We analyze how the additional perturbation modifies a local update before federated aggregation. We compare one plain gradient-descent step from the same parameter $\theta$,
using the same differentiable objective $L$, learning rate $\eta>0$, and
component budget $\rho$. The directions $\ghat$ and $u$ are computed at $\theta$
and fixed during descent. For a single client or mini-batch,
$L$ can be replaced throughout by its corresponding objective.
Suppose $L$ is $C^2$ on a convex neighborhood of $\theta$ and its Hessian
is $M_H$-Lipschitz in operator norm there. Let $H=\nabla^2L(\theta)$, for sufficiently small $\rho$ we have:
\begin{align}
\nabla L(\theta+\epsilon_{\texttt{FalOTS}}) = \nabla L(\theta+\rho\ghat+\rho u)
&=\nabla L(\theta)+\rho H\ghat+\rho Hu+O(\rho^2),
\label{eq:grad-expand}\\
\nabla L(\theta+\epsilon_{\text{SAM}}) = \nabla L(\theta+\rho\ghat)
&=\nabla L(\theta)+\rho H\ghat+O(\rho^2).
\label{eq:sam-grad-expand}
\end{align}

\begin{proposition}[Isolated first-order correction]
\label{prop:isolated}
Under the preceding regularity assumptions, let
$\theta^+_{\texttt{FalOTS}}$ and $\theta^+_{\mathrm{SAM}}$ be the two
updates defined above. Then,
\begin{equation}
\theta^+_{\texttt{FalOTS}}-\theta^+_{\mathrm{SAM}}
=-\eta\rho Hu+r_\rho,
\qquad \norm{r_\rho}\le\tfrac32M_H\eta\rho^2.
\label{eq:isolated}
\end{equation}
\end{proposition}
Thus, the term $-\eta\rho H\ghat$ is preserved to first order in $\rho$.
Although $u\perp\nabla L$, $Hu$ need not be orthogonal to $\nabla L$ or
to $H\ghat$; orthogonality remains a structural property of the perturbation construction itself.
To evaluate this one-step comparison on the target surrogate risk, let
$r=\nabla\Rtgt(\theta)$. Suppose $\nabla\Rtgt$ is $M_{\mathrm{tgt}}$-Lipschitz
on a convex neighborhood of $\theta$ containing both updates and their connecting
segment. Let $B_L$ bound $\norm{\nabla L}$ and $M_L$ bound
$\norm{\nabla^2L}_{\mathrm{op}}$ on a fixed neighborhood containing the
perturbation segments and the segment joining the two perturbed points. Then, we have:
\begin{align}
\Rtgt(\theta^+_{\texttt{FalOTS}})-\Rtgt(\theta^+_{\mathrm{SAM}})
&=-\eta\rho\inner{r}{Hu}+\mathcal E_{\eta,\rho},\nonumber\\
|\mathcal E_{\eta,\rho}|
&\le\tfrac32M_H\norm r\eta\rho^2
+M_{\mathrm{tgt}}B_LM_L\eta^2\rho.
\label{eq:target-relative}
\end{align}
Consequently, the leading comparison is governed by
\begin{equation}
A_{\perp}(u)=\inner{r}{Hu}=\inner{Hr}{u}.
\label{eq:aim-perp}
\end{equation}
A sufficient condition for a strictly smaller target
risk than SAM after this step is
$A_{\perp}(u)>\tfrac32M_H\norm r\rho+M_{\mathrm{tgt}}B_LM_L\eta$.
Thus, $A_{\perp}(u)>0$ yields an improvement for sufficiently
small positive $\eta$ and $\rho$. This is a relative one-step comparative guarantee, not an assertion of absolute target-risk reduction. Also, gradient alignment alone is insufficient to satisfy this curvature condition (Appx.~\ref{sec:proof_appx}).
\rev{Propositions~\ref{prop:orth-opt}--\ref{prop:isolated} and the stationarity bounds of Appx.~\ref{sec:convergence_appx} hold unconditionally; only Eq.~\ref{eq:target-relative} is conditional on $A_\perp(u)>0$, which we verify empirically in Sec.~\ref{sec:ablation}. Proposition \ref{prop:dominance} states the gain of the orthogonal construction over SAM and over perturbations that replace SAM direction.}

% {\color{blue}
\begin{proposition}[Dominance over replacement perturbations]
\label{prop:dominance}
Let $\gemp\neq0$ and $\norm d=1$. (i) $\inner{\nabla L}{\rho d}\le\rho\norm{\nabla L}=\inner{\nabla L}{\epsilon_{\texttt{FalOTS}}}$, with equality iff $d=\ghat$; any replacement direction $d\neq\ghat$ strictly reduces SAM linearized empirical-loss increase. (ii) $\inner{\gtgt}{\epsilon_{\texttt{FalOTS}}}=\inner{\gtgt}{\epsilon_{\mathrm{SAM}}}+\rho\norm v$ at zero first-order cost on $L$, and this is the maximum over all $\rho\ghat+\rho d$ with $d\perp\ghat$. Under Assumption~\ref{ass:labelshift} with exact ratios, $\gtgt=\nabla\Rtgt$, so (ii) concerns the target risk.
\end{proposition}

For the aggregate objective, this describes a hypothetical aggregate step.
For one exact local step per client followed by averaging, the leading
correction is instead $-\eta\rho\sum_kq_kH_k u_k$, with
$H_k=\nabla^2L_k(\theta)$; it is not generally $-\eta\rho Hu$ for an
aggregate residual $u$. The corresponding leading target-risk comparison depends on $\inner{r}{\sum_kq_kH_k u_k}$, highlighting the roles of local curvature and aggregation explicitly. Appx.~\ref{sec:convergence_appx} separately treats multiple local steps and same-batch stochastic updates in a fixed acquisition phase, under smoothness and bounded client dissimilarity assumptions. 
% Its bounds concern
% stationarity of the empirical aggregate loss and do not assert a target-risk
% or generalization advantage over SAM.

% This is the main reason for the orthogonal construction: new information can be studied as an additive correction rather than being confounded with a change in the original SAM component.

% For target risk, let $r=\nabla\Rtgt(\theta)$. We can express the change in the target risk as follows:
% \begin{equation}
% \Rtgt(\theta^+_{\texttt{FalOTS}})-\Rtgt(\theta)
% =
% -\eta\inner{r}{\nabla L}
% -\eta\rho\inner{r}{H\ghat}
% -\eta\rho\inner{r}{Hu}
% +O(\eta\rho^2)+O(\eta^2).
% \label{eq:target-change}
% \end{equation}
% In comparison to SAM, the incremental first-order effect is governed by 
% \begin{equation}
% A_{\perp}(u)
% =
% \inner{r}{Hu}
% =
% \inner{Hr}{u}.
% \label{eq:aim-perp}
% \end{equation}
% At first order, the correction is beneficial to target risk when $A_{\texttt{FalOTS}}(u)>0$. Therefore, the raw gradient cosine serves only as a diagnostic proxy; the actual quantity is weighted by curvature.
% \subsection{Convergence Analysis}
% \label{sec:convergence}

%% file: sections/6-experiment.tex
\section{Experiments}
\label{sec:experiment}
\vspace{-1mm}

\begin{figure}[t]
\centering
\scalebox{0.94}{
\includegraphics[width=0.99\textwidth]{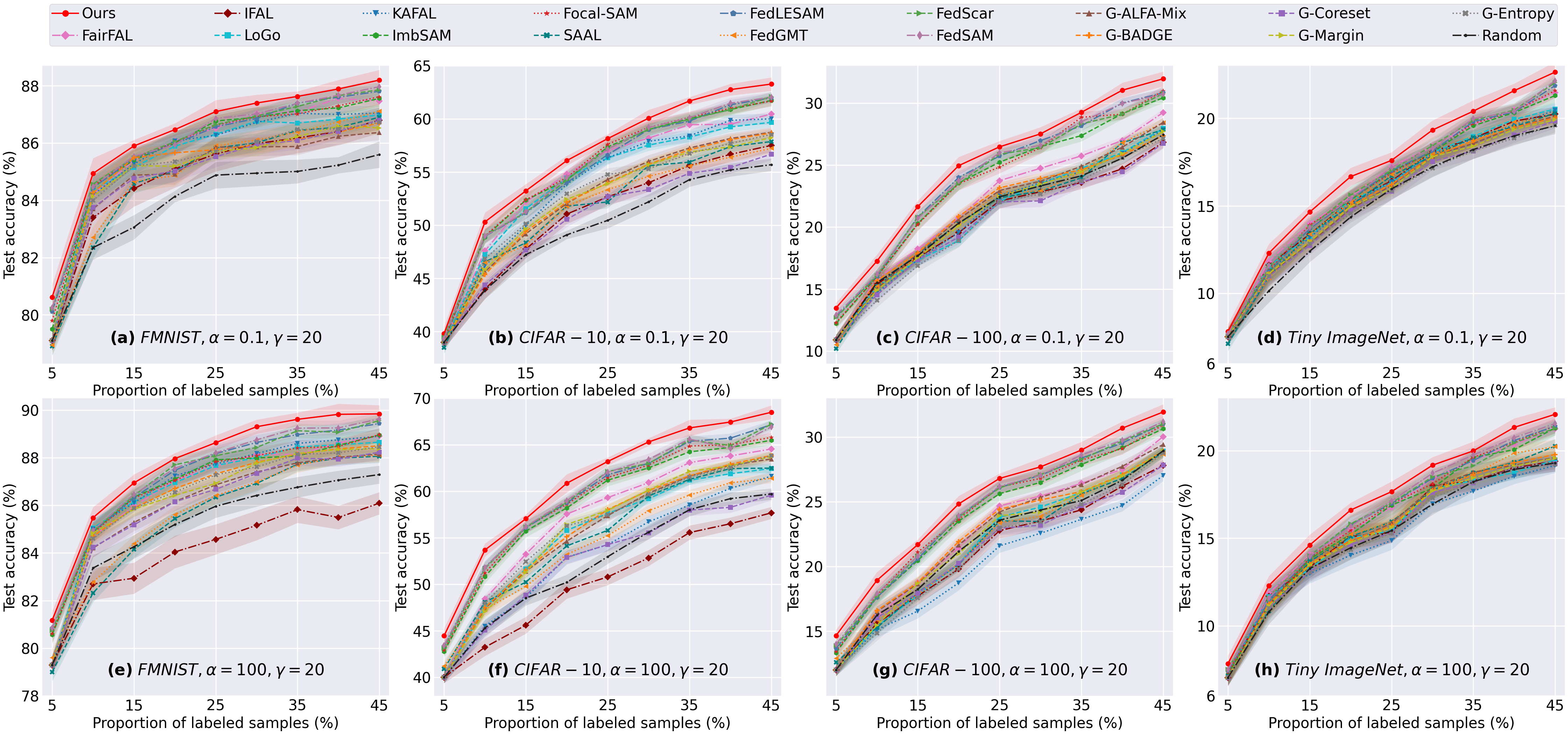}}
\vspace{-3mm}
\caption{Test accuracy vs. proportion of labeled samples on FMNIST, CIFAR-10/100 and Tiny ImageNet under global imbalance ($\gamma = 20$) and two heterogeneity levels ($\alpha \in \{0.1, 100\}$). Results are averaged over five seeds. G denotes the global query-selector model. Local query-selector model performance is in Fig. \ref{fig:qual_2} (Appx. \ref{sec:additional_result}). Numerical results appear in Tabs.~\ref{tab:full-b01}--~\ref{tab:full-b02} in Appx.~\ref{sec:numerical_appx}.}

% G and L denote global and local \emph{query-selector} models, respectively. Numerical results appear in Tabs.~\ref{tab:full-b01}--~\ref{tab:full-b02} in Appx.~\ref{sec:numerical_appx}.
% }
\label{fig:qual_1}
\vspace{-4mm}
\end{figure}

\paragraph{Datasets.}
Following FairFAL, we evaluate \texttt{FalOTS} on both natural and medical image classification benchmarks. The natural image datasets include FMNIST~\citep{fmnist}, CIFAR-10/100~\citep{cifar10} and Tiny ImageNet~\citep{tinyimagenet}. We use OctMNIST and DermaMNIST from MedMNIST~\citep{medmnist} as medical benchmarks. We also evaluate on AGNews and DBpedia-14 datasets \citep{zhang2015character} for text classification using a pretrained DistilBERT \cite{sanh2019distilbert}. \rev{$\gamma=\max_c n_c/\min_c n_c$ is the imbalance ratio of the pooled training data (Appx.~\ref{sec:training_detail_appx}), which is partitioned with Dirichlet($\alpha$) afterward, so $\gamma$ and $\alpha$ act independently.}
% the more challenging Tiny ImageNet~\citep{tinyimagenet} dataset to showcase its robustness.

\paragraph{Baselines.}
Following~\citep{fairfal}, we compare \texttt{FalOTS} against diverse query strategies: 1) Random sampling; 2) Uncertainty-based methods: \texttt{Entropy}~\citep{entropy}, \texttt{Margin}~\citep{margin}; 3) Diversity-based method: \texttt{Coreset}~\citep{coreset}; 4) Hybrid approaches: \texttt{BADGE}~\citep{badge}, \texttt{ALFA-Mix}~\citep{alfa-mix} that utilize uncertainty and diversity cues; 5) FAL methods: \texttt{KAFAL}~\citep{kafal}, \texttt{LoGo}~\citep{logo}, \texttt{IFAL}~\citep{ifal}, \texttt{FairFAL}~\citep{fairfal}. We then compare with SAM-based algorithms in long-tailed settings: \texttt{ImbSAM}~\citep{imbsam} and \texttt{Focal-SAM}~\citep{focalsam}. We also examine AL approach: \texttt{SAAL}~\citep{saal} and FL methods: \texttt{FedSAM}~\citep{fedsam1}, \texttt{FedLESAM}~\citep{fedlesam}, \texttt{FedGMT}~\citep{fedgmt}, and \texttt{FedScar}~\citep{fedscar}.
% Details on training configurations, baseline implementation, and datasets are in Appx. \ref{}.

\paragraph{Implementation Details.} Main experiments are conducted using the standard \texttt{FedAvg}~\citep{fedavg} framework to ensure consistency with recent works \citep{logo, ifal, fairfal}. We also evaluate with \texttt{FedProx}~\citep{fedprox} and \texttt{SCAFFOLD}~\citep{scaffold} as ablations in Appx. \ref{sec:scaffold_appx}. We use FairFAL's query strategy as our baseline; training with SGD instead of \texttt{FalOTS} algorithm achieves identical performance to \texttt{FairFAL}. All SAM-based methods use the same FAL framework for a fair comparison. We also evaluate with recent FAL query strategies from \texttt{KAFAL}, \texttt{LoGo} and \texttt{IFAL} as ablations in Appx. \ref{sec:acquisition_appx}. Main experiments are run on five random seeds.
More details are in Appx. \ref{sec:experiment_appx}.

\subsection{Performance Comparison}
\label{sec:comparison}
\begin{wrapfigure}{r}{0.54\textwidth}
\vspace{-1mm}
  \centering
  \includegraphics[width=\linewidth]{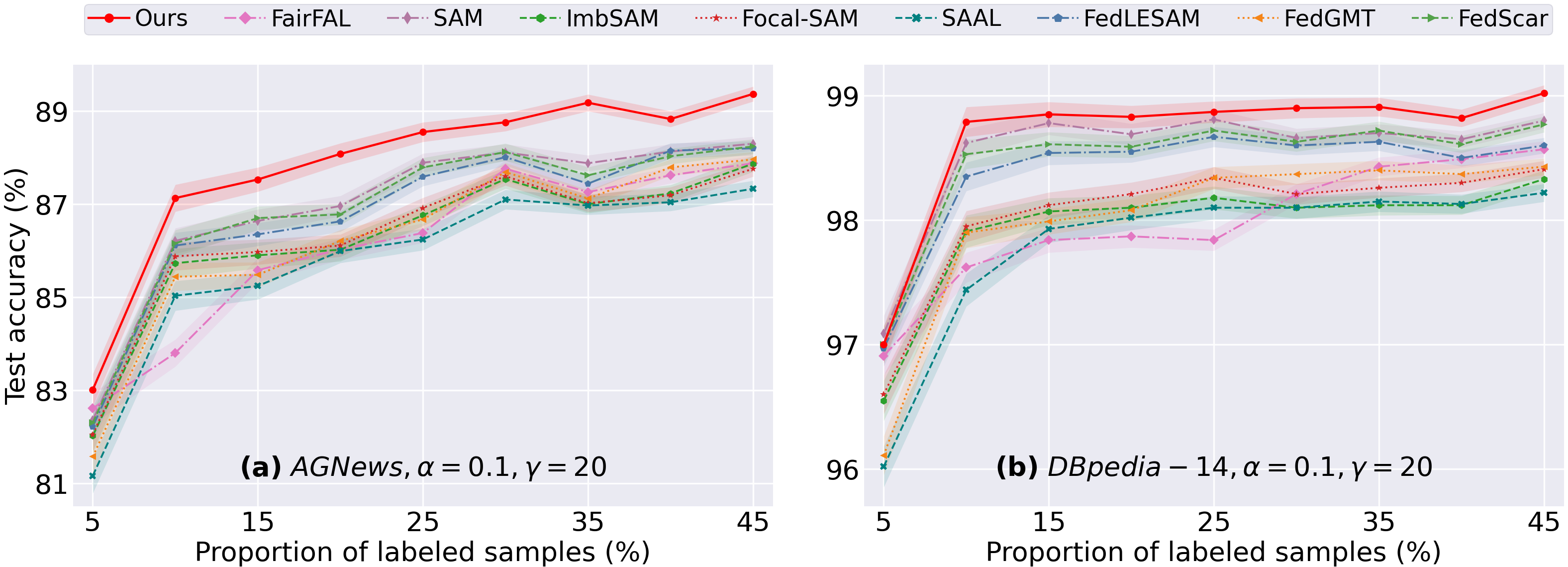}
  \vspace{-6mm}
  \caption{Test accuracy vs. proportion of labeled samples on AGNews and DBpedia-14 with $\gamma = 20$, $\alpha = 0.1$. Numerical results in Tab. \ref{tab:text-results} in Appx. \ref{sec:numerical_appx}.}
  \label{fig:text_classify}
\end{wrapfigure}

\paragraph{General Performance.} For image classification, 
Fig. \ref{fig:qual_1} and Tabs. \ref{tab:full-b01}--\ref{tab:full-b02} (Appx. \ref{sec:numerical_appx}) compare test accuracy across labeled budgets on FMNIST, CIFAR-10/100, and Tiny ImageNet, under severe global class imbalance ($\gamma=20$) and both heterogeneous ($\alpha=0.1$) and nearly i.i.d. ($\alpha=100$) client partitions. \texttt{FalOTS} achieves superior performance over other methods. On CIFAR-100 with extreme heterogeneity ($\alpha=0.1$), \texttt{FalOTS} achieves \textbf{2.71\%} and \textbf{1.22\%} improvement compared to \texttt{FairFAL} and \texttt{FedSAM} at data ratio $45\%$. FMNIST benchmark is nearly saturated, but we still observe consistent gains with \texttt{FalOTS} compared to other methods.
Tab. \ref{tab:final_accuracy2} presents results from two naturally imbalanced medical datasets, OctMNIST and DermaMNIST. 
% Both benchmarks display inherent long-tailed label distributions, creating a significantly more challenging scenario in realistic settings. 
\texttt{FalOTS} also consistently achieves the highest accuracy across these datasets. These findings highlight \texttt{FalOTS}'s robustness in addressing highly imbalanced real-world clinical scenarios. For text classification, Fig. \ref{fig:text_classify} shows the performance comparison of the FairFAL baseline and SAM-based approaches on AGNews and DBpedia-14 datasets. Since performance on these two datasets is saturated, we only evaluate under severe global class imbalance ($\gamma=20$) and client heterogeneity ($\alpha=0.1$).
\texttt{FalOTS} also achieves superior performance compared to other methods, further validating its effectiveness.

\paragraph{Computation and Communication.} 
% SAM or \texttt{FedSAM}
% requires two backward passes: one to construct the perturbation and another at the perturbed point. In comparison, \texttt{FalOTS} needs one additional backward pass at the unperturbed point. 
% Aside from the typical communication in \texttt{FedAvg}, only a single $C$-dimensional class histogram needs to be communicated per acquisition phase, which
% is minimal compared to model transmission that dominates FAL. Fig. \ref{fig:efficient_tradeoff} compares total communication rounds and computational times for all clients to achieve target test accuracy ($56\%, 59\%, 60\%$ for CIFAR-10 and $23\%, 25\%, 29\%$ for CIFAR-100 at data ratios of $25\%, 35\%, 45\%$.) of \texttt{FairFAL} and SAM-based methods. 
% \texttt{FairFAL} trained with SGD has the lowest computational time, while \texttt{FalOTS} reduces communication rounds the most. Compared with \texttt{FedSAM}, our method reduces the number of rounds by up to 49 on CIFAR-100, though it costs more computational time. In FAL, reducing communication rounds is crucial because of network latency, limited bandwidth, stragglers, and the cost of uploading and downloading models. \texttt{FalOTS} also achieves superior performance in the final round across data ratios compared to other methods (Fig. \ref{fig:qual_1}). Thus, the current trade-off of communication rounds and computational time is justified.
\begin{wrapfigure}{r}{0.570\textwidth}
\vspace{-7mm}
  \centering
  \includegraphics[width=0.95\linewidth]{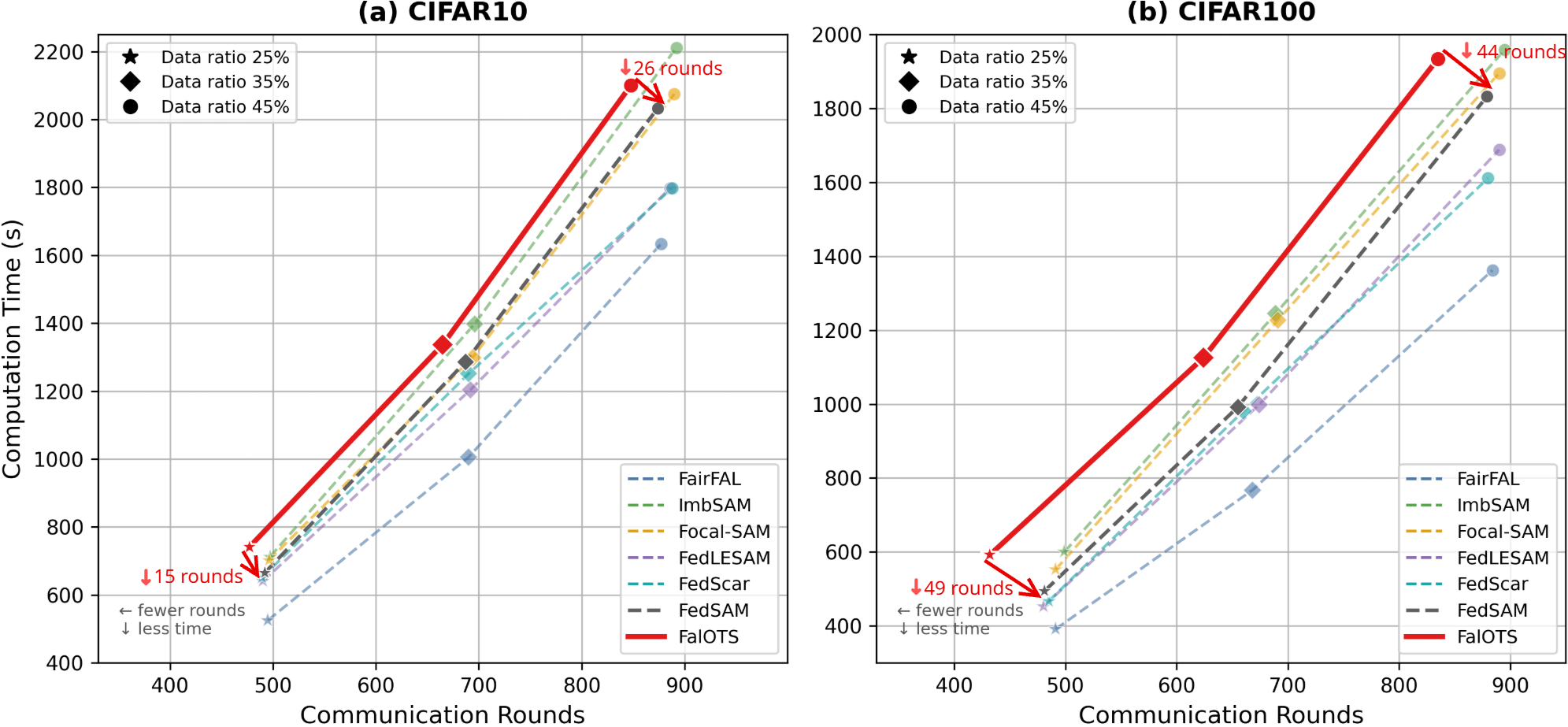}
  \vspace{-2mm}
  \caption{Efficiency trade-off on CIFAR benchmarks.}
  \label{fig:efficient_tradeoff}
\end{wrapfigure}
SAM/\texttt{FedSAM} requires two gradient evaluations per local update: one to construct the perturbation and one at the perturbed point. \texttt{FalOTS} adds a target-weighted gradient evaluation at the unperturbed point. \rev{Its forward pass is shared, so the added cost is one backward pass.} Its projection and normalization require
% \begin{wrapfigure}{r}{0.570\textwidth}
% % \vspace{-7mm}
%   \centering
%   \includegraphics[width=0.95\linewidth]{files/complexity.png}
%   \vspace{-2mm}
%   \caption{Efficiency trade-off on CIFAR benchmarks.}
%   \label{fig:efficient_tradeoff}
% \end{wrapfigure}
$O(P)$ vector operations for $P$ model parameters. 
In addition to the communication required by
the underlying federated training protocol, each client sends a $C$-dimensional labeled class histogram and receives $C$ class weights once per acquisition phase. This adds $O(KC)$ scalar communication per phase across $K$ clients, compared with $O(KP)$ per full-participation model-exchange round.
Fig.~\ref{fig:efficient_tradeoff} compares communication rounds and computation time to reach fixed accuracy thresholds: $56\%,59\%,60\%$ on CIFAR-10 and $23\%,25\%,29\%$ on CIFAR-100 at labeled fractions $25\%,35\%,45\%$. \texttt{FairFAL} with SGD has the lowest run time, whereas \texttt{FalOTS} requires the fewest communication rounds. Relative to \texttt{FedSAM}, the reduction reaches 49 rounds on CIFAR-100 with added compute. In FAL, reducing rounds is crucial because of network latency, limited bandwidth, stragglers, and the cost of uploading and downloading models. \texttt{FalOTS} also achieves superior results across data ratios compared to other methods (Fig. \ref{fig:qual_1}). \rev{The advantage persists under equal compute: with equal gradient evaluations (\texttt{FedSAM}, $T=150$) or local epoch $E=8$ (equal wall-clock), \texttt{FedSAM} reaches 30.81\% and 30.69\% on CIFAR-100 ($\alpha=0.1$, 45\%) vs.\ 31.95\% for \texttt{FalOTS}, which still attains 31.41\% with $T=67$ (Tab.~\ref{tab:equal_compute}, Appx.~\ref{sec:equal_compute_appx}).} So, the current trade-off between computation and communication is reasonable.

\begin{figure}[t]
\centering
\scalebox{0.8}{
\includegraphics[width=\textwidth]{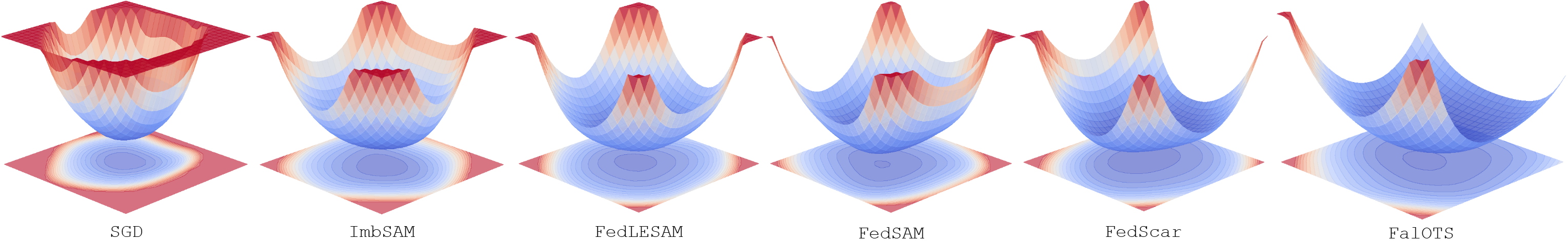}}
\vspace{-2mm}
\caption{Visualization of the global loss surface on CIFAR-10 under $(\gamma, \alpha) = (20, 0.1)$}
\label{fig:loss_landscape}
\vspace{-2mm}
\end{figure}

\paragraph{Visualization of Global Loss Surface.} Fig. \ref{fig:loss_landscape} shows the global loss surface visualization on CIFAR-10. All representative SAM-based algorithms exhibit a much flatter loss landscape than SGD within the same FAL framework. Moreover, \texttt{FalOTS} further reduces global loss-surface sharpness, showing improved generalization and complementing the accuracy results.
% better supporting its generalization.

\begin{table}[t]
\setlength{\tabcolsep}{2.3pt}
\caption{Final-round test accuracy at 45\% budget on OctMNIST and DermaMNIST under $\alpha\in\{0.1,100\}$.}
\vspace{-4mm}
\label{tab:final_accuracy2}
\begin{center}
\scalebox{0.58}{
\begin{tabular}{c|c|c|cccc|ccccccc|c}
\toprule
$\alpha$ & Dataset & \texttt{Random} & \texttt{KAFAL} & \texttt{LoGo} & \texttt{IFAL} & \texttt{FairFAL} & \texttt{ImbSAM} & \texttt{Focal-SAM} & \texttt{SAAL} & \texttt{FedLESAM} & \texttt{FedGMT} & \texttt{FedScar} & \texttt{FedSAM} & \texttt{FalOTS} \\
\midrule
\multirow{2}{*}{0.1} & OctMNIST & 68.30 & 70.40 & 70.00 & 68.40 & 70.76 & 71.37 & 71.52 & 69.18 & 71.93 & 69.87 & 72.01 & 72.23 & \textbf{72.86} \\
 & DermaMNIST & 72.32 & 73.27 & 73.62 & 72.97 & 73.53 & 73.11 & 73.24 & 72.86 & 73.47 & 72.93 & 73.50 & 73.41 & \textbf{74.59} \\
 \midrule
 \multirow{2}{*}{100} & OctMNIST & \rev{71.42} & \rev{73.08} & \rev{73.35} & \rev{71.86} & 74.32 & 74.64 & 75.02 & 73.19 & 75.27 & 73.81 & 76.47 & 76.46 & \textbf{76.88} \\
 & DermaMNIST & \rev{73.88} & \rev{74.46} & \rev{74.79} & \rev{73.64} & 75.12 & 75.18 & 75.96 & 74.88 & 76.62 & 75.13 & 77.04 & 77.36 & \textbf{77.42} \\
\bottomrule
\end{tabular}}
\vspace{-5mm}
\end{center}
\end{table}

\vspace{-2mm}
\subsection{Ablation Study}
\label{sec:ablation}

\begin{figure*}[t]
    \centering
    % Subfigure (b)
    \begin{subfigure}[b]{0.245\textwidth}
        \centering
        \includegraphics[width=\textwidth]{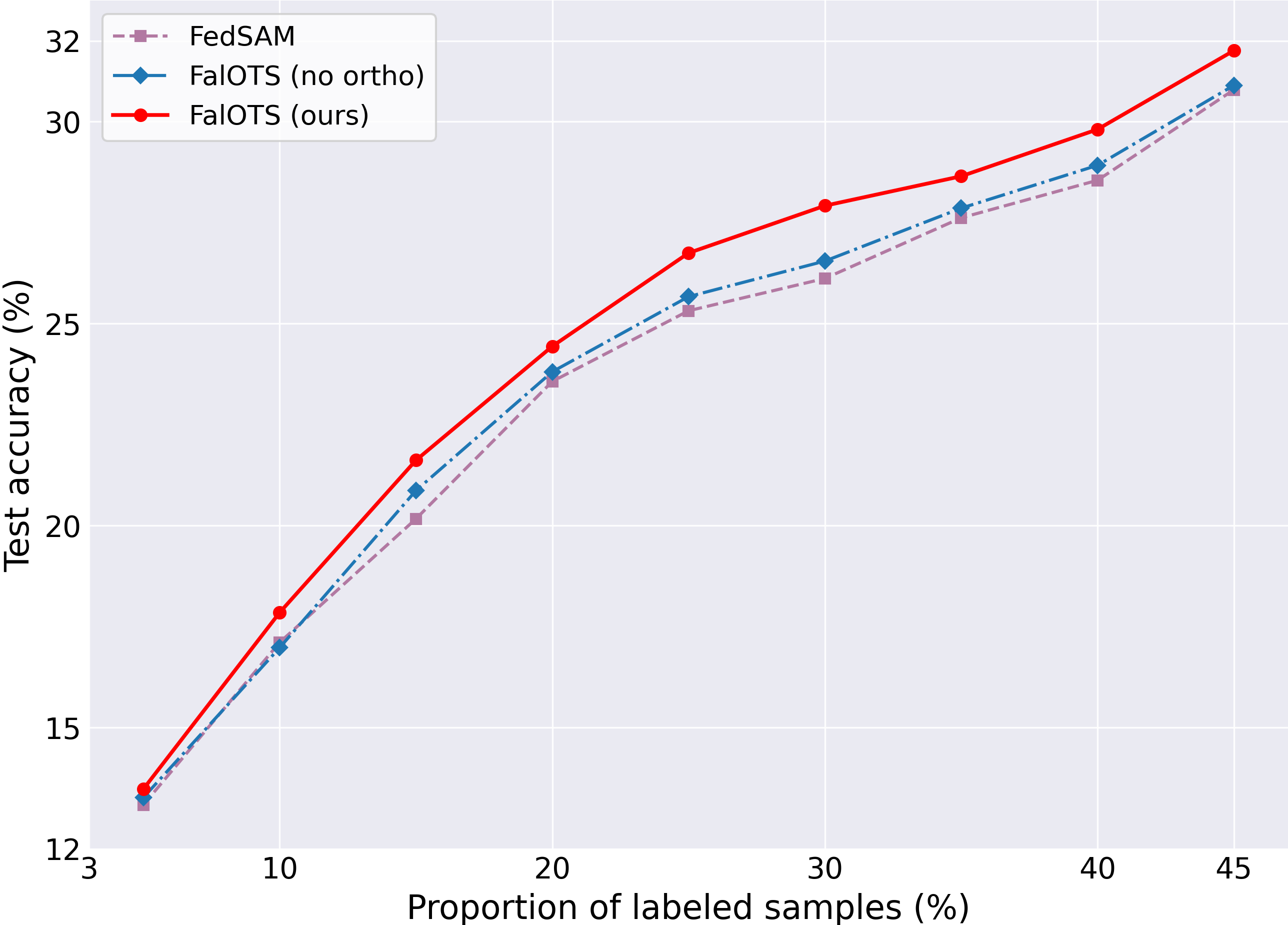}
        % \vspace{-2mm}
        \caption{Impact of orthogonality}
        \label{fig:impact_k}
    \end{subfigure}
    \hfill
    % Subfigure (a)
    \begin{subfigure}[b]{0.245\textwidth}
        \centering
        \includegraphics[width=\textwidth]{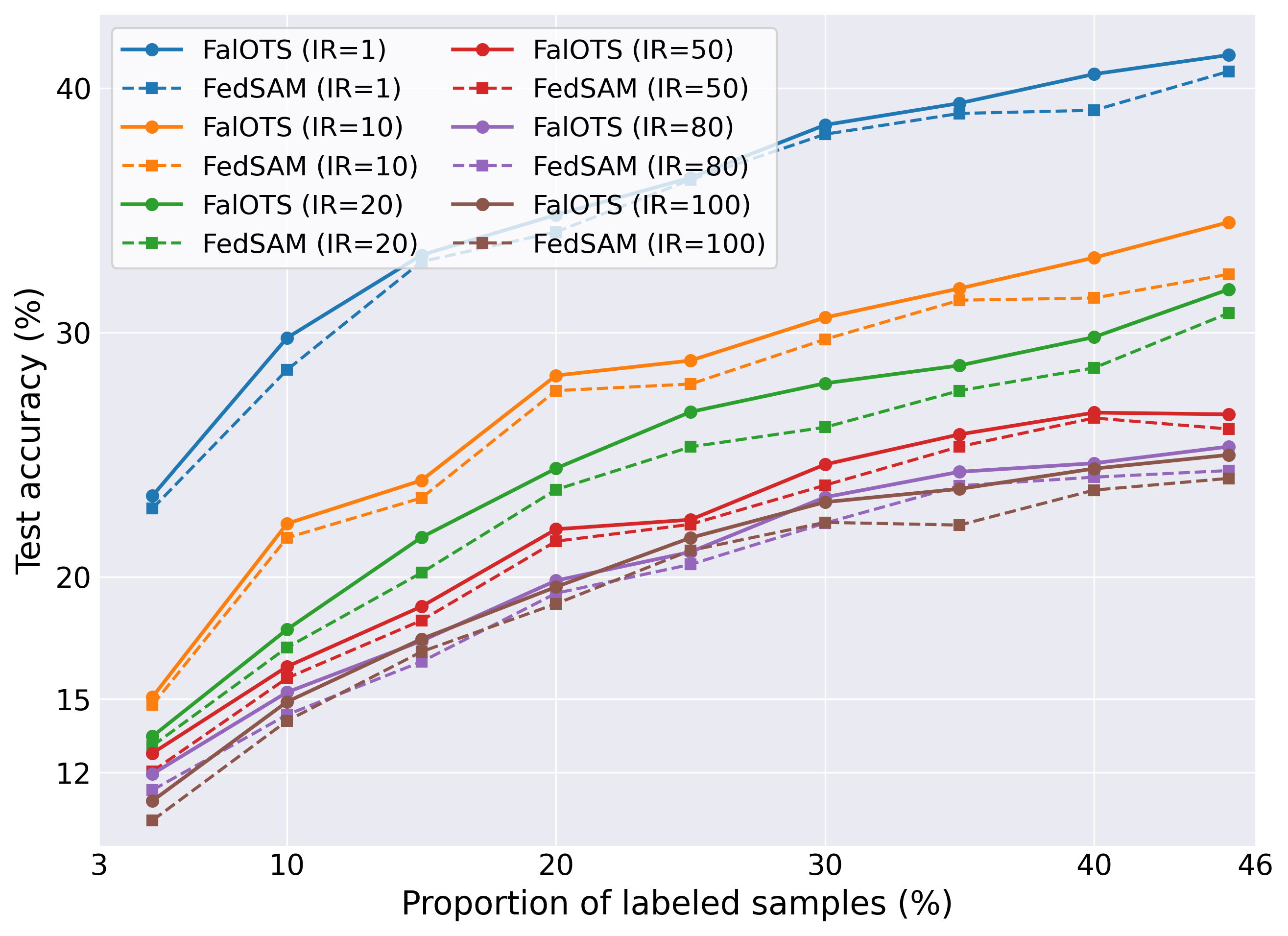} % Thay tên file ảnh của bạn
        % \vspace{-2mm}
        \caption{Impact of $\gamma$}
        \label{fig:impact_s}
    \end{subfigure}
    \hfill % Khoảng trống tự động đẩy các hình ra đều nhau
    % Subfigure (d)
    \begin{subfigure}[b]{0.245\textwidth}
        \centering
        \includegraphics[width=\textwidth]{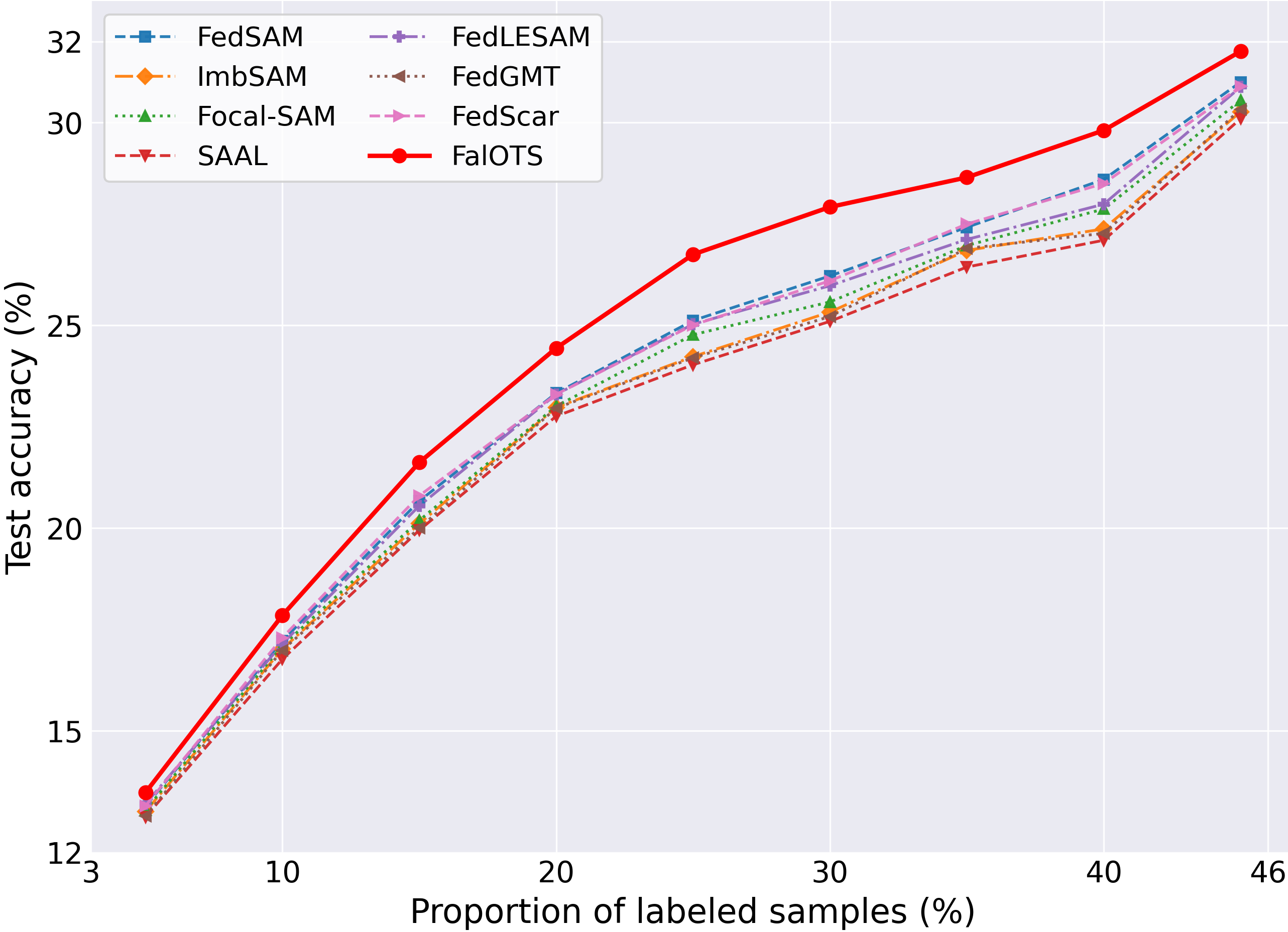}
        % \vspace{-2mm}
        \caption{Impact of matched $\rho$}
        \label{fig:impact_beta}
    \end{subfigure}
    \hfill
    % Subfigure (c)
    \begin{subfigure}[b]{0.245\textwidth}
        \centering
        \includegraphics[width=\textwidth]{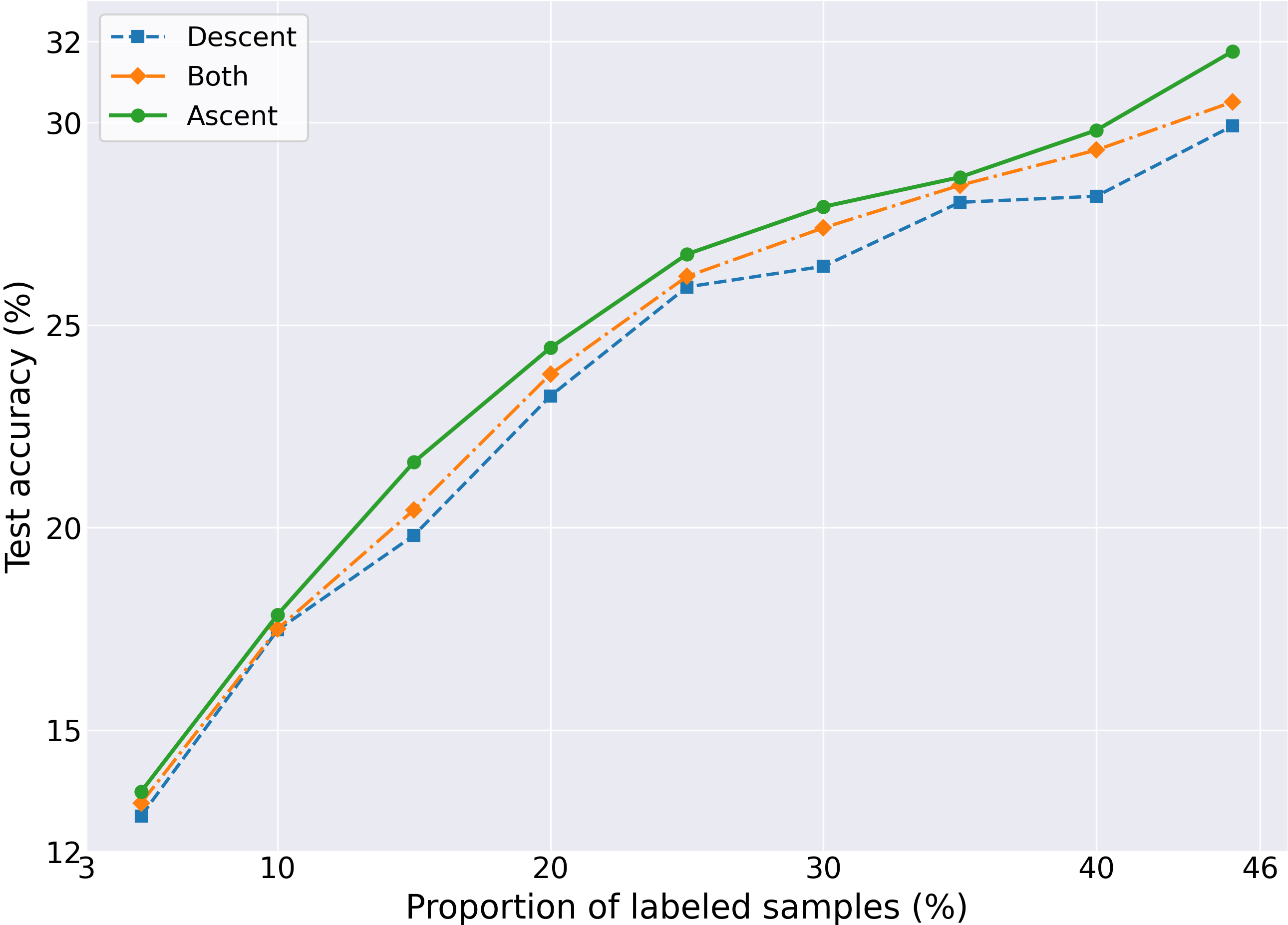}
        % \vspace{-2mm}
        \caption{Impact of target scope}
        \label{fig:impact_rho}
    \end{subfigure}
    \vspace{-6mm}
    \caption{Ablation studies for our proposed \texttt{FalOTS} on CIFAR-100 dataset}
    \label{fig:overall_impacts}
    \vspace{-3mm}
\end{figure*}

\paragraph{Impact of orthogonal target-aware correction.} Fig.~\ref{fig:impact_k} examines whether to retain the target-aware reweighted gradient component aligned with SAM empirical direction. The variant retaining that component improves over \texttt{FedSAM}, but using only the orthogonal correction gives larger gains. This indicates that preserving the component aligned with SAM direction may amplify pre-existing noise within SAM perturbation, particularly in severe global class imbalance. By ignoring this overlapping component, \texttt{FalOTS} offers a more complementary optimization signal. \rev{Keeping the parallel component only when it is negative would coincide with \texttt{FalOTS}: $\inner{\gtgt}{\ghat}$ was never negative in 15{,}840 probed steps (Appx.~\ref{sec:residual_geometry_appx}).}
% This supports the value of adding complementary target information while preserving the empirical-gradient component.

% We explore the effects of orthogonal target-aware correction in Fig. \ref{fig:impact_k}. When we retain component of the estimated target-risk gradient (Sec. \ref{sec:target_gradient}) that aligns with SAM direction (\textcolor{cyan}{blue line}), \texttt{FalOTS} still outperforms \texttt{FedSAM}; yet, these enhancements are relatively modest. We observe greater improvements over \texttt{FedSAM} with the orthogonal component only. This indicates that keeping component aligned with SAM direction may amplify pre-existing noise within SAM perturbation, particularly in severe global class imbalance. By ignoring this overlapping component, \texttt{FalOTS} offers more complementary optimization signal.

\paragraph{Impact of global class imbalance factor $\gamma$.} We vary $\gamma\in\{1,10,20,50,80,100\}$ to assess its sensitivity. Fig.~\ref{fig:impact_s} shows gains over \texttt{FedSAM} at every tested ratio, with the largest gains at $\gamma\in\{20,50\}$. As $\gamma$ increases, benchmarks are increasingly challenging, resulting in smaller yet still consistent gains over \texttt{FedSAM}.
We also examine the balanced case ($\gamma=1$), showing that \texttt{FalOTS} still improves over \texttt{FedSAM}, though the gains are less pronounced than those in imbalanced conditions (e.g., $\gamma=20$, $50$). A balanced pool ($\gamma=1$) does not imply that the labeled prior $\pemp$ equals $\ptgt$. Thus, this does not contradict the exact matched-prior reduction in Proposition~\ref{prop:preserve}.

\paragraph{Matched-radius comparison.} By Proposition~\ref{prop:preserve}, the total perturbation norm of \texttt{FalOTS} is $\rho\sqrt2$ when both directions are nonzero. To examine whether simply enlarging the perturbation explains its gains, we increase each SAM-based baseline's selected radius from $\rho$ to $\rho\sqrt{2}$, where $\rho$ is the optimal hyperparameter for each method specified in Appx. \ref{sec:baseline_imp_appx}. Fig.~\ref{fig:impact_beta} shows that these enlarged-radius baselines do not close the gap to \texttt{FalOTS}. This supports the importance of perturbation direction beyond a simple radius increase. Since the starting radius is selected separately for each method, this is a radius-scaling control rather than necessarily an exact equal-norm comparison across methods.

\paragraph{Impact of target scope.} We apply the orthogonal target-aware correction during ascent, descent, or both stages (Fig.~\ref{fig:impact_rho}). Ascent-only correction gives the best results; applying it during descent, alone or together with ascent, gives lower accuracy. These results support using target-aware information to construct the perturbation while retaining the unweighted empirical objective for descent. 
% The descent gradient itself changes because it is evaluated at the corrected perturbed point.

\paragraph{\rev{Comparison with simpler reweighting alternatives.}}
\rev{Tab.~\ref{tab:simple_alternatives} isolates the orthogonal construction against the simplest uses of the same weights $w$: SAM whose ascent direction is the target-weighted gradient (\texttt{W-SAM}), SAM with weighted ascent and descent (\texttt{CB-SAM}), class-balanced SGD on the weighted loss (\texttt{CB-SGD}) and the Ratio Loss of \citet{wang2021addressing}, under the same acquisition rule, radius grid and seeds (all budgets and more variants in Appx.~\ref{sec:simple_alt_appx}). Overall, FalOTS is the best single method in all four settings, and the comparison isolates the orthogonal construction itself, rather than the class weights or the additional gradient evaluation, as the source of the improvement. \texttt{FalOTS} also stays ahead of \texttt{FedSAM} given $1.5\times$ rounds (Tab.~\ref{tab:equal_compute}), and the Ratio Loss is complementary.}

\paragraph{\rev{Verifying the mechanism.}}
\rev{Eq.~\ref{eq:target-relative} predicts a lower one-step target risk than SAM when $A_\perp=\inner{Hr}{u}>0$. We measure $A_\perp$ with Hessian-vector products along full FAL runs ($\gamma=20$, $\alpha=0.1$; 7{,}920 probed local steps per dataset), with $r$ the gradient of a held-out class-balanced loss, and the paired one-step difference $\Delta=\Rtgt(\theta^+_{\texttt{FalOTS}})-\Rtgt(\theta^+_{\mathrm{SAM}})$ from the same $\theta$ and mini-batch (Fig.~\ref{fig:curvature_residual}). Apart from the first round of each phase, where the model is re-initialized, the condition holds in 88.6\% (CIFAR-10) and 87.2\% (CIFAR-100) of the steps, $\Delta<0$ in 87.1\% and 91.8\%, and $\mathrm{sign}(\Delta)=\mathrm{sign}(-A_\perp)$ in 93.2\% and 89.3\%. The residual does not vanish: the median $\norm v/\norm{\gtgt}$ is 0.56 and 0.53, its minimum on CIFAR-100 is 0.25, and $\inner{\gtgt}{\ghat}<0$ never occurred (Appx.~\ref{sec:residual_geometry_appx}). Also, per-class results (Fig.~\ref{fig:per_class}) show that top-3 rarest CIFAR-10 classes improve by 1.70--3.40 pp over \texttt{FedSAM}, while head classes are preserved in performance; it is also similar on CIFAR-100.}

\begin{table}[t]
\caption{\rev{Simpler reweighting alternatives: accuracy (\%) at the 45\% budget, $\gamma=20$, five seeds. \textbf{Bold}: best single method.}}
\vspace{-4mm}
\label{tab:simple_alternatives}
\begin{center}
\scalebox{0.58}{
\setlength{\tabcolsep}{5pt}
\begin{tabular}{ll|cc|cc}
\toprule
& & \multicolumn{2}{c|}{CIFAR-10} & \multicolumn{2}{c}{CIFAR-100} \\
Weights act on & Method & $\alpha=0.1$ & $\alpha=100$ & $\alpha=0.1$ & $\alpha=100$ \\
\midrule
-- & \texttt{FairFAL} (SGD) & 60.46 & 64.53 & 29.24 & 30.03 \\
descent & \texttt{CB-SGD}: SGD on the weighted loss $L_w$ & 60.12 & 64.27 & 29.16 & 29.74 \\
\midrule
-- & \texttt{FedSAM} & 62.04 & 66.91 & 30.73 & 31.18 \\
ascent (replace) & \texttt{W-SAM}: $\epsilon=\rho\,\gtgt/\norm{\gtgt}$ & 62.40 & 66.69 & 30.94 & 31.36 \\
ascent + descent & \texttt{CB-SAM}: SAM on $L_w$ & 61.83 & 67.12 & 30.59 & 30.97 \\
descent & \texttt{FedSAM} + Ratio Loss & 62.27 & 67.14 & 30.88 & 31.26 \\
\midrule
\rowcolor{tasamblue}
ascent (orthogonal) & \texttt{FalOTS} & \textbf{63.28} & \textbf{68.28} & \textbf{31.95} & \textbf{31.63} \\
ascent (orth.) + descent & \texttt{FalOTS} + Ratio Loss & 63.49 & 68.45 & 32.17 & 31.79 \\
\bottomrule
\end{tabular}}
\end{center}
\vspace{-5mm}
\end{table}

% \paragraph{Impact of correction strength.} Test with various $psi$ value -> Move to appendix

%% file: sections/2-related.tex
\vspace{-2mm}
\section{Related Work}
\label{sec:related}

% \paragraph{Federated active learning (FAL).} FAL integrates AL into FL to facilitate label-efficient model training while adhering to privacy constraints. Early studies~\citep{ahmed2020active, ahn2024federated, wu2022federated} directly applied centralized active learning strategies using either a global or a local model. However, these single-model approaches tend to degrade quickly under significant client heterogeneity. Recent methods~\citep{kafal, chen2024think, logo, ifal, fairfal} have therefore adopted hybrid designs that combine global and local signals. For instance, LoGo~\citep{logo} performs local clustering followed by a global uncertainty scoring process, while KAFAL~\citep{kafal} and IFAL~\citep{ifal} leverage prediction discrepancies between global and local models to guide data acquisition. More recently, FairFAL~\citep{fairfal} enables adaptive selection between global and local query models by inferring local-global divergence through lightweight prediction discrepancy. However, these methods have mainly focused on active learning through acquisition-function design and have not explored optimization, which we investigate in this study.

\paragraph{Federated active learning (FAL).} FAL integrates AL into FL to facilitate label-efficient model training without centralizing raw examples. Early studies~\citep{ahmed2020active, ahn2024federated, wu2022federated} directly applied centralized active learning strategies using either a global or a local model. However, these single-model approaches tend to degrade quickly under significant client heterogeneity. Recent methods~\citep{kafal, chen2024think, logo, ifal, fairfal} have therefore adopted hybrid designs that combine global and local signals. For instance, LoGo~\citep{logo} performs local clustering followed by a global uncertainty scoring process, while KAFAL~\citep{kafal} and IFAL~\citep{ifal} leverage prediction discrepancies between global and local models to guide data acquisition. More recently, FairFAL~\citep{fairfal} enables adaptive selection between global and local query models by inferring local-global divergence through lightweight prediction discrepancy. These methods primarily improve acquisition through the choice of query signals and models. Our contribution is complementary: \texttt{FalOTS} targets local sharpness-aware training to account for the aggregate labeled-target prior mismatch, enhancing the model generalization under global class imbalance.

% \paragraph{Sharpness-Aware Optimization in FL.}  
% SAM~\citep{sam} focuses on finding parameters for which the empirical loss remains low within a local neighborhood. FedSAM~\citep{fedsam1, fedsam2} and related methods, including FedGamma~\citep{fedgamma}, FedLESAM~\citep{fedlesam}, FedSMOO~\citep{fedsmoo}, FedGMT~\citep{fedgmt} and FedScar~\citep{fedscar}, adapt successfully SAM for heterogeneous clients in FL. These approaches primarily address the mismatch between local and global optimization and the quality of perturbation estimation in a federated context. In contrast, \texttt{FalOTS} tackles a different issue: even when the federation is nearly independent and identically distributed (i.i.d.), the overall training distribution, which we call global class imbalance, can still differ from a specified target distribution. Our proposed orthogonal target-aware correction targets global class imbalance by preserving the SAM perturbation and represents the steepest target-aware direction that is first-order neutral to the training loss.

\paragraph{Sharpness-Aware Optimization in FL.}  
SAM~\citep{sam} focuses on finding parameters for which the empirical loss remains low within a local neighborhood. FedSAM~\citep{fedsam1, fedsam2} and related methods, including FedGamma~\citep{fedgamma}, FedLESAM~\citep{fedlesam}, FedSMOO~\citep{fedsmoo}, FedGMT~\citep{fedgmt} and FedScar~\citep{fedscar}, adapt SAM to heterogeneous clients in FL. These approaches primarily address the mismatch between local and global optimization and the quality of perturbation estimation in a federated context. \texttt{FalOTS} instead addresses the aggregate class-prior mismatch encountered in FAL settings under severe global class imbalance, which can persist even under nearly i.i.d. client partitions. It preserves SAM empirical-gradient component and adds the steepest unit target-aware direction that is first-order neutral to the empirical loss, whenever the orthogonal residual is nonzero.

%% file: sections/7-conclusion.tex
\vspace{-2mm}
\section{Conclusion}
\label{sec:conclusion}

% In this paper, we study global class imbalance issue in FAL by exploring the loss landscape and model generalization instead of the acquisition methods typically highlighted in prior studies. We propose a new algorithm, \texttt{FalOTS}, an orthogonal, target-aware correction to the SAM perturbation direction (ascent step) that guides optimization toward flatter minima.
% \texttt{FalOTS} achieves SOTA performance across datasets, both in non-i.i.d. and near-i.i.d. client partitions. The gains observed at near-i.i.d. client partitions show that these results go beyond a response to federated heterogeneity. This highlights the importance of addressing global class imbalance in the design of acquisition and aggregation processes, as well as when defining the local adversary in sharpness-aware optimization.

We study global class imbalance in FAL through the local training objective. We propose \texttt{FalOTS}, which uses the current global labeled prior to add an orthogonal, target-aware correction to SAM perturbation while retaining the unweighted descent objective. We establish the correction's geometric properties and provide conditions for a favorable one-step target-risk comparison with SAM. Experiments show improved global model accuracy over FAL baselines using SGD- and SAM-based optimizers, including under nearly i.i.d. client partitions. This supports accounting for the evolving labeled-target prior mismatch during local training, alongside acquisition design.
% The exact target-gradient interpretation requires label shift and support overlap, and the convergence results concern empirical stationarity within a fixed acquisition phase. 
Handling within-class acquisition bias and characterizing target-risk behavior across phases remain open directions.

%% file: sections/appendix.tex
% APPENDIX

% In this supplementary section, we provide additional experimental details and visualizations that offer further insights into the main content presented in the paper. Additionally, we discuss the limitations of our work and outline potential future directions for improvement.
\clearpage

% ---------- Appendix title ----------
\begin{center}
    {\LARGE\bfseries Appendix\par}

    \vspace{0.8em}

    % \begin{minipage}{0.96\linewidth}
    %     % \centering
    %     This appendix includes several supporting materials for the main paper, organized as follows:
    % \end{minipage}
\end{center}

This appendix includes several supporting materials for the main paper, organized as follows:

\vspace{0.4em}
\noindent\rule{\linewidth}{0.4pt}
\par\vspace{1.2em}

% ---------- Appendix overview ----------
\noindent
\textbf{Appendix Overview.}\quad

\begin{itemize}[
    leftmargin=1.5em,
    itemsep=0.5em,
    topsep=0.6em,
    parsep=0pt
]
    \item \textbf{Extended Related Work}
    (Appendix~\ref{sec:related_appx}):
    reviews related advances in federated learning,
    active learning, and sharpness-aware optimization.

    \item \textbf{Comprehensive Notation Table}
    (Appendix~\ref{sec:notation_appx}):
    summarizes the symbols and definitions used throughout
    the paper.

    \item \textbf{Visualization of Local Data Distributions}
    (Appendix~\ref{sec:data_dist_appx}):
    illustrates how client heterogeneity and global class
    imbalance affect the distribution of examples across clients.

    \item \textbf{Within-Phase Convergence Analysis}
    (Appendix~\ref{sec:convergence_appx}):
    establishes empirical stationarity bounds under exact
    and stochastic local-gradient updates within a fixed
    acquisition phase.

    \item \textbf{Complete Proofs of the Propositions}
    (Appendix~\ref{sec:proof_appx}):
    provides proofs of the target-gradient identity,
    perturbation properties, and first-order comparison with SAM.

    \item \textbf{Detailed Experimental Setups \& Additional Results}
    (Appendix~\ref{sec:experiment_appx}):
    describes datasets, training settings, baseline configurations,
    and additional results supporting the main experiments.

    \item \textbf{\texttt{FalOTS} Algorithm}
    (Appendix~\ref{sec:algorithm_appx}):
    presents the client-side procedure for constructing
    the perturbation and updating the model.

    \item \textbf{Verification of the Target-Aware Sharpness Motivation}
    (Appendix~\ref{sec:motivation_verification_appx}): verify our observation that motivates our proposed orthogonal target-aware correction.

    \item \textbf{Additional Ablation Studies}
    (Appendix~\ref{sec:additional_ablation_appx}):
    examines the effects of FL frameworks, acquisition strategies,
    model architectures, and training configurations.

    \item \rev{\textbf{Additional Experiments from the Revision} (Appendix~\ref{sec:revision_appx}): simpler reweighting alternatives, verification of the curvature condition, residual-geometry diagnostics, residual thresholding, equal-compute comparison, and category-specific results.}

    \item \textbf{Limitations and Discussion} (Appendix~\ref{sec:limit_discuss}): discusses limitations of the proposed method and open directions to enhance it.
\end{itemize}

\vspace{0.4em}
\noindent\rule{\linewidth}{0.4pt}
\par\vspace{1em}

\section{Extended Related Work}
\label{sec:related_appx}

\paragraph{Federated learning (FL).} FL allows multiple clients to collaboratively train a shared model without the need to exchange raw data. The foundational framework for FL was established by \texttt{FedAvg}~\citep{fedavg}, but its performance significantly declines when faced with statistical heterogeneity, particularly with non-i.i.d. (independent and identically distributed) data. To address this issue, previous research has identified three main approaches. 
Regularization-based approaches~\citep{li2020federated, scaffold, guo2023fedbr, Huang_2023_CVPR} aim to constrain local updates or feature representations in order to reduce client drift. Aggregation-based methods~\citep{jiang2023fair, benteng2023federated, rehman2023dawa, zhang2023federated} adjust client contributions based on divergence or data quality. Personalized FL~\citep{chen2021personalized, wang2022personalizing, ye2023heterogeneous} further decouples global and client-specific components to improve adaptability across heterogeneous distributions. In addition to these standard approaches, FL has also been extended to semi-supervised~\citep{liang2022rscfed, bai2024combating}, multi-task~\citep{smith2017federated, marfoq2021federated}, continual~\citep{yoon2021federated, shenaj2023asynchronous}, and domain-adaptive~\citep{jia2024dapperfl, xiao2025unsupervised} learning, showcasing its versatility in real-world applications.

\paragraph{Active learning (AL).} AL aims to reduce the costs of annotation by selectively querying the most informative samples from an unlabeled pool. Existing methods can be categorized into three main groups. Uncertainty-based approaches~\citep{lc, margin, gal2016dropout, yoo2019learning, alfa-mix} focus on ambiguous samples that lie near the decision boundary. This uncertainty is typically measured using methods such as entropy~\citep{entropy} or margin~\citep{margin}. Diversity-based strategies~\citep{gcnal, kutsuna2012active, nguyen2004active, coreset, urner2013plal} such as Coreset~\citep{coreset} concentrate on selecting representative points that cover the feature space effectively. Hybrid methods~\citep{badge, prabhu2021active, wang2023mhpl, yuan2023bi3d, zong2025rethinking} combine both uncertainty and diversity strategies. A well-known example of this is \texttt{BADGE}~\citep{badge}, which employs a two-stage process of uncertainty-diversity balanced sampling. Recent developments have expanded active learning into low-budget~\citep{bae2024generalized, hacohen2023select}, semi-supervised~\citep{gao2020consistency, huang2021semi}, and cross-domain~\citep{werner2024cross} scenarios.

\paragraph{Federated active learning (FAL).} FAL integrates AL into FL to facilitate label-efficient model training while adhering to privacy constraints. Early studies~\citep{ahmed2020active, ahn2024federated, wu2022federated} directly applied centralized active learning strategies using either a global or a local model. However, these single-model approaches tend to degrade quickly when faced with significant client heterogeneity. Recent methods~\citep{kafal, chen2024think, logo, ifal, fairfal} have therefore adopted hybrid designs that combine global and local signals. For instance, LoGo~\citep{logo} performs local clustering followed by a global uncertainty scoring process, while KAFAL~\citep{kafal} and IFAL~\citep{ifal} leverage prediction discrepancies between global and local models to guide data acquisition. More recently, FairFAL~\citep{fairfal} enables adaptive selection between global and local query models by inferring local-global divergence through lightweight prediction discrepancies. These methods primarily improve acquisition through the choice of query signals and models. Our contribution is complementary: \texttt{FalOTS} targets local sharpness-aware training to account for the aggregate labeled-target prior mismatch, enhancing the model generalization under global class imbalance.

%------------------------------------------------------------------------------
%  Notation table.  Place first in the appendix, e.g. as Appendix A, and add
%      Table~\ref{tab:notations} in the appendix collects the notation.
%  to the end of Section 2.1.
%  Every symbol below is one that actually appears in the paper; symbol names
%  match the macros in the preamble (\pemp, \ptgt, \ghat, \gtgt, \gemp, ...).
%------------------------------------------------------------------------------
\begin{table}[t]
\caption{Summary of frequently used notations.}
\label{tab:notations}
\centering
\small
\renewcommand{\arraystretch}{1.08}
\begin{tabularx}{\textwidth}{@{}lX@{}}
\toprule
\textbf{Symbol} & \textbf{Description} \\
\midrule
\multicolumn{2}{@{}l}{\emph{Federated active learning setup}}\\
$K$ & Total number of clients \\
$C$ & Number of classes \\
$\mathcal{P}_k$ & Full data pool of client $k$, containing labeled and unlabeled examples \\
$\mathcal{L}_k$ & Labeled subset of client $k$, $\mathcal{L}_k\subseteq\mathcal{P}_k$ \\
$\mathcal{U}_k$ & Unlabeled remainder, $\mathcal{U}_k=\mathcal{P}_k\setminus\mathcal{L}_k$ \\
$n_k$ & Number of labeled examples at client $k$, $n_k=|\mathcal{L}_k|$ \\
$q_k$ & Client weight in the aggregate empirical objective, $q_k=n_k/\sum_j n_j$ \\
$b$ & Labeled fraction, $b=\sum_k|\mathcal{L}_k|/\sum_k|\mathcal{P}_k|$; indexes the training phase \\
$T$, $E$ & Communication rounds per training phase and local epochs per round, respectively \\
$\theta\in\R^P$ & Model parameters; $P$ is the parameter count \\
$L(\theta)$ & Aggregate empirical loss on labeled data, $L(\theta)=\sum_k q_kL_k(\theta)$ \\
$L_k(\theta)$ & Local empirical loss of client $k$ \\
$\eta$ & Local learning rate \\
$\gamma$ & Global class imbalance factor: largest-to-smallest class-count ratio in the pooled data \\
$\alpha$ & Dirichlet concentration controlling client heterogeneity; smaller values induce more heterogeneous partitions \\
\midrule
\multicolumn{2}{@{}l}{\emph{Class priors and weighted objectives}}\\
$\pi_k$ & Class prior of client $k$'s labeled set \\
$\pemp$ & Aggregate labeled class prior, $\pemp=\sum_k q_k\pi_k$ \\
$\ppool$ & Class prior of the full pooled data across clients, including labeled and unlabeled examples \\
$\ptgt$ & Desired target class prior; uniform for a class-balanced target \\
$\Rtgt(\theta)$ & Target surrogate risk, $\E_{(x,y)\sim P_{\mathrm{tgt}}}\ell(\theta;x,y)$ \\
% $\Rhead(\theta)$ & Risk restricted to the most frequent third of classes \\
$w(y)$ & Class-prior ratio on the labeled support, defined in Eq.~\ref{eq:weights} \\
$\mathcal B$, $n$ & Labeled mini-batch and its size, $n=|\mathcal B|$ \\
$S_w$ & Total mini-batch weight, $S_w=\sum_{i=1}^{n}w(y_i)$ \\
$L_w(\theta)$ & Self-normalized weighted mini-batch loss, defined when $S_w>0$ \\
\midrule
\multicolumn{2}{@{}l}{\emph{Perturbation geometry}}\\
$\rho$ & Perturbation budget per component \\
$\epsilon$ & Parameter perturbation; $\epsilon_{\mathrm{SAM}}=\rho\ghat$ and $\epsilon_{\texttt{FalOTS}}=\rho\ghat+\rho u$ \\
$\gemp$ & Gradient of the empirical objective used in the perturbation step \\
$\gtgt$ & Target-weighted gradient $\nabla L_w(\theta)$ when $S_w>0$; zero otherwise \\
$\ghat$ & Normalized empirical direction, $\gemp/\norm{\gemp}$ when $\gemp\neq0$; zero otherwise \\
$v$ & Orthogonal residual, $v=\gtgt-\inner{\gtgt}{\ghat}\ghat$ \\
$u$ & Normalized residual, $u=v/\norm{v}$ when $v\neq0$; zero otherwise \\
\midrule
\multicolumn{2}{@{}l}{\emph{Analysis}}\\
$H(\theta)$ & Hessian of the empirical objective under consideration \\
$\Lambda$ & Smoothness constant (Lipschitz constant of the gradient) \\
$J$ & Number of local gradient updates per client per communication round in the analysis \\
$R$ & Number of communication rounds in the within-phase analysis \\
$\tau$ & Effective round step budget, $\tau=\eta J$ \\
$q_2$ & Squared-weight sum appearing in aggregation-noise bounds, $q_2=\sum_kq_k^2$ \\
\bottomrule
\end{tabularx}
\end{table}

\paragraph{Sharpness-Aware Optimization in Federated Learning.}  
SAM~\citep{sam} focuses on finding parameters for which the empirical loss remains low within a local neighborhood. FedSAM~\citep{fedsam1, fedsam2} and related methods, including FedGamma \citep{fedgamma}, FedLESAM~\citep{fedlesam}, FedSMOO \citep{fedsmoo}, FedGMT~\citep{fedgmt} and FedScar~\citep{fedscar}, adapt SAM for heterogeneous federated training. The primary motivation behind these approaches is to address the mismatch between local and global optimization, as well as the quality of perturbation estimation in a federated context. In contrast, \texttt{FalOTS} tackles a different issue in FAL setting under severe global class imbalance: even when the federation is nearly independent and identically distributed (i.i.d.), the overall training distribution can still exhibit global class imbalances when compared to a specified target distribution. \texttt{FalOTS} preserves SAM empirical-gradient component and adds the steepest unit target-aware direction that is first-order neutral to the empirical loss, whenever the orthogonal residual is nonzero

\paragraph{Long-tailed learning and class-aware SAM.}
Long-tailed recognition is often addressed through methods such as class re-weighting, margin modification, or logit adjustment \citep{cui2019class, cao2019learning, menon2020long}. Approaches like ImbSAM \citep{imbsam} and Focal-SAM \citep{focalsam} make SAM class-aware in various ways. However, our method is not merely another tail emphasis technique; it leverages an explicit train-target prior mismatch to estimate a target gradient. \texttt{FalOTS} introduces only the component of the gradient that is orthogonal to the empirical SAM direction, thereby preserving the original first-order component of SAM rather than replacing it.

\paragraph{\rev{Global class imbalance in FL.}}
\rev{Class imbalance in FL has a global component, the long-tailed class distribution of the union of client data, and a local one, the mismatch between the clients' class distributions. Both degrade the global model, and imbalance remedies applied only within clients need not repair the global component~\citep{xiao2021experimental}. Methods for the global component act on the training objective. \citet{wang2021addressing} infer the class composition of each round's training data with a privacy-preserving monitor and switch to a Ratio Loss once a persistent imbalance is detected. FedLC~\citep{zhang2022fedlc} calibrates the logits by the per-class label probabilities on each client, targeting label-distribution skew. CReFF~\citep{ijcai2022p308} re-trains only the classifier at the server, on balanced synthetic ``federated features'' whose gradients are matched to those of the clients' real data. \citet{zhang2023federated-2} replace the accuracy-oriented objective with the AUC score, which is insensitive to the class prior, and optimize it for binary classification as a federated compositional minimax problem with a local stochastic compositional gradient method.}

\rev{\texttt{FalOTS} differs from these methods in three respects. First, these methods correct the descent objective: the loss, the gradient weights, the classifier or the metric. Under SAM, the labeled-target mismatch also enters through the perturbation direction, which follows the head-dominated empirical gradient (Eq.~\ref{eq:motiv-decomp}); \texttt{FalOTS} corrects this direction and leaves the descent objective unweighted. Second, in FAL, acquisition changes the labeled class prior at every phase, and the aggregate labeled prior stays skewed even under imbalance-aware acquisition such as \texttt{FairFAL}~\citep{fairfal} (Fig.~\ref{fig:acquisition_skew}); \texttt{FalOTS} recomputes its class weights at each phase from the clients' labeled class histograms. Third, they target a balanced test distribution or an imbalance-insensitive metric, whereas \texttt{FalOTS} takes an explicit target prior $\ptgt$, which can also be non-uniform (Tab.~\ref{tab:target_distribution_ablation}).}

\begin{figure}[t]
\centering
\includegraphics[width=\textwidth]{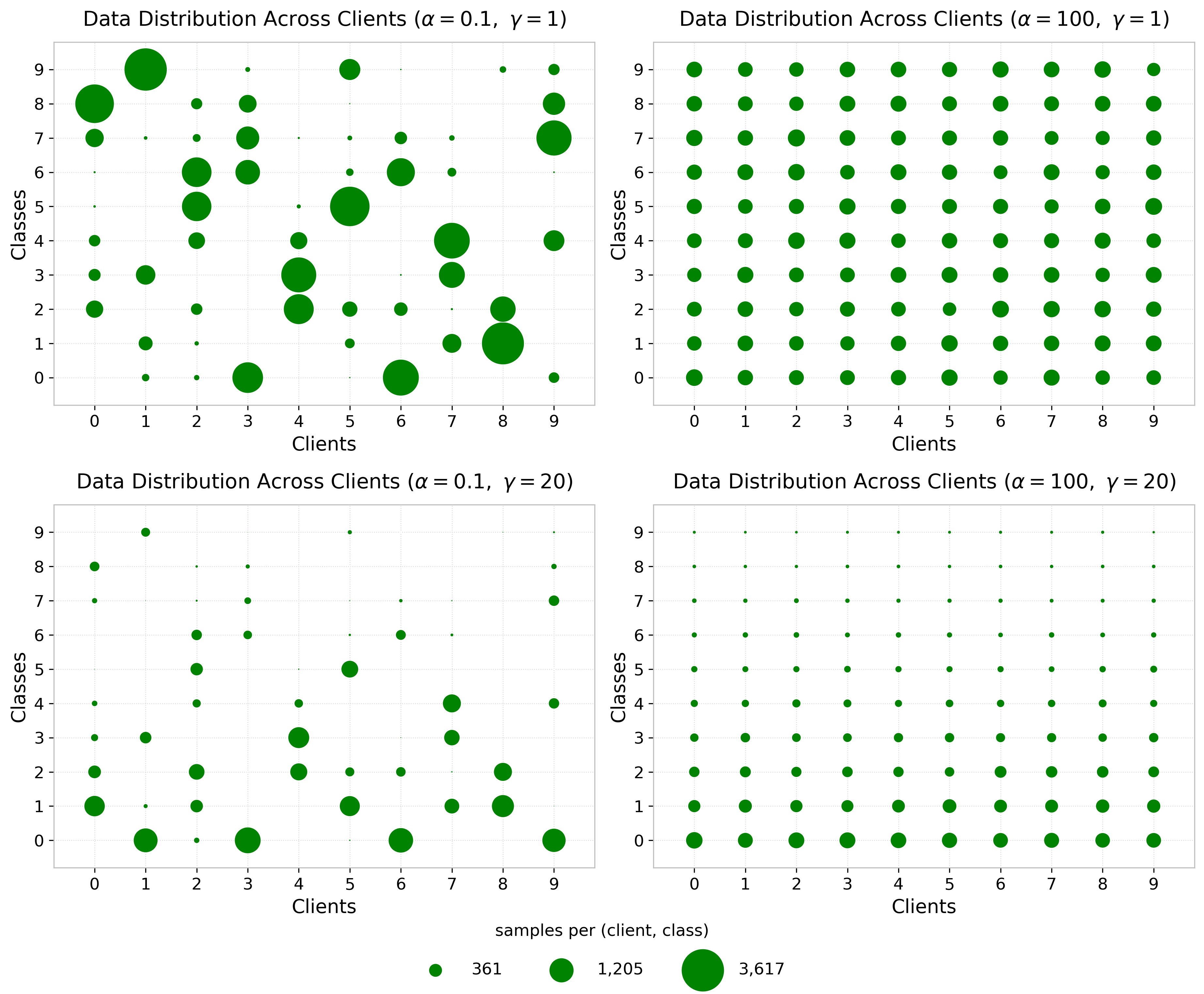}
\caption{Visualization of data distributions on CIFAR-10 under the four ($\alpha$, $\gamma$) in our experiments. These plots demonstrate how client heterogeneity and global class imbalance together influence the federated data landscape.}
\label{fig:data-dist}
\end{figure}

\section{Comprehensive Notation Table}
\label{sec:notation_appx}

To enhance readability and ensure mathematical clarity, we summarize the commonly used symbols and their definitions in Tab. \ref{tab:notations}.

\section{Visualization of Local Data Distributions}
\label{sec:data_dist_appx}

Fig.~\ref{fig:data-dist} illustrates the federated data landscape influenced by two key factors explored throughout this work: the Dirichlet concentration parameter $\alpha$, which affects local client heterogeneity, and the imbalance ratio $\gamma$, which impacts global class imbalance. Each panel displays a $10 \times 10$ client-class matrix for CIFAR-10, where the area of the marker at position $(i,c)$ corresponds to the number of class-$c$ samples owned by client~$i$. 

% The partition is designed to equalize client budgets: every client possesses exactly $5,000$ samples when $\gamma=1$, and $1,702$ samples when $\gamma=20$. Thus, $\alpha$ only influences \emph{which} classes form that budget, not the total amount of data a client has. 
At $\alpha=100$, the distribution is nearly uniform, meaning every client observes all ten classes in equal proportions, and no client-class cell is left empty. Conversely, at $\alpha=0.1$, the distribution concentrates on a limited number of classes per client. This results in roughly one-third of the cells being empty. A single client may hold as many as $3,617$ samples of one class while having none from several others.

The rows in the matrix highlight the distinction between local class distribution and overall global imbalance. When $\gamma=1$, class totals are uniform. However, at $\gamma=20$, these totals decrease exponentially, causing every marker in the upper rows to shrink, regardless of the value of $\alpha$. 
Therefore, these two factors are orthogonal yet compounding: $\alpha$ dictates how much each local objective deviates from the global one, while $\gamma$ indicates the minimal contribution of the tail classes to either objective. The scenario of $(\alpha=0.1, \gamma=20)$ exemplifies a distribution where local supports are sparse amid an already tail-starved label distribution, leading to the most significant divergence between local and global loss geometry.

\section{Within-Phase Convergence Analysis}
\label{sec:convergence_appx}

\paragraph{Why conduct a within-phase analysis?}  
Federated active learning (FAL) generates a sequence of optimization problems that are indexed by the acquisition phase rather than solving a single, static objective. Within a given phase, the labeled sets $\{\mathcal L_k\}_{k=1}^{K}$ remain unchanged; consequently, the local objectives $L_k$, aggregation weights $q_k$, aggregate empirical loss $L$, and aggregate labeled prior $\pemp$ also remain constant throughout the training process. When the next acquisition boundary is reached, the addition of newly labeled examples alters these quantities, prompting our protocol to reinitialize the model before optimizing the expanded labeled sets. Therefore, a single acquisition phase serves as the natural unit for optimization analysis. We establish stationarity within a fixed phase without making convergence claims across phase boundaries. Any cross-phase result would necessitate additional assumptions that connect consecutive objectives, which are not required for the protocol being examined here.

\paragraph{Fixed-phase setting and scope.}
Condition on a single realized acquisition phase. The labeled sets, local
objectives, aggregate prior, and aggregation weights remain fixed throughout optimization.
We take $n_k>0$, $q_k=n_k/\sum_i n_i$, and
$L=\sum_kq_kL_k$, such that $q_k>0$ and $\sum_kq_k=1$.

Fix an initial parameter $\theta_0$ with suboptimality gap
$\Delta_0=L(\theta_0)-L^\star<\infty$, expectations reflect subsequent optimization randomness. For random initializations, the
stochastic statements hold with $\Delta_0=\E[L(\theta_0)]-L^\star<\infty$, while
the deterministic result holds conditionally for each realized instance.
These guarantees do not compare performance across distinct acquired datasets or imply convergence across phase boundaries, regardless of whether subsequent phases are warm-started or reinitialized.

We analyze full client participation and $J\ge1$ local gradient updates per
client per round, for $R\ge1$ rounds. The local learning rate $\eta>0$
and component perturbation radius $\rho\ge0$ remain constant within the analyzed trajectory.
Let $\tau=\eta J$ be the effective round step budget. All local descent steps
execute plain, unweighted gradient steps with stop-gradient perturbations.
While our experimental setup incorporates weight decay, learning-rate schedule,
and local epochs, where unequal dataset sizes may cause fixed local epochs to yield varying $J$ across clients, the theoretical results examine this equal-step abstraction rather than guaranteeing convergence for every implementation variant.

\paragraph{Proof strategy and interpretation.}
We bound the perturbation, local drift, and gradient discrepancy before
applying smooth descent and telescoping, following standard local-SGD/SAM analysis techniques
such as \texttt{FedSAM}~\citep{fedsam1}. All bounds are derived directly rather than imported from external SAM objectives or oracle assumptions.

The only method-specific input required is the pathwise perturbation bound
$\norm\epsilon\le\rho\sqrt2$; neither a label shift assumption nor an unbiased
target-gradient estimator is needed. The bounds establish empirical
stationarity in a best-iterate or averaged sense, rather than monotone decrease,
last-iterate convergence, target-risk convergence, or generalization.
Because any perturbation satisfying this norm bound fulfills the proof conditions,
these results establish local optimization stability rather than an explicit convergence speedup of the orthogonal direction over alternative bounded perturbations.

%------------------------------------------------------------------------------
\subsection{Assumptions and perturbation bound}
%------------------------------------------------------------------------------

\begin{assumption}[Smoothness and lower boundedness]
\label{ass:conv-smoothness}
Each $L_k:\R^P\to\R$ is differentiable, and there is a finite common constant $\Lambda>0$ such that
\begin{equation}
\norm{\nabla L_k(\theta)-\nabla L_k(\theta')}
\le
\Lambda\norm{\theta-\theta'},
\qquad
\forall\theta,\theta'.
\label{eq:conv-smoothness}
\end{equation}
The aggregate empirical objective $L$ is bounded below by $L(\theta)\ge L^\star> -\infty$ for all parameter configurations $\theta$. In particular, $L$ is also $\Lambda$-smooth.
\end{assumption}

\begin{assumption}[Bounded client gradient dissimilarity]
\label{ass:conv-heterogeneity}
There is a finite constant $\zeta\ge0$ such that, for all $\theta$,
\begin{equation}
\sum_{k=1}^{K} q_k
\norm{\nabla L_k(\theta)-\nabla L(\theta)}^2
\le
\zeta^2.
\label{eq:heterogeneity}
\end{equation}
\end{assumption}

These conditions serve as formal assumptions on the analyzed objectives, rather than properties established by the experimental class-imbalance ratio or Dirichlet concentration.
Specifically, the uniform dissimilarity bound acts as an additive heterogeneity assumption;
class-prior mismatch alone neither guarantees it nor specifies the parameter $\zeta$.
Similarly, global smoothness represents a theoretical idealization rather than an automatic property of non-smooth neural network architectures. The theoretical proofs require these bounds to hold strictly across all iterates, comparison points, and connecting line segments evaluated in the analysis.

The following property is the only method-specific ingredient required by
the convergence proofs.

\begin{lemma}[Uniform perturbation bound]
\label{lem:conv-perturbation}
For every well-defined \texttt{FalOTS} perturbation, including the
zero-gradient and zero-weight-sum conventions in Sec.~\ref{sec:method},
\begin{equation}
\norm{\epsilon_{k,j}^{r}}^2
=\rho^2\bigl(\norm{\ghat_{k,j}^{r}}^2+\norm{u_{k,j}^{r}}^2\bigr)
\le2\rho^2.
\label{eq:conv-perturbation-bound}
\end{equation}
The inequality holds pathwise even when the perturbation depends on the
current mini-batch.
\end{lemma}
\begin{proof}
If the empirical gradient is nonzero, its normalized direction $\ghat$ is a unit vector
and perpendicular to $u$ by construction ($u \perp \ghat$). If the empirical gradient is zero, we set $\ghat=0$, causing the inner product $\inner{\ghat}{u}$ to vanish. In both scenarios, the norm constraints $\norm\ghat,\norm u\in\{0,1\}$ hold strictly.
Expanding the squared norm of the combined perturbation $\norm{\rho\ghat+\rho u}^2$ yields:
% proves the identity and inequality.
% The argument is independent of how the finite target-weighted gradient
% was obtained.

$$\norm{\rho\ghat + \rho u}^2 = \rho^2 \norm{\ghat}^2 + 2\rho^2 \inner{\ghat}{u} + \rho^2 \norm{u}^2 = \rho^2 \left(\norm{\ghat}^2 + \norm{u}^2\right)$$

Because $\norm{\ghat}^2 \le 1$ and $\norm{u}^2 \le 1$, this identity directly implies the upper bound:$$\norm{\rho\ghat + \rho u}^2 \le 2\rho^2 \implies \norm{\epsilon} \le \rho\sqrt{2}$$This pathwise norm bound holds strictly regardless of how the finite target-weighted gradient $\gtgt$ was constructed or estimated.
\end{proof}

%------------------------------------------------------------------------------
\subsection{Exact local-gradient analysis}
\label{app:conv-deterministic}
%------------------------------------------------------------------------------

We first isolate the effect of deterministic optimization. In communication round $r$, all clients begin with $\theta_r$ and perform $J$ exact local updates.
\begin{equation}
\begin{aligned}
\theta_{k,0}^{r} &= \theta_r,\\
\theta_{k,j+1}^{r}
&=
\theta_{k,j}^{r}
-
\eta\nabla L_k\!\left(\theta_{k,j}^{r}+\epsilon_{k,j}^{r}\right),\\
\theta_{r+1}
&=
\sum_{k=1}^{K} q_k\theta_{k,J}^{r}.
\end{aligned}
\label{eq:fed-local-update}
\end{equation}
Recall that $\tau=\eta J$ denotes the effective local-step budget per communication
round.

\begin{theorem}[Exact-gradient within-phase stationarity]
\label{thm:convergence}
Under Assumptions~\ref{ass:conv-smoothness} and
\ref{ass:conv-heterogeneity}, suppose all $K$ clients participate and
$0<\tau\le1/(8\Lambda)$. Then the iterates in
Eq.~\ref{eq:fed-local-update} satisfy
\begin{equation}
\min_{0\le r<R}\norm{\nabla L(\theta_r)}^2
\le
\frac{1}{R}\sum_{r=0}^{R-1}\norm{\nabla L(\theta_r)}^2
\le
\frac{4\Delta_0}{\tau R}
+
20\Lambda^2\rho^2
+
54\Lambda^2\tau^2\zeta^2.
\label{eq:convergence}
\end{equation}
The bound is uniform over the class-weight vectors used to construct the
orthogonal directions.
\end{theorem}

For fixed $\rho$ and $\tau$, the bound establishes a limiting upper bound on
the averaged squared gradient of order
$O(\rho^2+\tau^2\zeta^2)$, for a fixed smoothness parameter $\Lambda$. This guarantee applies to the averaged gradient magnitude across rounds rather than implying that every individual iterate enters or permanently resides within such a neighborhood.
For a sequence of horizon-indexed runs on the same acquisition phase, choose
$\tau_R=c_\tau R^{-1/2}$ and $\rho_R=c_\rho R^{-1/2}$, where
$0<c_\tau\le1/(8\Lambda)$ and $c_\rho\ge0$ are fixed constants, and use
$\eta_R=\tau_R/J$ throughout each run. Then,

$$\frac{\Delta_0}{\tau_R R}=O(R^{-1/2})$$

while the other terms are $O(R^{-1})$.
Importantly, an upper bound $\tau_R=O(R^{-1/2})$ alone would not control the inverse
step-size term. These horizon-indexed parameters describe a sequence of fixed-length optimization runs rather than a dynamic, within-run decaying step-size schedule.

\subsubsection{Local drift}

Throughout the deterministic proof, we define 
\begin{equation}
g_r=\nabla L(\theta_r),
\qquad
h_{k,j}^{r}
=
\nabla L_k\!\left(\theta_{k,j}^{r}+\epsilon_{k,j}^{r}\right),
\label{eq:conv-gradient-defs}
\end{equation}
and we then define
\begin{equation}
D_{r,j}
=
\sum_{k=1}^{K}q_k
\norm{\theta_{k,j}^{r}-\theta_r}^2.
\label{eq:local-drift-def}
\end{equation}

\begin{lemma}[Local-model drift]
\label{lem:local-drift}
Under Assumptions~\ref{ass:conv-smoothness} and \ref{ass:conv-heterogeneity}, the updates in Eq.~\ref{eq:fed-local-update}, and $0<\tau=\eta J\le1/(8\Lambda)$, for every round $r$,
\begin{equation}
\max_{0\le j\le J}D_{r,j}
\le
6\tau^2\norm{g_r}^2
+
6\tau^2\zeta^2
+
12\tau^2\Lambda^2\rho^2.
\label{eq:local-drift-bound}
\end{equation}
\end{lemma}

\begin{proof}
By Assumption~\ref{ass:conv-smoothness} and Lemma~\ref{lem:conv-perturbation}, we have:
\begin{align}
\sum_kq_k\norm{h_{k,j}^{r}}^2
&\le
3\sum_kq_k\norm{\nabla L_k(\theta_r)}^2
+3\Lambda^2D_{r,j}
+6\Lambda^2\rho^2\\
&\le
3\norm{g_r}^2
+3\zeta^2
+3\Lambda^2D_{r,j}
+6\Lambda^2\rho^2,
\label{eq:local-gradient-second-moment}
\end{align}
where the second line employs the weighted variance identity:
\begin{equation}
\sum_kq_k\norm{\nabla L_k(\theta_r)}^2
=
\norm{g_r}^2
+
\sum_kq_k\norm{\nabla L_k(\theta_r)-g_r}^2.
\end{equation}
Because
$\theta_{k,j}^{r}-\theta_r=-\eta\sum_{s<j}h_{k,s}^{r}$, we can apply the Cauchy–Schwarz inequality to obtain:
\begin{equation}
D_{r,j}
\le
\eta^2j
\sum_{s<j}\sum_kq_k\norm{h_{k,s}^{r}}^2.
\label{eq:drift-recursion}
\end{equation}
Let $D_r^{\max}=\max_{j\le J}D_{r,j}$. Since $j\le J$ and
$\tau=\eta J$, Eqs.~\ref{eq:local-gradient-second-moment} and \ref{eq:drift-recursion} lead to:
\begin{equation}
D_r^{\max}
\le
\tau^2\!\left(
3\norm{g_r}^2+3\zeta^2+6\Lambda^2\rho^2
\right)
+
3\Lambda^2\tau^2D_r^{\max}.
\end{equation}
Under $\Lambda\tau\le1/8$, we have
$1-3\Lambda^2\tau^2\ge61/64>1/2$, which confirms the validity of Eq.~\ref{eq:local-drift-bound}. \end{proof}

\subsubsection{Round-gradient approximation}

We define the averaged perturbed local gradient as follows:
\begin{equation}
G_r
=
\frac{1}{J}\sum_{j=0}^{J-1}\sum_{k=1}^{K}q_k h_{k,j}^{r},
\qquad
\delta_r=G_r-g_r.
\label{eq:round-gradient-error}
\end{equation}

\begin{lemma}[Round-gradient approximation error]
\label{lem:round-gradient-error}
Under the hypotheses of Lemma~\ref{lem:local-drift},
\begin{equation}
\norm{\delta_r}^2
\le
4\Lambda^2\rho^2
+
12\Lambda^2\tau^2\norm{g_r}^2
+
12\Lambda^2\tau^2\zeta^2
+
24\Lambda^4\tau^2\rho^2.
\label{eq:round-gradient-error-bound}
\end{equation}
\end{lemma}

\begin{proof}
Utilizing the fact that $\sum_kq_k\nabla L_k(\theta_r)=g_r$, we can decompose $\delta_r$ as follows:
\begin{align}
\delta_r
={}&
\frac{1}{J}\sum_{j,k}q_k
\left[
\nabla L_k(\theta_{k,j}^{r}+\epsilon_{k,j}^{r})
-
\nabla L_k(\theta_{k,j}^{r})
\right]
\nonumber\\
&+
\frac{1}{J}\sum_{j,k}q_k
\left[
\nabla L_k(\theta_{k,j}^{r})
-
\nabla L_k(\theta_r)
\right].
\label{eq:round-error-decomposition}
\end{align}
By applying Jensen's inequality alongside the smoothness properties and Lemma~\ref{lem:conv-perturbation}, we establish that the squared norms of the two averages are bounded by $2\Lambda^2\rho^2$ and $\Lambda^2D_r^{\max}$, respectively. Consequently, we obtain:
\begin{equation}
\norm{\delta_r}^2
\le
4\Lambda^2\rho^2
+
2\Lambda^2D_r^{\max}.
\end{equation}
Substituting the results from Lemma~\ref{lem:local-drift} directly confirms the validity of Eq.~\ref{eq:round-gradient-error-bound}. \end{proof}

\subsubsection{Proof of Theorem~\ref{thm:convergence}}

\begin{proof}

By employing full participation and considering Eq.~\ref{eq:fed-local-update}, we obtain:
\begin{equation}
\theta_{r+1}
=
\theta_r-\tau G_r
=
\theta_r-\tau(g_r+\delta_r).
\label{eq:round-update}
\end{equation}
Utilizing the $\Lambda$-smoothness condition, we derive:
\begin{align}
L(\theta_{r+1})
&\le
L(\theta_r)
-\tau\norm{g_r}^2
-\tau\inner{g_r}{\delta_r}
+
\frac{\Lambda\tau^2}{2}
\norm{g_r+\delta_r}^2\\
&\le
L(\theta_r)
-\tau\left(\frac{3}{4}-\Lambda\tau\right)
\norm{g_r}^2
+
\tau(1+\Lambda\tau)\norm{\delta_r}^2,
\label{eq:round-descent}
\end{align}
where we employed the inequalities $-\inner{a}{b} \le \frac{1}{4} \norm{a}^2 + \norm{b}^2$ and $\norm{a + b}^2 \le 2\norm{a}^2 + 2\norm{b}^2$. The remaining coefficient of $-\tau\norm{g_r}^2$ after substituting
Lemma~\ref{lem:round-gradient-error} is bounded below by
\[
\frac34-\Lambda\tau-12(1+\Lambda\tau)\Lambda^2\tau^2
\ge\frac58-\frac{27}{128}=\frac{53}{128}\ge\frac14.
\]
Also $1+\Lambda\tau\le9/8$, giving
\begin{equation}
L(\theta_{r+1})
\le
L(\theta_r)
-
\frac{\tau}{4}\norm{g_r}^2
+
\frac{9\tau}{8}
\left(
4\Lambda^2\rho^2
+12\Lambda^2\tau^2\zeta^2
+24\Lambda^4\tau^2\rho^2
\right).
\label{eq:round-descent-final}
\end{equation}
Summing over \( r = 0,\ldots,R-1 \), applying \( L(\theta_R) \ge L^\star \), and dividing by \( \frac{\tau R}{4} \) yields:
\begin{equation}
\frac1R\sum_{r=0}^{R-1}\norm{g_r}^2
\le
\frac{4\Delta_0}{\tau R}
+
18\Lambda^2\rho^2
+
54\Lambda^2\tau^2\zeta^2
+
108\Lambda^4\tau^2\rho^2.
\end{equation}
Finally, since \( 108\Lambda^4\tau^2\rho^2 \le \frac{108}{64}\Lambda^2\rho^2 \) under the condition \( \Lambda \tau \le 1/8 \), the perturbation terms are at most \( 20\Lambda^2\rho^2 \). This completes the proof of Eq.~\ref{eq:convergence}.
\end{proof}

%------------------------------------------------------------------------------
\subsection{Stochastic mini-batch analysis with same-batch reuse}
\label{app:conv-stochastic}
%------------------------------------------------------------------------------

The update in Algorithm~\ref{alg:falots} constructs its perturbation and computes the descent gradient on the same mini-batch. As a result, the conditional unbiasedness of the perturbed stochastic gradient should not be presumed, as the perturbation is inherently data-dependent. Instead, we examine the same-batch update directly under a standard stochastic-gradient oracle at the unperturbed iterate, along with an almost-sure smoothness condition.

Let $\xi_{k,j}^{r}$ represent the mini-batch selected by client $k$ at the local step $(r,j)$, and define
\begin{equation}
g_k(\theta;\xi)
=
\nabla_\theta \ell_k(\theta;\xi)
\label{eq:stoch-gradient-def}
\end{equation}
as the corresponding mini-batch gradient.

\begin{assumption}[Stochastic mini-batch oracle]
\label{ass:stochastic-oracle}
Let $\mathcal F_{r,j}$ denote the history before drawing the current
mini-batches, including all current local parameters and the fixed acquisition-phase weights. The filtration includes all current draws and updates at the next
local step; at a round boundary it also includes the deterministic
aggregation and broadcast. Assume the gradient oracle is measurable. For every client $k$ and every $\mathcal F_{r,j}$-measurable parameter $\theta$, it holds that
\begin{align}
\E\!\left[g_k(\theta;\xi_{k,j}^{r})\mid\mathcal F_{r,j}\right]
&=
\nabla L_k(\theta),
\label{eq:stoch-unbiased}\\
\E\!\left[
\norm{g_k(\theta;\xi_{k,j}^{r})-\nabla L_k(\theta)}^2
\mid\mathcal F_{r,j}
\right]
&\le
\sigma^2.
\label{eq:stoch-variance}
\end{align}
Additionally, on a probability-one event the following holds
simultaneously for all parameter pairs for each realized mini-batch $\xi$:
\begin{equation}
\norm{g_k(\theta;\xi)-g_k(\theta';\xi)}
\le
\Lambda\norm{\theta-\theta'},
\qquad
\forall\theta,\theta',
\label{eq:sample-smoothness}
\end{equation}
For $k\ne l$, define the centered noises at the current local parameters
as $z_{k,j}^{r}$ in Eq.~\ref{eq:stoch-noise-def}, and assume
$\E[\inner{z_{k,j}^{r}}{z_{l,j}^{r}}\mid\mathcal F_{r,j}]=0$.
Conditional independence of the client mini-batch draws is sufficient.
Here $\sigma\ge0$ is a finite bound on the variance of a mini-batch
gradient, not of an individual-example gradient.
\end{assumption}

Eq.~\ref{eq:sample-smoothness} presents a condition that is stronger than the smoothness of the expected local objective, yet it is sufficient for managing the data-dependent displacement arising from reusing the perturbation batch. The conditional unbiasedness statement represents the standard abstraction for mini-batches with replacement; random reshuffling within an epoch generally does not satisfy conditional unbiasedness for the fixed full local objective and is not covered. The same oracle realization includes any stochastic augmentation or model randomness used for both gradient evaluations; reusing example indices alone need not ensure Eq.~\ref{eq:sample-smoothness} applies to their difference.

The same-batch stochastic local update is expressed as follows:
\begin{equation}
\begin{aligned}
\theta_{k,0}^{r} &= \theta_r,\\
\widehat h_{k,j}^{r}
&=
g_k\!\left(\theta_{k,j}^{r}+\epsilon_{k,j}^{r};\xi_{k,j}^{r}\right),\\
\theta_{k,j+1}^{r}
&=
\theta_{k,j}^{r}-\eta\widehat h_{k,j}^{r},\\
\theta_{r+1}
&=
\sum_{k=1}^{K}q_k\theta_{k,J}^{r},
\end{aligned}
\label{eq:stochastic-local-update}
\end{equation}
where $\epsilon_{k,j}^{r}$ can be any measurable function of $(\theta_{k,j}^{r}, \xi_{k,j}^{r})$ generated by \texttt{FalOTS}, and it consistently satisfies Lemma~\ref{lem:conv-perturbation}.

\subsubsection{A same-batch decomposition}

\begin{lemma}[Same-batch gradient decomposition]
\label{lem:same-batch-decomposition}
Under Assumption~\ref{ass:stochastic-oracle} and Lemma~\ref{lem:conv-perturbation}, define
\begin{align}
z_{k,j}^{r}
&=
g_k(\theta_{k,j}^{r};\xi_{k,j}^{r})
-
\nabla L_k(\theta_{k,j}^{r}),
\label{eq:stoch-noise-def}\\
d_{k,j}^{r}
&=
g_k(\theta_{k,j}^{r}+\epsilon_{k,j}^{r};\xi_{k,j}^{r})
-
g_k(\theta_{k,j}^{r};\xi_{k,j}^{r}).
\label{eq:stoch-displacement-def}
\end{align}
Then, we have the following decomposition:
\begin{equation}
\widehat h_{k,j}^{r}
=
\nabla L_k(\theta_{k,j}^{r})
+z_{k,j}^{r}
+d_{k,j}^{r},
\label{eq:same-batch-decomposition}
\end{equation}
with the properties:
\begin{equation}
\E[z_{k,j}^{r}\mid\mathcal F_{r,j}]=0,
\qquad
\E[\norm{z_{k,j}^{r}}^2\mid\mathcal F_{r,j}]\le\sigma^2,
\qquad
\norm{d_{k,j}^{r}}^2\le2\Lambda^2\rho^2.
\label{eq:same-batch-components}
\end{equation}
Note that no independence assumption between \(d_{k,j}^{r}\) and \(z_{k,j}^{r}\) is required.
\end{lemma}

\begin{proof}
The decomposition is derived algebraically. The first two properties in Eq.~\ref{eq:same-batch-components} follow from Assumption~\ref{ass:stochastic-oracle}. Regarding the last property, since the same realized mini-batch is involved on both sides of Eq.~\ref{eq:stoch-displacement-def}, we can apply Eq.~\ref{eq:sample-smoothness} and Lemma~\ref{lem:conv-perturbation} to obtain:
\begin{equation}
\norm{d_{k,j}^{r}}
\le
\Lambda\norm{\epsilon_{k,j}^{r}}
\le
\sqrt{2}\Lambda\rho.
\end{equation}
\end{proof}

\subsubsection{Client disagreement}

We define the virtual weighted average as follows:
\begin{equation}
\bar\theta_{r,j}
=
\sum_{k=1}^{K}q_k\theta_{k,j}^{r},
\qquad
q_2=\sum_{k=1}^{K}q_k^2,
\label{eq:virtual-average}
\end{equation}
ensuring that $\bar\theta_{r,0}=\theta_r$ and $\bar\theta_{r,J}=\theta_{r+1}$. Next, we introduce the pointwise client disagreement and its expectation, defined by
\begin{equation}
\mathcal D_{r,j}
=
\sum_{k=1}^{K}q_k
\norm{\theta_{k,j}^{r}-\bar\theta_{r,j}}^2,
\qquad
\bar D_{r,j}=\E[\mathcal D_{r,j}].
\label{eq:stoch-disagreement-def}
\end{equation}

\begin{lemma}[Stochastic local disagreement]
\label{lem:stoch-local-disagreement}
Under Assumptions~\ref{ass:conv-smoothness}, \ref{ass:conv-heterogeneity}, and
\ref{ass:stochastic-oracle}, for Eq.~\ref{eq:stochastic-local-update}, if $\tau=\eta J\le1/(8\Lambda)$, then for every
round $r$,
\begin{equation}
\max_{0\le j\le J}\bar D_{r,j}
\le
\frac{64}{15}\tau^2(\zeta^2+\sigma^2)
+
\frac{128}{15}\Lambda^2\tau^2\rho^2.
\label{eq:stoch-local-disagreement}
\end{equation}
\end{lemma}

\begin{proof}
Let
$\bar h_{r,j}=\sum_kq_k\widehat h_{k,j}^{r}$. The weighted variance is minimized at the weighted mean. By conditioning on $\mathcal F_{r,j}$ and selecting the comparison vector $\nabla L(\bar\theta_{r,j})$, we derive:
\begin{align}
\sum_kq_k\E\!\left[
\norm{\widehat h_{k,j}^{r}-\bar h_{r,j}}^2
\mid\mathcal F_{r,j}
\right]
&\le
\sum_kq_k\E\!\left[
\norm{\widehat h_{k,j}^{r}-\nabla L(\bar\theta_{r,j})}^2
\mid\mathcal F_{r,j}
\right]\\
&\le
4\Lambda^2\mathcal D_{r,j}
+4\zeta^2
+8\Lambda^2\rho^2
+4\sigma^2.
\label{eq:stoch-gradient-disagreement}
\end{align}
The last line follows from Lemma~\ref{lem:same-batch-decomposition},
the four-term inequality
\[
\norm{a+b+c+d}^2\le4(\norm a^2+\norm b^2+\norm c^2+\norm d^2),
\]
along with smoothness and Assumption~\ref{ass:conv-heterogeneity} evaluated at $\bar\theta_{r,j}$.

Since all clients initiate the round from the same model, it follows that
\begin{equation}
\theta_{k,j}^{r}-\bar\theta_{r,j}
=
-\eta\sum_{s<j}
\left(\widehat h_{k,s}^{r}-\bar h_{r,s}\right).
\end{equation}
By applying Cauchy–Schwarz and taking the expectation in Eq.~\ref{eq:stoch-gradient-disagreement}, we can infer, with the notation $\bar D_r^{\max}=\max_{j\le J}\bar D_{r,j}$, that
\begin{equation}
\bar D_r^{\max}
\le
\tau^2\left(
4\Lambda^2\bar D_r^{\max}
+4\zeta^2
+8\Lambda^2\rho^2
+4\sigma^2
\right).
\end{equation}
Given that $\Lambda\tau\le1/8$, it results in $1-4\Lambda^2\tau^2\ge15/16$, which leads to Eq.~\ref{eq:stoch-local-disagreement}. \end{proof}

\subsubsection{Stochastic stationarity theorem}

\begin{theorem}[Same-batch stochastic within-phase stationarity]
\label{thm:stochastic-convergence}
Under Assumptions~\ref{ass:conv-smoothness}, \ref{ass:conv-heterogeneity}, and \ref{ass:stochastic-oracle}, suppose all clients participate and $0<\tau=\eta J\le1/(8\Lambda)$. Then the virtual averages generated by Eq.~\ref{eq:stochastic-local-update} satisfy
\begin{align}
\min_{\substack{0\le r<R\\0\le j<J}}
\E\!\left[\norm{\nabla L(\bar\theta_{r,j})}^2\right]
&\le
\frac{1}{RJ}
\sum_{r=0}^{R-1}\sum_{j=0}^{J-1}
\E\!\left[\norm{\nabla L(\bar\theta_{r,j})}^2\right]
\nonumber\\
&\le
\frac{2\Delta_0}{\eta RJ}
+10\Lambda^2\rho^2
+20\Lambda^2\tau^2(\zeta^2+\sigma^2)
+4\Lambda\eta q_2\sigma^2.
\label{eq:stochastic-convergence}
\end{align}
\end{theorem}

\begin{proof}
Fix $(r,j)$ and condition on $\mathcal F_{r,j}$. Let
\begin{align}
g_{r,j}
&=\nabla L(\bar\theta_{r,j}),\\
a_{r,j}
&=\sum_kq_k
\left[
\nabla L_k(\theta_{k,j}^{r})
-
\nabla L_k(\bar\theta_{r,j})
\right],\\
p_{r,j}
&=\sum_kq_k d_{k,j}^{r},
\qquad
\nu_{r,j}=\sum_kq_k z_{k,j}^{r}.
\label{eq:stoch-average-components}
\end{align}
Then the virtual update is
\begin{equation}
\bar\theta_{r,j+1}
=
\bar\theta_{r,j}
-
\eta\left(g_{r,j}+a_{r,j}+p_{r,j}+\nu_{r,j}\right).
\label{eq:virtual-update}
\end{equation}
According to Jensen's inequality, along with Lemma~\ref{lem:same-batch-decomposition} and the principle of conditional uncorrelatedness among clients,
\begin{equation}
\norm{a_{r,j}}^2
\le
\Lambda^2\mathcal D_{r,j},
\qquad
\norm{p_{r,j}}^2
\le
2\Lambda^2\rho^2,
\qquad
\E[\nu_{r,j}\mid\mathcal F_{r,j}]=0,
\qquad
\E[\norm{\nu_{r,j}}^2\mid\mathcal F_{r,j}]
\le
q_2\sigma^2.
\label{eq:stoch-average-bounds}
\end{equation}
The first inequality is pathwise, with the random disagreement
$\mathcal D_{r,j}$; only after taking total expectations do we obtain
$\E\norm{a_{r,j}}^2\le\Lambda^2\bar D_{r,j}$.
Also, $p_{r,j}$ and $\nu_{r,j}$ may be dependent; therefore, the proof presented below does not make an independence assumption to eliminate their cross term.

By utilizing the \(\Lambda\)-smoothness of \( L \), we take the conditional expectation and apply the inequality
$-\inner{x}{y}\le\frac18\norm x^2+2\norm y^2$ separately to $a_{r,j}$ and
$p_{r,j}$, and using
$\norm{x_1+x_2+x_3+x_4}^2\le4\sum_{i=1}^4\norm{x_i}^2$, we first obtain the coefficients
$-\eta(3/4-2\Lambda\eta)$ for $\norm{g_{r,j}}^2$,
$\eta(2+2\Lambda\eta)$ for each displacement squared norm, and
$2\Lambda\eta^2$ for the noise second moment. Thus
\begin{align}
\E\!\left[L(\bar\theta_{r,j+1})\mid\mathcal F_{r,j}\right]
\le{}&
L(\bar\theta_{r,j})
-
\frac{\eta}{2}\norm{g_{r,j}}^2
\nonumber\\
&+
\frac{9\eta}{4}
\left(
\norm{a_{r,j}}^2
+
\E[\norm{p_{r,j}}^2\mid\mathcal F_{r,j}]
\right)
+
2\Lambda\eta^2q_2\sigma^2,
\label{eq:stoch-one-step-descent}
\end{align}
where $\eta\Lambda\le\tau\Lambda\le1/8$ was used in the last step. By substituting Eq.~\ref{eq:stoch-average-bounds}, taking the total expectation, and summing over all $RJ$ local steps, we achieve a telescoping effect, since $\bar\theta_{r,J} = \bar\theta_{r+1,0}$. Therefore,
\begin{align}
\frac{1}{RJ}
\sum_{r,j}
\E\!\left[\norm{g_{r,j}}^2\right]
\le{}&
\frac{2\Delta_0}{\eta RJ}
+
9\Lambda^2\rho^2
+
\frac{9}{2}\Lambda^2
\max_{r,j}\bar D_{r,j}
+
4\Lambda\eta q_2\sigma^2.
\label{eq:stoch-before-drift}
\end{align}
Using Lemma~\ref{lem:stoch-local-disagreement}, we have
\begin{align}
\frac{9}{2}\Lambda^2
\max_{r,j}\bar D_{r,j}
\le{}&
\frac{96}{5}\Lambda^2\tau^2(\zeta^2+\sigma^2)
+
\frac{192}{5}\Lambda^4\tau^2\rho^2.
\end{align}
Finally, $\Lambda^2\tau^2\le1/64$ implies
$(192/5)\Lambda^4\tau^2\rho^2\le(3/5)\Lambda^2\rho^2$.
Rounding $9+3/5$ to $10$ and $96/5$ to $20$ gives
Eq.~\ref{eq:stochastic-convergence}. \end{proof}

\paragraph{Rate and interpretation.}
For fixed $J$, take $\eta_R=c_\eta R^{-1/2}$ and
$\rho_R=c_\rho R^{-1/2}$ in horizon-indexed runs, with
$0<c_\eta J\le1/(8\Lambda)$ and $c_\rho\ge0$. If the phase, initial
gap, smoothness, and variance constants are fixed, the right-hand side
is $O(R^{-1/2})$. This concerns squared-gradient stationarity, not a
function-value or generalization rate. With fixed $\eta,\rho$, it is
an averaged neighborhood bound. For equal client weights $q_2=1/K$;
otherwise $q_2=\sum_kq_k^2$. The factor $q_2$ reduces the centered
aggregation-noise term, not the possibly biased same-batch displacement.
The drift estimate is conservative and is not a claim of optimal
dependence on $J$; for $J=1$, the disagreement at every evaluated
virtual iterate is exactly zero.

\subsubsection{Stationarity of communicated iterates}

The virtual iterates for $j>0$ are analytical averages, not models
actually communicated during a round. The following corollary makes
the connection to the server models explicit.

\begin{corollary}[Communicated-iterate stationarity]
\label{cor:server-stationarity}
Under the hypotheses of Theorem~\ref{thm:stochastic-convergence},
\begin{align}
\min_{0\le r<R}\E\norm{\nabla L(\theta_r)}^2
&\le\frac1R\sum_{r=0}^{R-1}\E\norm{\nabla L(\theta_r)}^2\nonumber\\
&\le\frac{5\Delta_0}{\tau R}+24\Lambda^2\rho^2
+56\Lambda^2\tau^2(\zeta^2+\sigma^2)
+10\Lambda\eta q_2\sigma^2.
\label{eq:server-stationarity}
\end{align}
\end{corollary}
\begin{proof}
Define $B_{r,j}=\sum_kq_k\E\norm{\theta_{k,j}^{r}-\theta_r}^2$
and $B_r^{\max}=\max_{j\le J}B_{r,j}$.
Decompose each $\widehat h_{k,j}^{r}$ into
$\nabla L_k(\theta_r)$,
$\nabla L_k(\theta_{k,j}^{r})-\nabla L_k(\theta_r)$,
$z_{k,j}^{r}$, and $d_{k,j}^{r}$.
The four-term squared-norm inequality, the weighted variance identity,
and Lemma~\ref{lem:same-batch-decomposition} give
\[
\sum_kq_k\E\norm{\widehat h_{k,j}^{r}}^2
\le4\E\norm{\nabla L(\theta_r)}^2+4\zeta^2
+4\Lambda^2 B_{r,j}+4\sigma^2+8\Lambda^2\rho^2.
\]
Since $\theta_{k,j}^{r}-\theta_r=-\eta\sum_{s<j}\widehat h_{k,s}^{r}$,
Cauchy--Schwarz and $\eta j\le\tau$ imply
\[
B_r^{\max}\le\frac{64}{15}\tau^2
\bigl(\E\norm{\nabla L(\theta_r)}^2+\zeta^2+\sigma^2
+2\Lambda^2\rho^2\bigr),
\]
where $1-4\Lambda^2\tau^2\ge15/16$ was used.
Jensen's inequality gives
$\E\norm{\bar\theta_{r,j}-\theta_r}^2\le B_r^{\max}$.
Smoothness therefore yields, for every $j$,
\[
\E\norm{\nabla L(\theta_r)}^2
\le2\E\norm{\nabla L(\bar\theta_{r,j})}^2
+2\Lambda^2 B_r^{\max}.
\]
Absorbing the coefficient
$(128/15)\Lambda^2\tau^2\le2/15$ and averaging over $r,j$ gives
\begin{align*}
\frac1R\sum_r\E\norm{\nabla L(\theta_r)}^2
\le{}&\frac{30}{13RJ}\sum_{r,j}\E\norm{\nabla L(\bar\theta_{r,j})}^2\\
&+\frac{128}{13}\Lambda^2\tau^2
(\zeta^2+\sigma^2+2\Lambda^2\rho^2).
\end{align*}
Substituting Eq.~\ref{eq:stochastic-convergence} gives coefficients
$60/13$ for $\Delta_0/(\tau R)$, at most $304/13$ for
$\Lambda^2\rho^2$, $728/13=56$ for
$\Lambda^2\tau^2(\zeta^2+\sigma^2)$, and $120/13$ for
$\Lambda\eta q_2\sigma^2$. Rounding upward proves the claim.
\end{proof}

For $J=1$, $\bar\theta_{r,0}=\theta_r$, so the sharper direct
consequence of Eq.~\ref{eq:stoch-before-drift} is
$R^{-1}\sum_r\E\norm{\nabla L(\theta_r)}^2
\le2\Delta_0/(\eta R)+9\Lambda^2\rho^2+4\Lambda\eta q_2\sigma^2$,
without a local-drift term. For fixed $J>1$, the corollary has the same
$O(R^{-1/2})$ horizon-indexed scaling specified above. Neither result
requires continuity or differentiability of the map $\theta\mapsto u$:
the possibly discontinuous normalization enters only through a bounded
parameter displacement.

\section{Complete Proof of Propositions in the Main Paper}
\label{sec:proof_appx}

\subsection{Proof of Proposition~\ref{prop:target-gradient}}

\begin{proof}
Let $\mathcal Y_{\mathrm{tgt}}=\{y:\ptgt(y)>0\}$. All its elements
have positive source mass by support overlap. Source classes outside this
set receive zero weight. Thus
\begin{align}
\E_{\mathrm{emp}}[w(y)\nabla_\theta\ell(\theta;x,y)]
&=\sum_{y\in\mathcal Y_{\mathrm{tgt}}}
\pemp(y)\frac{\ptgt(y)}{\pemp(y)}
\E_{P_{\mathrm{emp}}(\cdot\mid y)}[\nabla_\theta\ell(\theta;x,y)]
\nonumber\\
&=\sum_{y\in\mathcal Y_{\mathrm{tgt}}}\ptgt(y)
\E_{P_{\mathrm{tgt}}(\cdot\mid y)}[\nabla_\theta\ell(\theta;x,y)]
\nonumber\\
&=\nabla_\theta\sum_{y\in\mathcal Y_{\mathrm{tgt}}}\ptgt(y)
\E_{P_{\mathrm{tgt}}(\cdot\mid y)}[\ell(\theta;x,y)]
=\nabla\Rtgt(\theta).
\label{eq:proof-target-gradient-chain}
\end{align}
The second equality uses equality of the class-conditionals. The third
uses the stated local integrable gradient envelopes to differentiate
under each expectation; the sum over classes is finite and its weights
are independent of $\theta$.
\end{proof}

\paragraph{Population identity versus a finite labeled set.}
For a realized aggregate labeled dataset with $N_y>0$ for every target
class, let $N=\sum_yN_y$ and $\pemp(y)=N_y/N$. Define the class loss by
\[
\widehat L_y(\theta)=\frac{1}{N_y}\sum_{i:y_i=y}\ell(\theta;x_i,y_i).
\]
Exact histogram weighting then gives the algebraic identity
\[
\frac1N\sum_iw(y_i)\ell(\theta;x_i,y_i)
=\sum_{y\in\mathcal Y_{\mathrm{tgt}}}\ptgt(y)\widehat L_y(\theta).
\]
The total weight is $\sum_iw(y_i)=N$, so full-dataset
self-normalization gives the same expression. This is an empirical
class-balanced or target-prior-weighted risk. Equality with the deployment
population risk does not follow from histogram weighting.

\paragraph{Self-normalization and aggregation.}
On a fixed batch with $S_w>0$,
$\gtgt=S_w^{-1}\sum_iw(y_i)\nabla_\theta\ell_i$.
For any fixed empirical direction and any $a>0$, the linear projector
$P_\perp=I-\ghat\ghat^\top$ satisfies
$P_\perp(a\gtgt)=aP_\perp\gtgt$. Its nonzero normalized residual is
therefore unchanged, and a zero residual stays zero. This argument
also holds when $\ghat=0$, since then $P_\perp=I$.
It is a per-batch identity, not an unbiasedness statement for a random
ratio. In particular,
$\E[\sum_iw_i\nabla\ell_i/\sum_iw_i]$ generally differs from the ratio
of the two expectations. Likewise, nonlinear normalization and
projection of client gradients do not commute with client aggregation.
The population identity is obtained by aggregating the unnormalized
weighted expectations at a common $\theta$.

\paragraph{Effect of within-class selection bias.}
Under support overlap and finite class-conditional gradient means, write
$\mu_{\mathrm{emp},y}=\E_{P_{\mathrm{emp}}(\cdot\mid y)}\nabla\ell$
and $\mu_{\mathrm{tgt},y}=\E_{P_{\mathrm{tgt}}(\cdot\mid y)}\nabla\ell$.
Without label shift, exact ratios give the bias identity
\begin{equation}
\E_{\mathrm{emp}}[w(y)\nabla\ell]-\nabla\Rtgt
=\sum_{y\in\mathcal Y_{\mathrm{tgt}}}\ptgt(y)
(\mu_{\mathrm{emp},y}-\mu_{\mathrm{tgt},y}).
\label{eq:conditional-selection-bias}
\end{equation}
This follows by expanding both expectations class by class. Its norm
is at most
\[
\sum_{y\in\mathcal Y_{\mathrm{tgt}}}\ptgt(y)
\norm{\mu_{\mathrm{emp},y}-\mu_{\mathrm{tgt},y}},
\]
which quantifies the remaining within-class acquisition bias when label
shift does not hold. Under Assumption~\ref{ass:labelshift}, the
class-conditional gradient means agree for every target class, so the
discrepancy vanishes and Proposition~\ref{prop:target-gradient} follows.
This population statement does not establish finite-batch unbiasedness or
control direction error after normalizing a nearly vanishing residual.

\subsection{Proof of Proposition~\ref{prop:orth-opt}}

\begin{proof}
If $\gemp\ne0$, $\norm\ghat=1$ and
$P_\perp=I-\ghat\ghat^\top$ is the orthogonal projector onto
$\{d:\inner{\gemp}{d}=0\}$. If $\gemp=0$, the same formula gives
$P_\perp=I$, the projector onto all of $\R^P$, which is the feasible
neutral subspace in this case. In either case $v=P_\perp\gtgt$,
and when $v\ne0$ the vector $u=v/\norm v$ is feasible. For any
feasible unit vector $d$,
\[
\inner{\gtgt}{d}=\inner{P_\perp\gtgt}{d}
=\inner v d\le\norm v\norm d=\norm v.
\]
The vector $u$ attains the upper bound. Equality with the positive value
$\norm v$ requires $d$ to be a positive scalar multiple of $v$;
unit norm then forces $d=u$. This proves uniqueness for $v\ne0$.
If $v=0$, every feasible unit vector has value zero; we select the zero
correction instead. In dimension one with $\gemp\ne0$, the unit feasible
set is empty, but then $v=0$ and the proposition makes no unit-optimizer
claim.

Finally, for sufficiently small $|t|$ with the segment in a region of
$M_L$-Lipschitz gradient,
\[
\left|L(\theta+t u)-L(\theta)-t\inner{\nabla L(\theta)}u\right|
\le\frac{M_L}{2}t^2\norm u^2.
\]
The linear term is zero and $\norm u\le1$, proving the stated bound.
The direction is held fixed at the base point for this expansion.
\end{proof}

\subsection{Proof of Proposition~\ref{prop:preserve}}

\begin{proof}
\emph{Part (i).} If $\gemp\ne0$, then
$\inner{\gemp}{\ghat}=\norm\gemp$ and $\inner{\gemp}u=0$.
Consequently,
\[
\inner{\nabla L}{\epsilon_{\texttt{FalOTS}}}
=\rho\inner{\gemp}{\ghat}+\rho\inner{\gemp}u
=\rho\norm\gemp
=\inner{\nabla L}{\epsilon_{\mathrm{SAM}}}.
\]
If $\gemp=0$, both sides are zero, irrespective of $u$.
This equality preserves the linearized increase, not necessarily the
actual nonlinear loss at the perturbed points. For example, local
$M_L$-smoothness bounds the difference between either loss increase
and its common linear term by $(M_L/2)\norm\epsilon^2$.

\emph{Part (ii).} Under matched priors, every observed class has
$w(y)=1$. When both gradients use the same dataset or realized batch,
Eq.~\ref{eq:weighted-loss} becomes its unweighted objective, and
$\gtgt=\gemp$. If $\gemp\ne0$, then
$v=\gemp-\norm{\gemp}\ghat=0$; if $\gemp=0$, the conventions also
give $v=\gtgt=0$. Thus $u=0$ and both methods use
$\epsilon=\rho\ghat$, including the zero-gradient case. Their
one-step updates coincide. Their trajectories coincide by induction
only when initialization, optimizer states, oracle realizations,
aggregation, and all subsequent choices are identical and the
matched-prior condition continues to hold at every step. A balanced
pool alone is insufficient to ensure this condition after acquisition.

\emph{Part (iii).} Since $\inner{\ghat}u=0$,
\[
\norm{\rho\ghat+\rho u}^2
=\rho^2(\norm\ghat^2+\norm u^2)\le2\rho^2.
\]
For nonzero empirical gradient, $\norm\ghat=1$ and
$\norm u\in\{0,1\}$, giving the two stated cases. For zero empirical
gradient, $\ghat=0$, giving $\norm\epsilon=\rho\norm u$.
\end{proof}

\subsection{Proof of Proposition~\ref{prop:isolated}}

\begin{proof}
On the convex neighborhood in the proposition, let $H=\nabla^2L(\theta)$.
The integral Taylor formula gives, for a displacement $e$ whose segment
stays in this neighborhood,
\begin{equation}
\nabla L(\theta+e)=\nabla L(\theta)+He+R(e),
\qquad\norm{R(e)}\le\frac{M_H}{2}\norm e^2.
\label{eq:proof-gradient-remainder}
\end{equation}
Indeed,
$R(e)=\int_0^1[\nabla^2L(\theta+t e)-H]e\,dt$,
whose norm is bounded by
$\int_0^1M_Ht\norm e^2dt$.
Set $e_F=\rho\ghat+\rho u$ and $e_S=\rho\ghat$.
The norm bounds $\norm{e_F}^2\le2\rho^2$ and
$\norm{e_S}^2\le\rho^2$ remain valid at zero gradients.
Subtracting the two updates gives
\[
\theta^+_{\texttt{FalOTS}}-\theta^+_{\mathrm{SAM}}
=-\eta H(e_F-e_S)-\eta[R(e_F)-R(e_S)]
=-\eta\rho Hu+r_\rho,
\]
where
$\norm{r_\rho}\le\eta(M_H/2)(2\rho^2+\rho^2)
=\tfrac32M_H\eta\rho^2$.
No derivative of the perturbation map is taken. If $u=0$, the two
updates are exactly equal, not merely equal up to a remainder.
\end{proof}

\subsection{Derivation of Eq.~\ref{eq:target-relative}}

Write $x_F=\theta^+_{\texttt{FalOTS}}$, $x_S=\theta^+_{\mathrm{SAM}}$,
and $d=x_F-x_S$. Both displacements from $\theta$ have norm at most
$\eta B_L$. The fundamental theorem of calculus along the segment
joining $x_S$ and $x_F$ gives
\begin{align*}
\Rtgt(x_F)-\Rtgt(x_S)-\inner r d
&=\int_0^1\inner{\nabla\Rtgt(x_S+t d)-r}{d}\,dt.
\end{align*}
Every point on this segment is within $\eta B_L$ of $\theta$ by
convexity of the norm. Also, smoothness of $L$ along the perturbation
segment implies
\[
\norm d=\eta\norm{\nabla L(\theta+e_F)-\nabla L(\theta+e_S)}
\le\eta M_L\rho\norm u\le\eta M_L\rho.
\]
Thus the absolute integral remainder is at most
$M_{\mathrm{tgt}}B_LM_L\eta^2\rho$. Substituting
$d=-\eta\rho Hu+r_\rho$ and
$|\inner r{r_\rho}|\le\tfrac32M_H\norm r\eta\rho^2$
proves Eq.~\ref{eq:target-relative}. The constants can be chosen on
fixed compact neighborhoods for all sufficiently small $\eta,\rho$.
Unlike separate $O(\eta^2)$ Taylor remainders, this comparison retains
the factor $\rho$, so its sign implication is valid as both
$\eta$ and $\rho$ tend to zero independently.
The equality $\inner r{Hu}=\inner{Hr}u$ follows from the symmetry of
the Hessian of a $C^2$ scalar objective.

\paragraph{Why positive curvature alone does not imply an improvement.}
At $\theta=0$, consider two smooth quadratic objectives with the same
positive-definite Hessian and gradients
\[
H=\begin{pmatrix}1&1\\1&2\end{pmatrix},\qquad
\gemp=\begin{pmatrix}1\\0\end{pmatrix},\qquad
r=\gtgt=\begin{pmatrix}-3\\1\end{pmatrix}.
\]
These are realized by $L(z)=c_L+\inner{\gemp}z+\tfrac12 z^\top H z$
and $\Rtgt(z)=c_T+\inner r z+\tfrac12 z^\top H z$;
finite constants $c_L,c_T$ can make both nonnegative.
Here $\ghat=(1,0)^\top$, $u=(0,1)^\top$,
$\inner r u=1>0$, but
$A_\perp(u)=\inner r{Hu}=-1<0$.
Thus the target-ascent optimality of $u$, even with an exact target
gradient and a positive-definite $H$, does not guarantee a favorable
target-risk comparison after the empirical descent step.

\paragraph{One local step followed by aggregation.}
If all clients start at the same $\theta$, use one exact local step,
and satisfy the Hessian condition with a common constant $M_H$, then
applying Proposition~\ref{prop:isolated} to each $L_k$ and averaging gives
\[
\theta^+_{F,\mathrm{fed}}-\theta^+_{S,\mathrm{fed}}
=-\eta\rho\sum_kq_kH_k u_k+e,\qquad
\norm e\le\tfrac32M_H\eta\rho^2.
\]
The leading target-risk comparison involves $\inner r{\sum_kq_kH_k u_k}$.
An aggregate-gradient step instead involves $\inner r{Hu}$.
These expressions are generally different.
The within-phase analysis treats multi-step federated dynamics
separately and does not rely on equating these expressions.

\subsection{\rev{Proof of Proposition~\ref{prop:dominance}}}
\label{sec:proof_dominance_appx}

\begin{proof}
(i) By the Cauchy--Schwarz inequality, $\inner{\nabla L}{\rho d}\le\rho\norm{\nabla L}\norm d=\rho\norm{\nabla L}$, with equality iff $d$ is a positive multiple of $\nabla L$, i.e., $d=\ghat$. Proposition~\ref{prop:preserve}(1) gives $\inner{\nabla L}{\epsilon_{\texttt{FalOTS}}}=\rho\norm{\nabla L}$, so the orthogonal construction attains the maximal linearized empirical-loss increase while any replacement direction $d\neq\ghat$ falls strictly below it.
(ii) Since $u\perp\ghat$ and $v=\gtgt-\inner{\gtgt}{\ghat}\ghat$, we have $\inner{\gtgt}{u}=\inner{v}{u}+\inner{\gtgt}{\ghat}\inner{\ghat}{u}=\inner{v}{v/\norm v}=\norm v$ when $v\neq0$, and $0$ otherwise. Hence $\inner{\gtgt}{\epsilon_{\texttt{FalOTS}}}=\rho\inner{\gtgt}{\ghat}+\rho\norm v=\inner{\gtgt}{\epsilon_{\mathrm{SAM}}}+\rho\norm v$. The zero first-order cost on $L$ is the quadratic bound of Proposition~\ref{prop:orth-opt}.
(iii) For any unit $d\perp\ghat$, $\inner{\gtgt}{\rho\ghat+\rho d}=\rho\inner{\gtgt}{\ghat}+\rho\inner{\gtgt}{d}$. The first term does not depend on $d$, and the second is maximized uniquely by $d=u$ by Proposition~\ref{prop:orth-opt}.
\end{proof}
\paragraph{Replacement perturbations of equal norm.} A replacement perturbation $\rho\sqrt2\,d$ with the same total norm as $\epsilon_{\texttt{FalOTS}}$ can exceed the target-weighted increase in (ii) when $d$ is close to $\gtgt/\norm{\gtgt}$, but it still satisfies (i) with budget $\rho\sqrt2$: its empirical-loss increase is $\rho\sqrt2\inner{\nabla L}{d}<\rho\sqrt2\norm{\nabla L}$ and equals SAM's increase $\rho\norm{\nabla L}$ only when $\inner{\ghat}{d}=1/\sqrt2$. The orthogonal construction is the unique way to obtain the SAM increase exactly and the maximal target-weighted increase simultaneously within the budget $\rho$ per direction; the matched-radius control in Fig.~\ref{fig:impact_beta} is the empirical counterpart of this statement.

\section{Detailed Experimental Setups \& Additional Results}
\label{sec:experiment_appx}

\subsection{Environments}
\label{sec:environment_appx}

The code is implemented in PyTorch 2.9.1, and the overall code structure is based on the FairFAL~\citep{fairfal} and SAM~\citep{sam} official implementations. All experiments are conducted on a Linux (Ubuntu-20.04.6 LTS) server with NVIDIA GeForce RTX 4090 24GB GPUs.

\subsection{Training Details}
\label{sec:training_detail_appx}

All experiments are conducted under the standard \texttt{FedAvg} framework~\citep{fedavg}. We further conduct experiments with \texttt{FedProx}~\citep{fedprox} and \texttt{SCAFFOLD}~\citep{scaffold}, which were additionally examined in the ablation study in Appx. \ref{sec:scaffold_appx}.  For the FL training pipeline, we set the number of FL rounds to 100, with each client performing 5 local epochs per round. We set the total number of clients to 10, while we conduct ablations for a varying number of clients in Appx. \ref{sec:client_count_appx}. For the AL training pipeline, the FAL process involves 9 query cycles. In the first cycle, each client labels $5\%$ of its local data randomly. In each subsequent cycle, another $5\%$ is queried from the client's unlabeled data. We set the global imbalance ratio to $\gamma = 20$ for all experiments and conduct ablations for $\gamma \in \{1,10,20, 50, 80, 100\}$, as presented in Sec. \ref{sec:ablation}. \rev{Here $\gamma=\max_c n_c/\min_c n_c$ is the imbalance ratio of the pooled training data: following \citet{cui2019class, cao2019learning, fairfal}, the pooled class counts decay exponentially, $n_c=n_{\max}\,\gamma^{-c/(C-1)}$ for $c=0,\dots,C-1$, so that $\gamma=20$ shrinks the CIFAR-10 pool from 50{,}000 to 17{,}023 images (Fig.~\ref{fig:client_prior}). The long-tailed pool is built first and then partitioned across clients, so $\gamma$ and $\alpha$ act independently (Fig.~\ref{fig:data-dist}); test sets are left class-balanced, so the reported accuracy is balanced accuracy.} The data is distributed among 10 clients using a Dirichlet distribution, with $\alpha = 0.1$ for highly heterogeneous splits and $\alpha = 100$ for nearly homogeneous client distributions. We use FairFAL's query strategy as our baseline; training with SGD instead of \texttt{FalOTS} algorithm achieves identical performance to \texttt{FairFAL}. All SAM-based algorithms use the same FAL framework for a fair comparison. We also conduct experiments with recent FAL query strategies from \texttt{KAFAL}, \texttt{LoGo} and \texttt{IFAL} as ablations in Appx. \ref{sec:acquisition_appx}. We run all main experiments with five random seeds. The mean results and standard deviations are shown in Fig. \ref{fig:qual_1}.

For the image classification, we strictly follow recent studies~\citep{logo, ifal, fairfal}, which utilize a 4-layer CNN backbone and optimize it using Stochastic Gradient Descent (SGD) with a momentum of 0.9, a weight decay of \(1 \times 10^{-5}\), and a batch size of 64. We further evaluate our method on more diverse backbone architectures, including MobileNet \citep{mobilenets} and ResNet-18 \citep{resnet}, as in Appx. \ref{sec:backbone_appx}. The learning rate is set to 0.01 and is reduced by a factor of 10 after round 75.

For text classification, we adopt the settings used in image classification, with the following distinctions. We utilize the pretrained \texttt{DistilBERT-base-uncased}\footnote{\url{https://huggingface.co/distilbert/distilbert-base-uncased}} model as our text encoder, attaching a task-specific classification head with 4 output classes for AG News and 14 output classes for DBpedia-14. Each document is tokenized with the corresponding DistilBERT tokenizer, truncated or padded to a maximum sequence length of 128 tokens, and represented by its token IDs and attention mask. We utilize the complete official training and testing splits for both datasets. Federated training is conducted using AdamW as the base optimizer (noting that SAM-based approaches are also grounded in AdamW for text classification), with a learning rate of $2\times10^{-5}$, a weight decay of $0.01$, and no learning rate decay. Each client processes 1 local epoch per communication round. We carry out 5 communication rounds per acquisition phase for both datasets, taking advantage of the pretrained DistilBERT model rather than training from scratch. Furthermore, since pretrained transformers generally require smaller perturbations compared to models trained from scratch, we tune the SAM radius over $\rho\in\{0.005,0.01,0.02,0.05,0.1\}$. We found that the optimal $\rho$ for SAM-based algorithms is typically half of the optimal $\rho$ specified for each method in Tab. \ref{tab:alg_hyperparameters}.

\subsection{Dataset Details}
\label{sec:dataset_appx}

\begin{itemize}
    \item \textbf{Fashion-MNIST (FMNIST)}~\citep{fmnist} is a grayscale image dataset featuring fashion items. It consists of 60,000 training images and 10,000 test images, all with a resolution of $28\times 28$ pixels. The dataset includes 10 clothing categories and is commonly used as a lightweight alternative to MNIST in image classification benchmarks.
    
    \item \textbf{CIFAR-10}~\citep{cifar10} comprises 60,000 natural images, each measuring $32\times 32$ pixels and featuring three color channels. The dataset is divided into 50,000 training samples and 10,000 test samples and encompasses 10 object classes. It serves as a standard benchmark for supervised and active learning.
    
    \item \textbf{CIFAR-100}~\citep{cifar10} has same image resolution and training/testing split as CIFAR-10 but includes 100 fine-grained categories. Each category contains 500 training images and 100 test images. In comparison to CIFAR-10, this task poses a greater challenge for multi-class classification due to its larger label space and increased intra-class variability.

    \item \textbf{Tiny ImageNet}~\citep{tinyimagenet} is derived from ImageNet, containing 200 object categories. Each category has 500 training images, 50 validation images, and 50 test images, with all images resized to $64\times64$ pixels. In total, the dataset consists of 100,000 training images, 10,000 validation images, and 10,000 test images. Due to its larger number of classes and greater visual diversity compared with CIFAR benchmarks, TinyImageNet provides a more challenging setting for evaluating FAL performance.

    \item \textbf{OCTMNIST}~\citep{medmnist} is a medical imaging dataset derived from retinal optical coherence tomography (OCT) scans used for diagnosing retinal diseases. It has 109,309 grayscale images and is framed as a four-class classification task. All images are center-cropped and resized to $1\times 28\times 28$ pixels. Following MedMNIST protocol, the dataset is divided into training, validation, and test sets. Its label distribution reflects a naturally long-tailed imbalance, mirroring the real-world prevalence of various retinal conditions.
    
    \item \textbf{DermaMNIST}~\citep{medmnist} is created from the HAM10000 collection of dermatoscopic skin lesion images. This dataset contains 10,015 color images across seven diagnostic categories, resized to $3\times 28\times 28$ pixels. The images are split into training, validation, and test sets using a 7:1:2 ratio. DermaMNIST exhibits a significant long-tailed distribution, making it an important benchmark for evaluating models.

    \item \textbf{AGNews}~\citep{zhang2015character} includes 120,000 training articles and 7,600 test articles. It consists of 4 categories: World, Sports, Business, and Science/Technology, each containing 30,000 training examples and 1,900 test examples. Each entry comprises a news title and a brief description, making this dataset a widely recognized benchmark for text classification.

    \item \textbf{DBpedia-14}~\citep{zhang2015character} is a large-scale ontology classification dataset derived from DBpedia. It contains 560,000 training examples and 70,000 test examples distributed evenly across 14 semantic classes, with 40,000 training and 5,000 test samples per class. The classes represent entity types such as Company, Educational Institution, Artist, Athlete, and Natural Place, and each example includes an entity title and a short textual description.
    
\end{itemize}

\subsection{Experimental Categories}
\label{sec:exp_category}

We evaluate \texttt{FalOTS} along four experimental dimensions:

\begin{enumerate}
    \item \textit{Heterogeneity level}: We evaluate the heterogeneity level of varying degrees of class imbalance using a Latent Dirichlet Allocation (LDA)~\citep{li2021model} strategy. For instance, a smaller $\alpha$ indicates a more heterogeneous data distribution.

    \item \textit{Global class imbalance ratio} of used datasets: We use $\gamma=1$ and $\gamma=20$ but mainly focus on severe global class imbalance ratio ($\gamma=20$).

    \item \textit{Model architecture}: We use a 4-layer convolutional neural network as our base architecture. We also conduct experiments with ResNet-18~\citep{resnet} and MobileNet~\citep{mobilenets} backbones.

    \item \textit{Experimental scope}: In contrast to existing FAL methods \citep{kafal, logo, ifal, fairfal}, which focus solely on the image classification task, we broaden the experimental scope to include a different modality (language) with \textbf{text classification}. This allows us to better assess the robustness and generalization of our proposed \texttt{FalOTS}, demonstrating its ability to adapt and generalize to other modalities as well.

\end{enumerate}

\subsection{Additional results}
\label{sec:additional_result}

\subsubsection{Local query-selector model performance}
\label{sec:local_result}

Fig. \ref{fig:qual_2} shows the performance comparison on FMNIST, CIFAR-10/100 and Tiny ImageNet under severe global imbalance $\gamma=20$ and two heterogeneity levels ($\alpha=0.1$ and $\alpha=100$) using local query-selector model.

\begin{figure}[t]
\centering
\includegraphics[width=\textwidth]{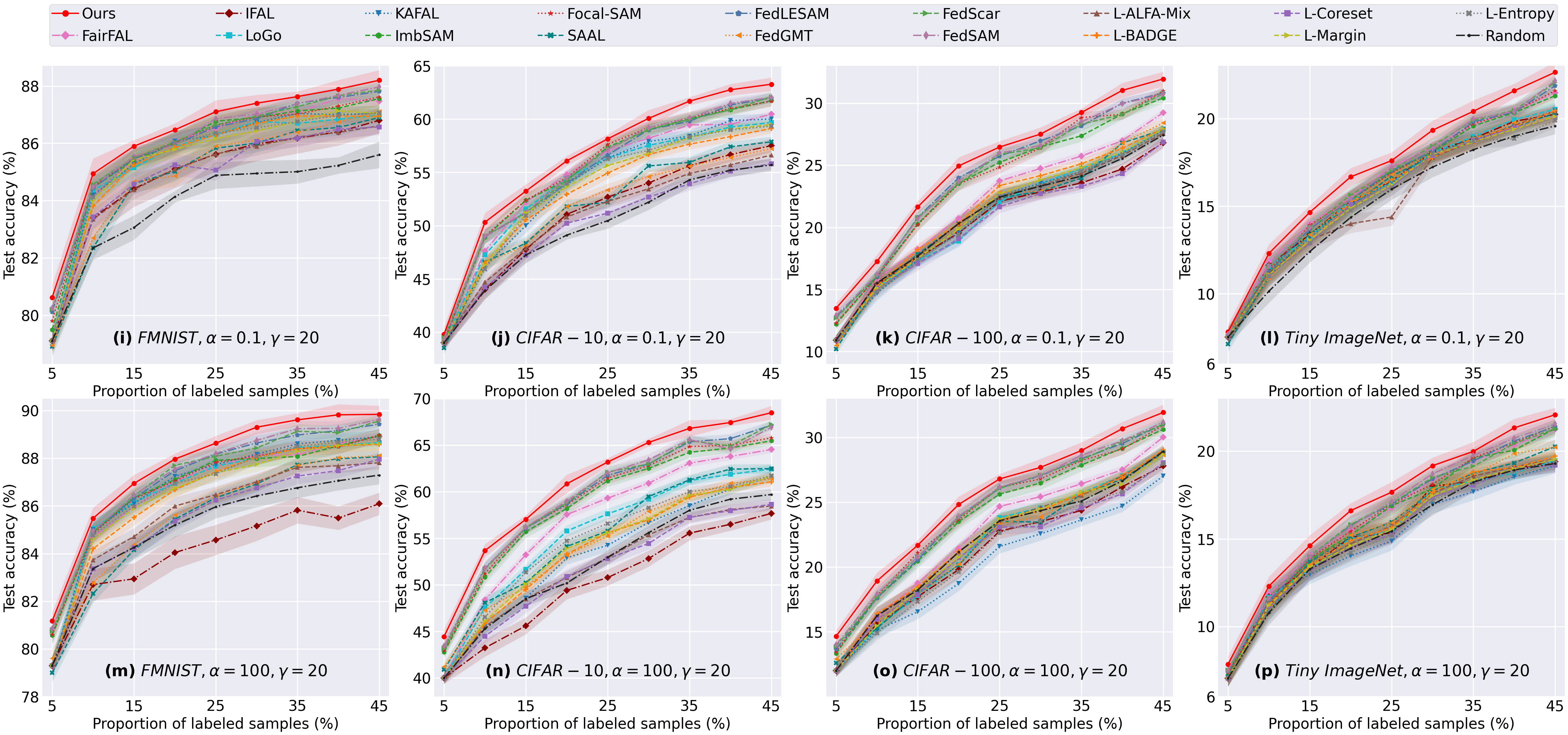}
\caption{Test accuracy vs. proportion of labeled samples on FMNIST, CIFAR-10/100 and Tiny ImageNet under global imbalance ($\gamma = 20$) and two heterogeneity levels ($\alpha \in \{0.1, 100\}$). Results are averaged over five seeds. L denotes the local query-selector model. Numerical results appear in Tabs.~\ref{tab:full-b01}--~\ref{tab:full-b02} in Appx.~\ref{sec:numerical_appx}.}
\label{fig:qual_2}
\end{figure}

\subsubsection{Numerical results of figures \ref{fig:qual_1}, \ref{fig:text_classify}, and \ref{fig:qual_2}}
\label{sec:numerical_appx}

%%%%%%%%%%%%%% TABLE MAIN 1 %%%%%%%%%%%%%%
\begin{table}[t]
\setlength{\tabcolsep}{3pt}
\renewcommand{\arraystretch}{1.10}
\caption{Balanced test accuracy (\%) on four standard benchmark datasets
under different labeled budgets $15$--$45\%$ with Dirichlet $\alpha = 0.1$ (strongly non-i.i.d.) and $\gamma=20$. Results are averaged over five random seeds.  Traditional AL baselines are evaluated using two query-selector models, $G$ and $L$, denoting global and local selectors, respectively. \textbf{Bold}: best per column; \underline{underline}: second best.}
\label{tab:full-b01}
\begin{center}
\resizebox{\textwidth}{!}{%
\begin{tabular}{l|l|cccc|cccc|cccc|cccc}
\toprule
\multirow{2}{*}{Method} & \multirow{2}{*}{Model} &
\multicolumn{4}{c|}{FMNIST} & \multicolumn{4}{c|}{CIFAR-10} &
\multicolumn{4}{c|}{CIFAR-100} & \multicolumn{4}{c}{Tiny ImageNet} \\
& & 15\% & 25\% & 35\% & 45\% & 15\% & 25\% & 35\% & 45\% &
15\% & 25\% & 35\% & 45\% & 15\% & 25\% & 35\% & 45\% \\
\midrule
\texttt{Random} & -- &
83.06 & 84.88 & 85.01 & 85.60 & 47.24 & 50.46 & 54.29 & 55.70 & 17.69 & 22.44 & 24.13 & 27.44 & 12.41 & 15.97 & 18.22 & 19.58 \\
\midrule
\rowcolor{gray!20}
\multicolumn{18}{c}{\textit{Traditional Active Learning-based Baselines}} \\
\midrule
\multirow{2}{*}{\texttt{Entropy}} & $G$ &
85.20 & 85.71 & 86.48 & 86.72 & 50.15 & 54.79 & 56.76 & 58.54 & 16.89 & 22.01 & 23.74 & 27.15 & 12.83 & 15.88 & 18.14& 19.60 \\
& $L$ &
85.49 & 86.36 & 86.76 & 87.06 & 50.93 & 56.26 & 58.34 & 59.35 & 17.44 & 22.52 & 24.56 & 27.70 & 12.90 & 16.08 & 18.72 & 19.89 \\
\midrule
\multirow{2}{*}{\texttt{Margin}} & $G$ &
85.21 & 85.71 & 86.23 & 86.53 & 49.66 & 53.90 & 56.89 & 58.24 & 17.52 & 22.46 & 24.47 & 27.70 & 12.96 & 16.00 & 18.41 & 19.92 \\
& $L$ &
85.43 & 86.16 & 86.76 & 87.04 & 51.16 & 55.64 & 58.28 & 59.49 & 17.51 & 22.71 & 24.80 & 27.92 & 13.06 & 16.22 & 18.67 & 20.11 \\
\midrule
\multirow{2}{*}{\texttt{Coreset}} & $G$ &
84.77 & 85.52 & 86.09 & 86.80 & 47.66 & 52.69 & 54.89 & 56.69 & 17.36 & 22.03 & 23.65 & 26.75 & 12.74 & 15.83 & 18.14 & 19.85 \\
& $L$ &
84.58 & 85.06 & 86.18 & 86.57 & 47.23 & 51.17 & 53.92 & 55.82 & 17.08 & 21.66 & 23.30 & 26.87 & 12.90 & 16.10 & 18.75 & 20.07 \\
\hline
\multirow{2}{*}{\texttt{BADGE}} & $G$ &
85.49 & 85.77 & 86.13 & 86.70 & 49.43 & 53.98 & 57.10 & 58.68 & 17.92 & 23.16 & 24.62 & 27.37 & 12.96 & 16.24 & 18.73 & 20.03 \\
& $L$ &
85.25 & 86.30 & 86.95 & 86.94 & 50.53 & 54.93 & 57.65 & 59.13 & 18.20 & 23.36 & 25.12 & 27.95 & 12.93 & 16.49 & 18.88 & 20.45 \\
\hline
\multirow{2}{*}{\texttt{ALFA-Mix}} & $G$ &
84.88 & 85.86 & 85.88 & 86.37 & 49.20 & 54.31 & 57.27 & 58.75 & 17.86 & 22.95 & 24.90 & 28.43 & 12.86 & 16.17 & 18.56 & 20.12 \\
& $L$ &
84.38 & 85.63 & 86.22 & 86.61 & 47.87 & 52.27 & 54.90 & 56.62 & 17.73 & 22.39 & 24.35 & 27.58 & 13.07 & 14.38 & 18.71 & 20.43 \\
\midrule
\rowcolor{gray!20}
\multicolumn{18}{c}{\textit{Federated Active Learning Baselines}} \\
\midrule
\texttt{KAFAL} & $G,L$ &
85.27 & 86.27 & 87.04 & 87.05 & 49.99 & 56.34 & 58.41 & 60.01 & 17.36 & 22.52 & 24.46 & 27.84 & 13.19 & 16.38 & 18.81 & 20.46 \\
\texttt{LoGo} & $G,L$ &
85.15 & 86.31 & 86.70 & 86.98 & 51.56 & 56.35 & 58.30 & 59.68 & 17.33 & 22.08 & 24.74 & 27.95 & 13.25 & 16.34 & 18.97 & 20.53 \\
\texttt{IFAL} & $G,L$ &
84.41 & 85.62 & 86.18 & 86.80 & 47.76 & 52.67 & 55.62 & 57.51 & 17.56 & 22.10 & 23.58 & 26.82 & 13.38 & 16.42 & 18.86 & 20.24 \\
\texttt{FairFAL} & $G,L$ &
85.39 & 86.52 & 87.09 & 87.47 & 52.20 & 57.02 & 59.46 & 60.46 & 18.23 & 23.74 & 25.74 & 29.24 & 13.99 & 17.25 & 19.65 & 21.47 \\
\midrule
\rowcolor{gray!20}
\multicolumn{18}{c}{\textit{SAM-based Class-aware Baselines}} \\
\midrule
\texttt{ImbSAM} & $G,L$ &
85.41 & \underline{86.77} & 87.13 & 87.56 & 52.37 & 57.37 & 60.03 & 61.74 & 20.28 & 25.23 & 27.37 & 30.42 & 13.73 & 16.97 & 19.58 & 21.30 \\
% \texttt{CC-SAM} & $G,L$ &
% -- & -- & -- & -- & -- & -- & -- & -- & -- & -- & -- & -- & -- & -- & -- & -- \\
\texttt{Focal-SAM} & $G,L$ &
85.47 & 86.63 & 87.02 & 87.62 & \underline{52.40} & \underline{57.62} & \underline{60.15} & 61.68 & 20.22 & 24.84 & \underline{28.85} & \underline{30.98} & \underline{13.92} & 16.88 & 19.71 & 21.58 \\
\midrule
\rowcolor{gray!20}
\multicolumn{18}{c}{\textit{SAM-based Active Learning Baseline}} \\
\midrule
\texttt{SAAL} & $G,L$ &
84.59 & 85.83 & 86.44 & 86.90 & 48.35 & 52.19 & 55.94 & 57.87 & 17.84 & 22.36 & 23.97 & 27.85 & 13.41 & 16.72 & 18.90 & 20.29 \\
\midrule
\rowcolor{gray!20}
\multicolumn{18}{c}{\textit{SAM-based Federated Learning Baselines}} \\
\midrule
\texttt{FedLESAM} & $G,L$ &
85.46 & 86.57 & \underline{87.40} & 87.81 & 51.17 & 56.63 & 59.80 & 61.99 & \underline{20.81} & 25.73 & 28.16 & 30.82 & 13.70 & 17.02 & 19.81 & 21.87 \\
\texttt{FedGMT} & $G,L$ &
84.66 & 85.90 & 86.38 & 87.11 & 48.12 & 53.34 & 55.58 & 57.23 & 17.65 & 22.81 & 24.42 & 28.41 & 13.37 & 16.79 & 18.63 & 20.04 \\
\texttt{FedScar} & $G,L$ &
85.49 & 86.65 & 87.28 & 87.86 & 51.22 & 57.19 & 59.96 & \underline{62.10} & \underline{20.81} & 25.87 & 28.31 & 30.77 & 13.80 & 17.05 & 19.89 & 22.04 \\
\texttt{FedSAM} & $G,L$ &
\underline{85.54} & \textbf{86.86} & 87.39 & \underline{87.97} & 51.28 & 57.15 & 60.11 & 62.04 & 20.70 & \underline{25.98} & 28.50 & 30.73 & 13.78 & \underline{17.20} & \underline{19.98} & \underline{22.14} \\
\midrule
\rowcolor{tasamblue}
\texttt{FalOTS} (ours) & $G,L$ &
\textbf{85.69} & \textbf{86.86} & \textbf{87.63} & \textbf{88.00} &
\textbf{52.64} & \textbf{58.15} & \textbf{61.69} & \textbf{63.28} &
\textbf{21.45} & \textbf{26.47} & \textbf{28.87} & \textbf{31.95} &
\textbf{14.25} & \textbf{17.41} & \textbf{20.21} & \textbf{22.64} \\
\bottomrule
\end{tabular}}
\end{center}
\end{table}

%%%%%%%%%%%%%% TABLE MAIN 2 %%%%%%%%%%%%%%
\begin{table}[t]
\setlength{\tabcolsep}{3pt}
\renewcommand{\arraystretch}{1.10}
\caption{Balanced test accuracy (\%) on four standard benchmark datasets
under different labeled budgets $15$--$45\%$ with Dirichlet $\alpha = 100$ (near i.i.d.) and $\gamma=20$. Results are averaged over five random seeds.  Traditional AL baselines are evaluated using two query-selector models, $G$ and $L$, denoting global and local selectors, respectively. \textbf{Bold}: best per column; \underline{underline}: second best.}
\label{tab:full-b02}
\begin{center}
\resizebox{\textwidth}{!}{%
\begin{tabular}{ll|cccc|cccc|cccc|cccc}
\toprule
\multirow{2}{*}{Method} & \multirow{2}{*}{Model} &
\multicolumn{4}{c|}{FMNIST} & \multicolumn{4}{c|}{CIFAR-10} &
\multicolumn{4}{c|}{CIFAR-100} & \multicolumn{4}{c}{Tiny ImageNet} \\
& & 15\% & 25\% & 35\% & 45\% & 15\% & 25\% & 35\% & 45\% &
15\% & 25\% & 35\% & 45\% & 15\% & 25\% & 35\% & 45\% \\
\midrule
\texttt{Random} & -- &
84.26 & 85.96 & 86.76 & 87.29 & 48.51 & 52.96 & 58.00 & 59.70 & 18.23 & 23.57 & 25.09 & 28.93 & 13.27 & 15.44 & 18.23 & 19.30 \\
\midrule
\rowcolor{gray!20}
\multicolumn{18}{c}{\textit{Traditional Active Learning-based Baselines}} \\
\midrule
\multirow{2}{*}{\texttt{Entropy}} & $G$ &
85.88 & 87.28 & 88.14 & 88.46 & 52.43 & 57.47 & 61.53 & 63.83 & 17.56 & 22.98 & 24.80 & 28.77 & 13.04 & 15.29 & 18.20 & 19.22 \\
& $L$ &
85.98 & 87.34 & 88.50 & 88.80 & 51.37 & 56.59 & 60.01 & 61.74 & 17.33 & 22.66 & 24.88 & 27.97 & 13.14 & 15.21 & 18.17 & 19.32 \\
\hline
\multirow{2}{*}{\texttt{Margin}} & $G$ &
85.84 & 86.92 & 88.18 & 88.38 & 51.26 & 57.93 & 62.13 & 63.72 & 18.68 & 23.92 & 25.76 & 28.91 & 13.47 & 15.62 & 18.44 & 19.58 \\
& $L$ &
85.89 & 87.39 & 88.29 & 88.61 & 50.09 & 55.59 & 59.58 & 61.68 & 18.27 & 23.71 & 25.78 & 28.70 & 13.41 & 15.52 & 18.36 & 19.54 \\
\hline
\multirow{2}{*}{\texttt{Coreset}} & $G$ &
85.18 & 86.67 & 87.98 & 88.23 & 48.81 & 54.26 & 57.97 & 59.57 & 17.93 & 22.95 & 24.70 & 27.82 & 13.09 & 15.30 & 18.16 & 19.25 \\
& $L$ &
84.24 & 86.24 & 87.25 & 87.96 & 47.71 & 52.81 & 57.24 & 58.66 & 17.87 & 23.08 & 24.56 & 28.04 & 13.17 & 15.24 & 18.07 & 19.21 \\
\hline
\multirow{2}{*}{\texttt{BADGE}} & $G$ &
85.89 & 87.32 & 88.15 & 88.50 & 51.54 & 58.02 & 61.65 & 63.83 & 18.76 & 24.42 & 25.78 & 28.91 & 13.53 & 15.70 & 18.64 & 19.78 \\
& $L$ &
85.51 & 87.43 & 88.40 & 88.58 & 49.52 & 55.59 & 59.42 & 61.06 & 18.47 & 23.53 & 25.65 & 29.05 & 13.46 & 15.63 & 18.83 & 19.72 \\
\hline
\multirow{2}{*}{\texttt{ALFA-Mix}} & $G$ &
85.28 & 86.86 & 87.78 & 88.15 & 51.39 & 57.37 & 61.61 & 63.46 & 18.65 & 24.22 & 26.32 & 29.42 & 13.47 & 15.86 & 18.77 & 19.61 \\
& $L$ &
84.71 & 86.47 & 87.62 & 87.81 & 48.49 & 52.90 & 57.23 & 58.47 & 18.35 & 23.56 & 25.55 & 28.84 & 13.38 & 15.74 & 18.58 & 19.56 \\
\midrule
\rowcolor{gray!20}
\multicolumn{18}{c}{\textit{Federated Active Learning Baselines}} \\
\midrule
\texttt{KAFAL} & $G,L$ &
86.10 & 87.73 & 88.60 & 88.90 & 48.56 & 54.25 & 58.51 & 61.61 & 16.55 & 21.59 & 23.64 & 27.02 & 12.98 & 14.87 & 17.69 & 19.16 \\
\texttt{LoGo} & $G,L$ &
86.15 & 87.67 & 88.45 & 88.65 & 51.64 & 57.62 & 61.19 & 62.44 & 17.79 & 23.82 & 25.71 & 28.91 & 13.24 & 15.41 & 18.29 & 19.47 \\
\texttt{IFAL} & $G,L$ &
82.94 & 84.57 & 85.82 & 86.09 & 45.60 & 50.78 & 55.55 & 57.67 & 17.72 & 22.77 & 24.37 & 27.81 & 13.36 & 15.34 & 18.27 & 19.40 \\
\texttt{FairFAL} & $G,L$ &
85.96 & 87.64 & 88.14 & 88.91 & 53.24 & 59.31 & 63.07 & 64.53 & 18.76 & 24.68 & 26.42 & 30.03 & 14.06 & 16.77 & 19.45 & 21.25 \\
\midrule
\rowcolor{gray!20}
\multicolumn{18}{c}{\textit{SAM-based Class-aware Baselines}} \\
\midrule
\texttt{ImbSAM} & $G,L$ &
86.34 & 87.91 & 88.07 & 88.95 & 55.72 & 61.18 & 64.23 & 65.47 & 20.46 & 25.62 & 27.87 & 30.63 & 13.82 & 16.89 & 19.61 & 21.30 \\
% \texttt{CC-SAM} & $G,L$ &
% -- & -- & -- & -- & -- & -- & -- & -- & -- & -- & -- & -- & -- & -- & -- & -- \\
\texttt{Focal-SAM} & $G,L$ &
86.30 & 87.83 & 88.41 & 88.97 & 56.12 & 61.47 & 64.85 & 65.78 & 21.11 & 26.14 & 28.22 & 30.94 & 13.88 & 16.97 & 19.62 & 21.43 \\
\midrule
\rowcolor{gray!20}
\multicolumn{18}{c}{\textit{SAM-based Active Learning Baseline}} \\
\midrule
\texttt{SAAL} & $G,L$ &
84.15 & 86.34 & 87.73 & 88.06 & 50.22 & 55.79 & 61.27 & 62.48 & 17.98 & 23.52 & 25.60 & 28.79 & 13.68 & 15.94 & 18.74 & 20.26 \\
\midrule
\rowcolor{gray!20}
\multicolumn{18}{c}{\textit{SAM-based Federated Learning Baseline}} \\
\midrule
\texttt{FedLESAM} & $G,L$ &
86.32 & 88.17 & 88.97 & 89.43 & 56.09 & 61.77 & 65.36 & 67.14 & 20.58 & 26.11 & 28.36 & 31.03 & 13.91 & 16.98 & 19.44 & 21.40 \\
\texttt{FedGMT} & $G,L$ &
84.38 & 86.41 & 87.69 & 88.10 & 49.78 & 55.22 & 59.58 & 61.38 & 17.81 & 23.37 & 25.48 & 28.66 & 13.53 & 15.90 & 18.65 & 20.23 \\
\texttt{FedScar} & $G,L$ &
86.41 & 88.08 & 89.13 & 89.56 & 56.15 & \underline{62.12} & 65.49 & \underline{67.20} & \underline{20.80} & 26.07 & 28.27 & 31.01 & \underline{14.00} & 17.02 & 19.14 & 21.28 \\
\texttt{FedSAM} & $G,L$ &
\underline{86.46} & \underline{88.20} & \underline{89.24} & \underline{89.63} & \underline{56.20} & 62.04 & \underline{65.60} & 66.91 & 20.79 & \underline{26.19} & \underline{28.62} & \underline{31.18} & 13.96 & \underline{17.13} & \underline{19.76} & \underline{21.55} \\
\midrule
\rowcolor{tasamblue}
\texttt{FalOTS} (ours) & $G,L$ &
\textbf{86.94} & \textbf{88.63} & \textbf{89.41} & \textbf{89.84} &
\textbf{57.04} & \textbf{63.19} & \textbf{66.50} & \textbf{68.28} &
\textbf{21.49} & \textbf{26.60} & \textbf{28.81} & \textbf{31.63} &
\textbf{14.21} & \textbf{17.36} & \textbf{19.88} & \textbf{22.08} \\
\bottomrule
\end{tabular}}
\end{center}
\end{table}

%%%%%%%%%%%%%% TABLE MAIN 3 %%%%%%%%%%%%%%
\begin{table}[h]
\setlength{\tabcolsep}{5pt}
\renewcommand{\arraystretch}{1.10}
\caption{Test accuracy (\%) on two text classification benchmark datasets
under different labeled budgets from $15\%$ to $45\%$ with Dirichlet $\alpha = 0.1$ (strongly non-i.i.d.) and $\gamma=20$. Results are averaged over five random seeds.
\textbf{Bold}: best per column; \underline{underline}: second best.}
\label{tab:text-results}
\begin{center}
\resizebox{0.7\textwidth}{!}{%
\begin{tabular}{l|l|cccc|cccc}
\toprule
\multirow{2}{*}{Method} & \multirow{2}{*}{Model} &
\multicolumn{4}{c|}{AG News} &
\multicolumn{4}{c}{DBpedia-14} \\
& &
15\% & 25\% & 35\% & 45\% &
15\% & 25\% & 35\% & 45\% \\
\midrule

\rowcolor{gray!20}
\multicolumn{10}{c}{\textit{Federated Active Learning Baseline}} \\
\midrule
\texttt{FairFAL} & $G,L$ &
85.58 & 86.38 & 87.26 & 87.88 &
97.84 & 97.84 & 98.43 & 98.57 \\

\midrule
\rowcolor{gray!20}
\multicolumn{10}{c}{\textit{SAM-based Class-aware Baselines}} \\
\midrule
\texttt{ImbSAM} & $G,L$ &
85.90 & 86.76 & 87.00 & 87.87 &
98.07 & 98.18 & 98.12 & 98.33 \\

\texttt{Focal-SAM} & $G,L$ &
85.97 & 86.92 & 87.02 & 87.76 &
98.12 & 98.34 & 98.26 & 98.41 \\

\midrule
\rowcolor{gray!20}
\multicolumn{10}{c}{\textit{SAM-based Active Learning Baseline}} \\
\midrule
\texttt{SAAL} & $G,L$ &
85.24 & 86.24 & 86.97 & 87.33 &
97.93 & 98.10 & 98.15 & 98.22 \\

\midrule
\rowcolor{gray!20}
\multicolumn{10}{c}{\textit{SAM-based Federated Learning Baselines}} \\
\midrule
\texttt{FedLESAM} & $G,L$ &
86.35 & 87.59 & 87.44 & 88.20 &
98.54 & 98.67 & 98.63 & 98.60 \\

\texttt{FedGMT} & $G,L$ &
85.48 & 86.67 & 87.12 & 87.96 &
97.99 & 98.34 & 98.40 & 98.43 \\

\texttt{FedScar} & $G,L$ &
\underline{86.70} & 87.79 & 87.62 & 88.24 &
98.61 & 98.72 & \underline{98.72} & 98.77 \\

\texttt{FedSAM} & $G,L$ &
86.64 & \underline{87.89} & \underline{87.88} & \underline{88.30} &
\underline{98.78} & \underline{98.81} & 98.70 & \underline{98.80} \\

\midrule
\rowcolor{tasamblue}
\texttt{FalOTS} (ours) & $G,L$ &
\textbf{87.53} & \textbf{88.55} & \textbf{89.18} & \textbf{89.37} &
\textbf{98.85} & \textbf{98.87} & \textbf{98.91} & \textbf{99.02} \\

\bottomrule
\end{tabular}}
\end{center}
\end{table}

In relation to Figs. \ref{fig:qual_1}, \ref{fig:text_classify} and \ref{fig:qual_2}, Tabs \ref{tab:full-b01}--\ref{tab:text-results} present the complete numerical results for various labeled data ratios. \texttt{FalOTS} outperforms FAL baselines using SGD- and SAM-based optimizers across diverse benchmarks, and its advantages remain evident as dataset complexity increases on both image and text modalities.

\subsection{FairFAL and SAM-based Baselines Implementation}
\label{sec:baseline_imp_appx}

\textbf{FairFAL implementation.} Since our experiment utilizes FairFAL \citep{fairfal} as the baseline, we detail the hyperparameters employed to reproduce the FairFAL baseline. We strictly follow the original paper and implementation of FairFAL. The model uses the SGD optimizer with a momentum of 0.9, a weight decay of \(1 \times 10^{-5}\), and a batch size of 64. The learning rate is set to 0.01 and is decayed by a factor of 10 after round 75. All these hyperparameters are consistent with those reported in Appx. \ref{sec:training_detail_appx}.

\textbf{SAM-based baselines implementation.} Since there is no method using SAM for the federated active learning (FAL) problem, we evaluate the following seven advanced SAM-based methods in federated learning (FL), active learning (AL), and long-tailed problems. To make a fair comparison, we follow their hyperparameter search strategy as reported in Tab. \ref{tab:alg_hyperparameters}. For the remaining baselines (non-SAM approach), we consistently use the original hyperparameters and implementations in our experiments.

\begin{table}[t]
\caption{Algorithm-specific hyperparameters.}
\label{tab:alg_hyperparameters}
\begin{center}
\scalebox{0.9}{
\begin{tabular}{lll}
\toprule
\textbf{Method} & \textbf{Searched Candidates} & \textbf{Best Selection} \\
\midrule
\texttt{FedSAM}~\citep{fedsam1, fedsam2} & $\rho \in \{0.5\eta, \eta, 2\eta, 5\eta, 10\eta, 20\eta\}$ & $\rho = 0.1$ \\
\midrule
\texttt{FedLESAM}~\citep{fedlesam} & $\rho \in \{0.5\eta, \eta, 2\eta, 5\eta, 10\eta, 20\eta\}$ & $\rho = 0.02$ \\
           & $\beta \in \{1, 0.1, 0.01, 0.001\}$ & $\beta = 0.1$ \\
\midrule
\texttt{FedGMT}~\citep{fedgmt}  & $\gamma \in \{0.5, 1.0, 2.0\}$ & $\gamma = 1.0$ \\
        & $\beta \in \{1, 0.1, 0.01, 0.001\}$ & $\beta = 0.1$ \\
        & $\alpha \in \{0.5, 0.95, 0.995, 0.998\}$ & $\alpha = 0.95$ \\
        & $\tau \in \{1.0, 2.0, 3.0,5.0\}$ & $\tau = 3.0$ \\
\midrule
\texttt{FedScar}~\citep{fedscar} & $\rho \in \{0.5\eta, \eta, 2\eta, 5\eta, 10\eta, 20\eta\}$ & $\rho = 0.1$ \\
& $\alpha \in \{0.5\eta, \eta, 2\eta, 5\eta, 10\eta, 20\eta\}$ & $\alpha = 0.1$ \\
                 & $\beta \in \{1, 0.1, 0.01, 0.06, 0.001\}$ & $\beta = 0.06$ \\
                 & $\gamma \in \{0.5, 0.9, 0.95, 0.995\}$ & $\gamma = 0.9$ \\
\midrule
\texttt{ImbSAM}~\citep{imbsam} & $\rho \in \{0.5\eta, \eta, 2\eta, 5\eta, 10\eta, 20\eta\}$ & $\rho = 0.05$ \\
                                & $\eta_{imbalance} \in \{10, 20, 50, 60, 100\}$ & $\eta_{imbalance} = 20$ \\
\midrule
\texttt{Focal-SAM}~\citep{focalsam} & $\rho \in \{0.5\eta, \eta, 2\eta, 5\eta, 10\eta, 20\eta\}$ & $\rho = 0.2$ \\
        & $\gamma \in \{0, 0.2, 0.5, 1.0, 2, 5, 10\}$ & $\gamma = 1.0$ \\
        & $\lambda \in \{0, 0.2, 0.5, 0.8, 1.0, 1.5, 2.0\}$ & $\lambda = 0.5$ \\
\midrule
\texttt{SAAL}~\citep{saal} & $\rho \in \{0.5\eta, \eta, 2\eta, 5\eta, 10\eta, 20\eta\}$ & $\rho = 0.05$ \\
\midrule
\texttt{FalOTS} (ours) & $\rho \in \{0.5\eta, \eta, 2\eta, 5\eta, 10\eta, 20\eta\}$ & $\rho = 0.1$ \\
\bottomrule
\end{tabular}}
\end{center}
\end{table}

\begin{itemize}
    \item \texttt{FedSAM}~\citep{fedsam1, fedsam2}\footnote{\url{https://github.com/debcaldarola/fedsam}}  directly applies the SAM objective in local learning.
    \item \texttt{FedLESAM}~\citep{fedlesam}\footnote{\url{https://github.com/MediaBrain-SJTU/FedLESAM}} estimates the global perturbation as the difference between the locally stored historical model from the activation round and the global model received in the current round.
    \item \texttt{FedGMT}~\citep{fedgmt}\footnote{\url{https://github.com/harrylee999/FL-SAM}} incorporates a local SAM optimizer with a dynamic regularizer.
    \item \texttt{FedScar}~\citep{fedscar}\footnote{\url{https://github.com/Ultraman6/FedScar}} corrects heterogeneity-induced geometric bias in local optimization to align client-side flatness with the global loss landscape
    \item \texttt{SAAL}~\citep{saal}\footnote{\url{https://github.com/aailabkaist/SAAL}} incorporates loss-landscape sharpness into active learning by selecting unlabeled samples with large potential perturbed loss, using pseudo-labels to estimate this sharpness before annotation.
    \item \texttt{ImbSAM}~\citep{imbsam}\footnote{\url{https://github.com/cool-xuan/Imbalanced_SAM}} leverages class priors to make SAM class-aware, focusing sharpness minimization on tail classes to alleviate their severe overfitting under class-imbalanced training
    \item \texttt{Focal-SAM}~\citep{focalsam}\footnote{\url{https://github.com/scongl/Focal-SAM}} assigns class-dependent penalties to sharpness, enabling fine-grained loss-landscape control for long-tailed recognition without requiring additional backpropagation.
\end{itemize}

For the algorithms mentioned above, we search for hyperparameters and select the best candidates. All hyperparameters for the methods are referenced from their official implementations or research papers. In Tab. \ref{tab:alg_hyperparameters}, $\beta$ represents the coefficient for the penalty term. The selection of this hyperparameter has been extensively studied in previous research, which confirms its effectiveness. $\rho$ is the perturbation radius for the nearby neighborhood in parameter space. The choice of $\rho$ is often associated with the local learning rate $\eta$~\citep{sun2023fedspeed}. Additionally, $\gamma$ and $\tau$ represent the strength and temperature parameters in the KL function within \texttt{FedGMT}. In \texttt{FedScar}, $\gamma$ is the factor that controls the history or accumulation behavior used in the geometric correction. Meanwhile, in \texttt{Focal-SAM}, $\gamma$ also serves as the factor that dictates the extent to which sharpness regularization shifts toward tail classes and $\lambda$ is the sharpness coefficient. In FedGMT, $\alpha$ represents the decay coefficient of the EMA, while in FedScar, it serves as the geometric-correction control parameter. In \texttt{ImbSAM}, $\eta_{imbalance}$ is the class-frequency threshold separating head and tail classes.

We note that some notation in Tab. \ref{tab:alg_hyperparameters} is similar to that in Tab. \ref{tab:notations}, but we retain them to maintain consistency with existing SAM-based optimizers.

\section{\texttt{FalOTS} Algorithm}
\label{sec:algorithm_appx}

Algorithm~\ref{alg:falots} outlines a client-side update process for \texttt{FalOTS}. Given a local mini-batch, we begin by calculating the standard empirical gradient to determine the ascent direction of SAM. Simultaneously, we construct a target-aware gradient by reweighting examples based on the global train-target class-prior ratio. We then subtract from the target-aware gradient the component that is already aligned with the SAM direction, resulting in a normalized orthogonal correction. This correction captures complementary target information without modifying the original SAM component. The final perturbation merges the empirical SAM direction and the orthogonal target-aware direction, maintaining an equal component budget, denoted as $\rho$. Notably, this correction specifically affects the perturbation; the descent step continues to be computed using the original unweighted empirical objective assessed at the perturbed parameters. This approach effectively preserves the standard SAM update structure while incorporating target-aware information only where the neighborhood is explored.

The FAL procedure utilizing \texttt{FalOTS} is summarized in Algorithm~\ref{alg:falots-framework}. At the beginning of each training phase, the server aggregates the counts of labeled classes and broadcasts target-aware class weights, which remain constant throughout that phase. Clients then proceed to train on their current labeled datasets using Algorithm~\ref{alg:falots}, alternating between local updates and server aggregations over \(T\) communication rounds. Between phases, the acquisition rule identifies additional examples for annotation, thereby expanding the labeled datasets before refreshing class weights and reinitializing the model for the next phase.

\section{Verification of the Target-Aware Sharpness Motivation}
\label{sec:motivation_verification_appx}

% We perform three complementary checks: whether client heterogeneity changes the
% global long-tail prior, whether active acquisition changes the distribution
% targeted by the sharpness ascent, and whether the resulting improvement is
% specific to a well-directed perturbation. Unless stated otherwise, we use an
% imbalance ratio of 0.05, ten clients, and the training configuration described
% in the main experiments.

We perform two complementary checks: whether client heterogeneity changes the
global long-tail prior and whether active acquisition solve the global class imbalance issue.
% Unless stated otherwise, we use $\gamma=20$ and $\alpha=0.1$, ten clients, and the training configuration described
% in the main experiments.

% \paragraph{Client heterogeneity does not remove the global long tail.}
% We freshly partition the CIFAR-10-LT training pool among ten clients using
% Dirichlet parameters $\alpha=0.1$ and $\alpha=100$. Let $\pi_k$ denote client
% $k$'s class distribution and $\pi_{\mathrm{emp}}$ the distribution of the
% complete training pool. Fig.~\ref{fig:client_prior}
% shows that $\alpha=0.1$ produces highly different client distributions, whereas
% $\alpha=100$ gives nearly identical client distributions. Both partitions
% contain the same 17,023 examples and have exactly the same aggregate class
% counts. The mean $D_{\mathrm{KL}}(\pi_k\Vert\pi_{\mathrm{emp}})$ is 0.88444
% nats for $\alpha=0.1$ and 0.00388 nats for $\alpha=100$. Thus, increasing
% $\alpha$ reduces client heterogeneity but does not necessarily correct the global
% long-tail prior or global class imbalance issue.

\begin{figure}[t]
\vspace{-13mm}
\centering
\includegraphics[width=\textwidth]{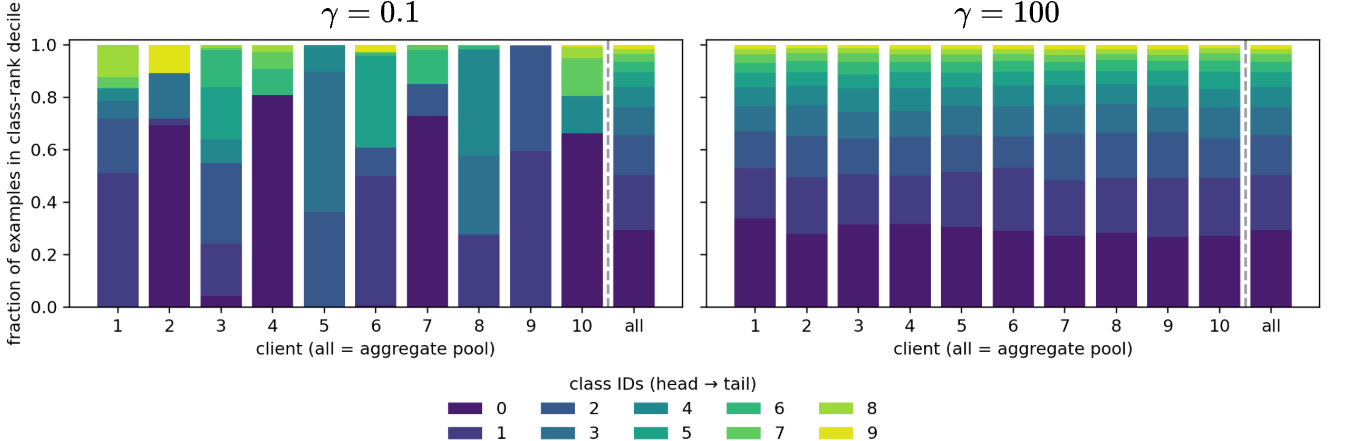}
\caption{Global class imbalance persists under both client heterogeneity settings $\alpha=0.1$ and $\alpha=100$}
\label{fig:client_prior}
\end{figure}

\paragraph{Reducing client heterogeneity does not remove the global long tail.}
We partition the same CIFAR-10 training pool among ten clients using Dirichlet parameters $\alpha=0.1$ and $\alpha=100$. Let $\pi_k^{\mathrm{pool}}$ denote the class prior of client $k$'s full data pool $\mathcal P_k$, and $\ppool$ the aggregate pool prior. Figure~\ref{fig:client_prior} shows that $\alpha=0.1$ produces substantially different client priors, whereas $\alpha=100$ yields nearly identical priors across clients. Both partitions contain the same 17,023 examples and preserve exactly the same aggregate class counts. The mean client divergence, $K^{-1}\sum_{k=1}^{K}D_{\mathrm{KL}}(\pi_k^{\mathrm{pool}}\Vert\ppool)$, decreases from $0.88444$ nats at $\alpha=0.1$ to $0.00388$ nats at $\alpha=100$. Thus, increasing $\alpha$ can reduce client heterogeneity while leaving the global long-tail distribution unchanged, demonstrating that nearly i.i.d.\ client partitions can still exhibit global class imbalance.

\begin{wrapfigure}{r}{0.5\textwidth}
  \centering
  \includegraphics[width=\linewidth]{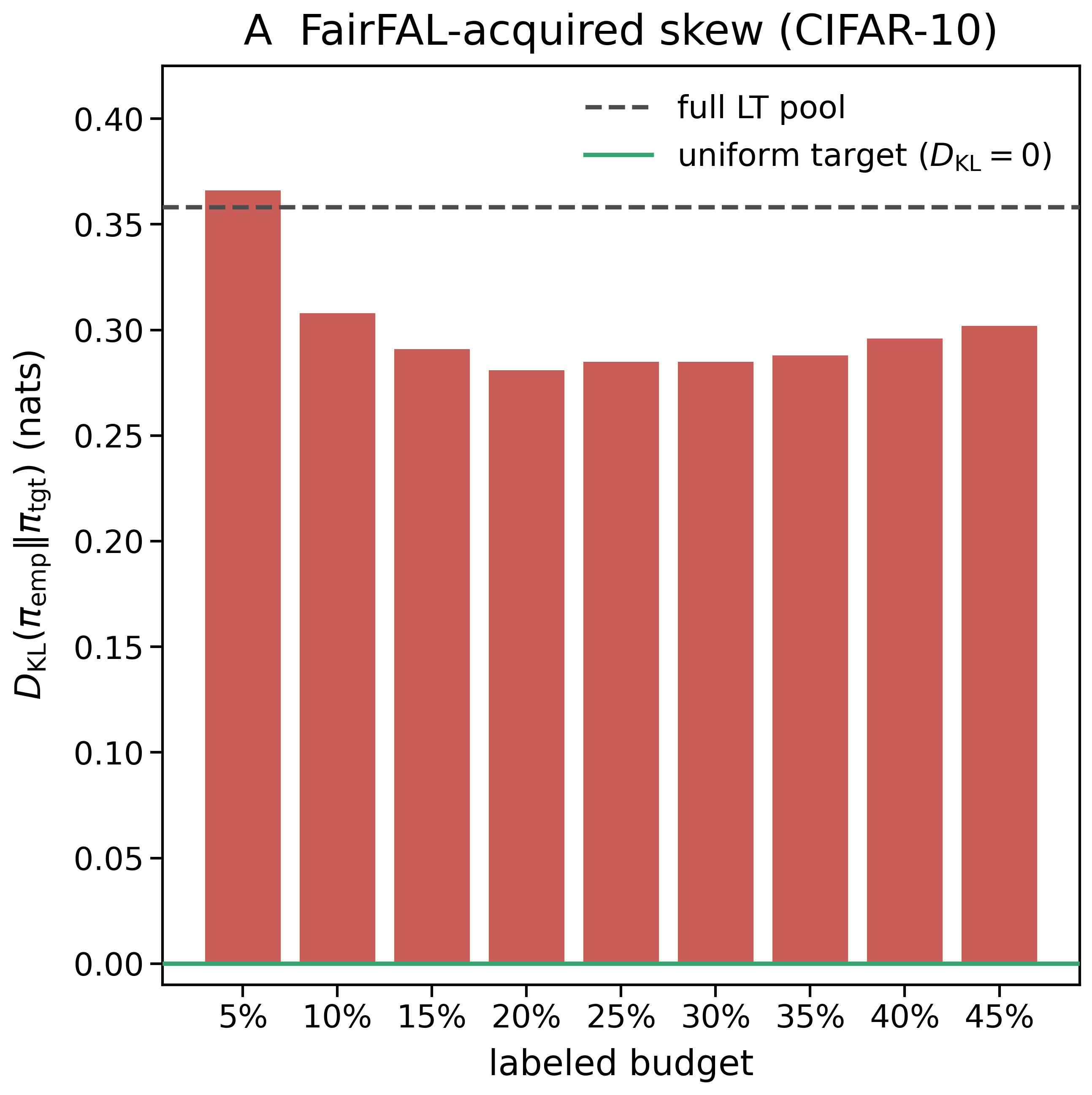}
  \caption{Persistent aggregate labeled-prior skew after \texttt{FairFAL} acquisition on CIFAR-10 under $\gamma=20$ and $\alpha=0.1$}.
  \label{fig:acquisition_skew}
\end{wrapfigure}

\paragraph{Persistent Global Labeled-Target Prior Mismatch after Acquisition.}
Fig.~\ref{fig:acquisition_skew} examines whether \texttt{FairFAL}'s acquisition
strategy under the SGD-based FAL baseline is sufficient to remove the global
labeled--target class-prior mismatch. The full LT pool denotes the entire
long-tailed CIFAR-10 training set before any samples are selected for labeling;
it contains both the initially labeled samples and the unlabeled candidates
available across all clients. Its class prior, $\pi_{\mathrm{pool}}$, follows
the predefined long-tailed imbalance ratio and therefore provides a reference
for the underlying global dataset skew. At each labeled budget, we aggregate
the labeled samples from all clients and compute the aggregate labeled prior as
$\pi_{\mathrm{emp}}(c)=N_c/\sum_{j=1}^{C}N_j$, where $N_c$ is the total number
of globally labeled examples belonging to class $c$. The
target prior is uniform, i.e., $\pi_{\mathrm{tgt}}(c)=1/C$. We quantify the
remaining prior mismatch using
$D_{\mathrm{KL}}(\pi_{\mathrm{emp}}\Vert\pi_{\mathrm{tgt}})
=\sum_{c=1}^{C}\pi_{\mathrm{emp}}(c)
\log\!\left(\pi_{\mathrm{emp}}(c)/\pi_{\mathrm{tgt}}(c)\right)$,
measured in nats, where zero indicates that the aggregate labeled prior matches
the target prior. The dashed line reports the corresponding divergence for the
full LT pool, $D_{\mathrm{KL}}(\pi_{\mathrm{pool}}\Vert\pi_{\mathrm{tgt}})$,
which is approximately $0.36$ nats. The initial randomly selected $5\%$
labeled set exhibits a similar divergence of approximately $0.37$ nats.
\texttt{FairFAL} reduces this value to $0.31$, $0.29$, and $0.28$ at the
$10\%$, $15\%$, and $20\%$ budgets, respectively, showing that acquisition
partially reduces the global class-prior mismatch relative to the original
pool. Nevertheless, the divergence remains around $0.28$--$0.30$ nats from
the $20\%$ to $45\%$ budgets. Thus, acquisition alone does not eliminate the
mismatch between $\pi_{\mathrm{emp}}$ and $\pi_{\mathrm{tgt}}$. This residual
mismatch directly motivates the optimization-level correction in
\texttt{FalOTS}, which constructs target-aware class weights from
$\pi_{\mathrm{tgt}}/\pi_{\mathrm{emp}}$ when forming the SAM perturbation.

\begin{algorithm}[t]
\caption{Client-side update of \texttt{FalOTS}.}
\label{alg:falots}
\begin{algorithmic}[1]
\Require parameters $\theta$, nonempty mini-batch
$\mathcal B=\{(x_i,y_i)\}_{i=1}^{n}$, radius $\rho\geq 0$,
learning rate $\eta>0$, nonnegative class weights $w$
from Eq.~\ref{eq:weights}
\Ensure updated parameters $\theta^{+}$

\State $L(\theta) \gets
\frac{1}{n}\sum_{i=1}^{n}\ell(\theta;x_i,y_i)$
\Comment{Empirical objective}
\State $\gemp \gets \nabla_\theta L(\theta)$
\If{$\norm{\gemp}>0$}
    \State $\ghat \gets \gemp/\norm{\gemp}$
    \Comment{Standard SAM direction}
\Else
    \State $\ghat \gets 0$
    \Comment{Zero empirical gradient}
\EndIf

\State $S_w \gets \sum_{i=1}^{n}w(y_i)$
\If{$S_w>0$}
    \State $L_w(\theta) \gets
    \frac{1}{S_w}\sum_{i=1}^{n}w(y_i)\ell(\theta;x_i,y_i)$
    \Comment{Target-prior reweighting}
    \State $\gtgt \gets \nabla_\theta L_w(\theta)$
    \Comment{Target-aware reweighted gradient}
\Else
    \State $\gtgt \gets 0$
    \Comment{Omit target correction for this batch}
\EndIf

\State $v \gets \gtgt-\inner{\gtgt}{\ghat}\ghat$
\Comment{Remove the SAM-aligned component}
\If{$\norm{v}>0$}
    \State $u \gets v/\norm{v}$
    \Comment{Unit orthogonal correction}
\Else
    \State $u \gets 0$
    \Comment{No complementary component}
\EndIf

\State $\epsilon_{\texttt{FalOTS}} \gets \rho\ghat+\rho u$
\Comment{Corrected SAM perturbation}
\State $\widetilde{\theta} \gets \theta+\epsilon_{\texttt{FalOTS}}$
\Comment{Hold the perturbation fixed during descent}
\State $g_{\mathrm{pert}} \gets
\left.\nabla_{\vartheta}L(\vartheta)\right|_{\vartheta=\widetilde{\theta}}$
\Comment{Unweighted empirical descent}
\State $\theta^{+} \gets \theta-\eta g_{\mathrm{pert}}$
\Comment{Update the base parameters}
\State \Return $\theta^{+}$
\end{algorithmic}
\end{algorithm}

\begin{algorithm}[t]
\caption{Federated active learning with \texttt{FalOTS}.}
\label{alg:falots-framework}
\begin{algorithmic}[1]
\Require client pools $\{\mathcal P_k\}_{k=1}^{K}$;
initial nonempty labeled sets $\{\mathcal L_k^{(0)}\}_{k=1}^{K}$;
target prior $\pi_{\mathrm{tgt}}$;
$S$ training phases, $T$ communication rounds per phase,
$E$ local epochs per round; radius $\rho$, learning rate $\eta$;
acquisition rule $\mathcal A$, server aggregation rule $\mathcal G$;
feasible query budgets $\{m_k^{(s)}\}_{s=0}^{S-2}$
\Ensure final global model $\theta^{(S-1,T)}$

\For{$s=0,\ldots,S-1$}
    \Statex \textit{Refresh class weights at the phase boundary}
    \For{each client $k$ in parallel}
        \State $n_k^{(s)} \gets |\mathcal L_k^{(s)}|$
        \State $c_{k,y}^{(s)} \gets
        \sum_{(x,\bar y)\in\mathcal L_k^{(s)}}
        \mathbf{1}\{\bar y=y\}$ for each class $y$
        \State Send $\{c_{k,y}^{(s)}\}_{y=1}^{C}$ to the server
    \EndFor
    \State $\pi_{\mathrm{emp}}^{(s)}(y) \gets
    \frac{\sum_k c_{k,y}^{(s)}}{\sum_k n_k^{(s)}}$
    for each class $y$
    \State Compute $w^{(s)}$ using Eq.~\ref{eq:weights}
    with $\pi_{\mathrm{emp}}^{(s)}$ and $\pi_{\mathrm{tgt}}$
    \State Broadcast $w^{(s)}$ to clients
    \Comment{Fixed throughout this phase}

    \Statex \textit{Federated training on fixed labeled sets}
    \State Initialize $\theta^{(s,0)}$ and reset training states
    \Comment{Phase-wise reinitialization}
    \For{$t=0,\ldots,T-1$}
        \State Broadcast $\theta^{(s,t)}$ to clients
        \For{each client $k$ in parallel}
            \State $\theta_k \gets \theta^{(s,t)}$
            \For{$e=1,\ldots,E$}
                \For{each mini-batch $\mathcal B$
                from $\mathcal L_k^{(s)}$}
                    \State Update $\theta_k$ using
                    Algorithm~\ref{alg:falots}
                    with $(\mathcal B,\rho,\eta,w^{(s)})$
                \EndFor
            \EndFor
            \State Send the local model $\theta_k$ to the server
        \EndFor
        \State $\theta^{(s,t+1)} \gets
        \mathcal G\!\left(
        \theta^{(s,t)},\{(\theta_k,n_k^{(s)})\}_{k=1}^{K}
        \right)$
        \Comment{Server aggregation}
    \EndFor

    \Statex \textit{Acquire labels for the next training phase}
    \If{$s<S-1$}
        \State Distribute $\theta^{(s,T)}$ for acquisition
        \For{each client $k$ in parallel}
            \State $\mathcal U_k^{(s)} \gets
            \mathcal P_k\setminus\mathcal L_k^{(s)}$
            \State $\mathcal Q_k^{(s)} \gets
            \mathcal A\!\left(
            \theta^{(s,T)},\mathcal L_k^{(s)},
            \mathcal U_k^{(s)},m_k^{(s)}
            \right)$
            \Comment{Select $m_k^{(s)}$ unlabeled examples}
            \State Obtain annotations for $\mathcal Q_k^{(s)}$
            \State $\mathcal L_k^{(s+1)} \gets
            \mathcal L_k^{(s)}\cup\mathcal Q_k^{(s)}$
        \EndFor
    \EndIf
\EndFor
\State \Return $\theta^{(S-1,T)}$
\end{algorithmic}
\end{algorithm}

\section{Additional Ablation Studies}
\label{sec:additional_ablation_appx}

In this appendix, we present additional ablation studies due to the page limitations of the main paper. All ablations are primarily conducted using the CIFAR-100 dataset, under conditions of significant global class imbalance (with a parameter of $\gamma=20$) and local heterogeneity (with $\alpha=0.1$) on a single seed to reduce the training time. We will specify the settings for each ablation when they differ from this standard.

\subsection{Generalization across FL frameworks}
\label{sec:scaffold_appx}

\begin{figure}[t]
\centering
\includegraphics[width=\textwidth]{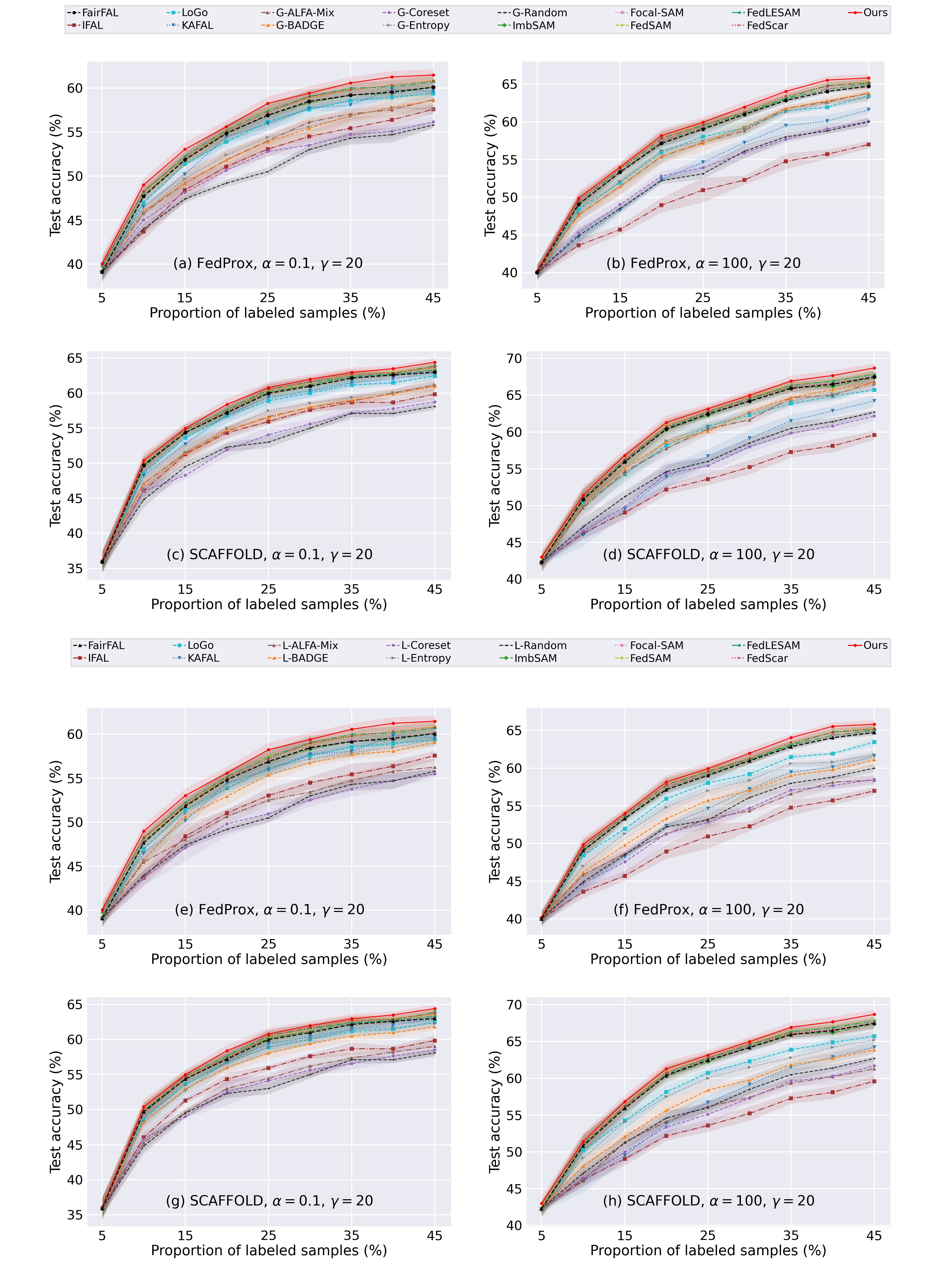}
\vspace{-10mm}
\caption{Test accuracy vs. proportion of labeled samples on CIFAR-10 under global imbalance ($\gamma = 20$) and two heterogeneity levels ($\alpha = 0.1$ and $\alpha = 100$), evaluated with \texttt{FedProx} \citep{fedprox} and \texttt{SCAFFOLD} \citep{scaffold}. Each subplot shows the corresponding FL framework and heterogeneity setting, comparing \texttt{FalOTS} with FAL and AL baselines, as well as SAM-based algorithms in long-tailed, AL, and FL problems using either the global (G-) or local (L-) query model.
}
\label{fig:fedprox_scaffold}
\end{figure}

We investigate \texttt{FalOTS} within two additional widely used federated learning (FL) frameworks: \texttt{FedProx} \citep{fedprox} and \texttt{SCAFFOLD} \citep{scaffold} on CIFAR-10, to assess its robustness against different optimization dynamics. As shown in Fig. \ref{fig:fedprox_scaffold}, \texttt{FalOTS} consistently outperforms all baseline methods across both frameworks and all heterogeneity settings, including algorithms based on SAM. These findings suggest that \texttt{FalOTS} functions independently of the underlying FL optimizer and can be effortlessly integrated into a variety of federated learning pipelines. This compatibility underscores its practical significance for real-world applications, where different federated learning frameworks may be chosen based on system constraints or stability requirements.

\subsection{Generalization across acquisition strategies}
\label{sec:acquisition_appx}

\begin{table*}[t]
\centering
\caption{Test accuracy versus labeled-data ratio of FAL baseline with our \texttt{FalOTS} algorithm under different acquisition strategies on CIFAR-100 with $\alpha=0.1$ and $\alpha=100$ (global class imbalance $\gamma=20$).}
\label{tab:fairfal_uncertainty}
\setlength{\tabcolsep}{7pt}
\renewcommand{\arraystretch}{1.15}

\begin{tabular}{lcccccccc}
\toprule
\multirow{3}{*}{\textbf{Acquisition Strategy}}
& \multicolumn{8}{c}{\textbf{CIFAR-100}} \\
\cmidrule(lr){2-9}

& \multicolumn{4}{c}{$\alpha=0.1,\ \gamma=20$}
& \multicolumn{4}{c}{$\alpha=100,\ \gamma=20$} \\
\cmidrule(lr){2-5}
\cmidrule(lr){6-9}

& 15\% & 25\% & 35\% & 45\%
& 15\% & 25\% & 35\% & 45\% \\
\midrule

\texttt{KAFAL}
& 21.34
& 26.23
& 28.09
& 30.91
& 21.27
& 26.30
& 28.02
& 31.03 \\

\texttt{LoGo}
& 21.43
& \underline{26.49}
& \underline{28.41}
& 30.94
& \underline{21.58}
& 26.77
& \underline{28.12}
& 31.35 \\

\texttt{IFAL}
& \underline{21.56}
& 26.42
& 28.37
& \underline{31.01}
& 21.50
& \underline{26.83}
& 28.04
& \underline{31.48} \\

\texttt{FairFAL}
& \textbf{21.62}
& \textbf{26.75}
& \textbf{28.65}
& \textbf{31.76}
& \textbf{21.80}
& \textbf{27.14}
& \textbf{28.56}
& \textbf{32.06} \\

\bottomrule
\end{tabular}
\end{table*}

We assess \texttt{FalOTS} using four acquisition strategies, including \texttt{KAFAL}, \texttt{LoGo}, \texttt{IFAL}, and \texttt{FairFAL}, on the CIFAR-100 dataset, focusing on a scenario of global class imbalance ($\gamma=20$). As illustrated in Tab. \ref{tab:fairfal_uncertainty}, all four combinations demonstrate enhanced accuracy as the labeled budget increases, with results observed under both heterogeneous ($\alpha=0.1$) and nearly i.i.d. ($\alpha=100$) client partitions. At the 45\% budget mark, accuracy varies from 30.91\% to 31.76\% for the heterogeneous partition and from 31.03\% to 32.06\% for the nearly i.i.d. partition. Notably, the acquisition strategy from \texttt{FairFAL} achieves the highest accuracy across these settings, while the other strategies also remain competitive. These findings underscore the versatility of \texttt{FalOTS} across different acquisition rules, highlighting the complementary roles of sample selection and target-aware local optimization within the FAL framework.

\subsection{Impact of backbone architecture}
\label{sec:backbone_appx}

\begin{table}[t]
\centering
\caption{Final-round test accuracy comparison
under different backbone architectures on CIFAR-10 with heterogeneity levels
$\alpha = 0.1$ and $\alpha = 100$ (global imbalance factor $\gamma = 20$).
The default 4-layer CNN backbone is replaced with MobileNet and ResNet-18,
respectively.}
\label{tab:backbone_ablation}
\setlength{\tabcolsep}{7pt}
\renewcommand{\arraystretch}{1.10}
\begin{tabular}{lcccc}
\toprule
\multirow{2}{*}{\textbf{Method}}
& \multicolumn{2}{c}{\textbf{MobileNet}}
& \multicolumn{2}{c}{\textbf{ResNet-18}} \\
\cmidrule(lr){2-3} \cmidrule(lr){4-5}
& $\alpha = 0.1$ & $\alpha = 100$
& $\alpha = 0.1$ & $\alpha = 100$ \\
\midrule
\texttt{KAFAL}    & 41.16 & 43.14             & 37.96 & 42.57             \\
\texttt{LoGo}     & 39.08          & 45.87 & 37.10             & 44.95 \\
\texttt{IFAL}     & 36.64          & 41.80             & 36.89             & 42.10             \\
\texttt{FairFAL}  & 41.01 & 46.73 & 38.45 & 45.50 \\
\texttt{ImbSAM}  & 41.63 & 47.02 & 38.51 & 45.89 \\
\texttt{Focal-SAM}  & 41.78 & 47.34 & 38.54 & 45.98 \\
\texttt{SAAL}  & 40.85 & 46.54 & 38.22 & 45.37 \\
\texttt{FedLESAM}  & 42.74 & 47.90 & 39.51 & 46.72 \\
\texttt{FedGMT}  & 40.96 & 46.82 & 38.48 & 45.54 \\
\texttt{FedScar}  & 42.81 & 48.04 & 39.69 & 46.78 \\
\texttt{FedSAM}  & 42.86 & 47.91 & 39.88 & 46.85 \\
\midrule
\texttt{FalOTS}
         & \textbf{43.27} & \textbf{48.51} & \textbf{40.28} & \textbf{47.59} \\
\bottomrule
\end{tabular}
\end{table}

To evaluate the architectural robustness of \texttt{FalOTS}, we replace the default
4-layer CNN with two stronger backbones, MobileNet \citep{mobilenets}
and ResNet-18 \cite{resnet}, and compare its performance against baseline methods. As presented in Tab. \ref{tab:backbone_ablation}, \texttt{FalOTS}
consistently matches or outperforms all other baselines
across both architectures and both heterogeneity levels. \texttt{FalOTS}’s stable performance demonstrates that its core mechanisms
do not depend on any particular network design and generalize effectively to modern, deeper architectures commonly
used in practical federated systems. Note that we replace the 4-layer CNN with MobileNet and ResNet-18 without changing any other hyperparameters (which we expect to fine-tune for better performance) to match the \texttt{FairFAL} baseline.

\subsection{Ablation for $\rho$ sweep}
\label{sec:rho_sweep_appx}

\begin{table}[t]
\centering
\caption{Test accuracy (\%) under different $\rho$ values under local imbalance ratios $\alpha = 0.1$ and global imbalance $\gamma = 20$ for our \texttt{FalOTS} and \texttt{FedSAM} on CIFAR-100.}
\label{tab:rho_sweep}
\setlength{\tabcolsep}{6pt}
\renewcommand{\arraystretch}{1.12}
\resizebox{0.6\textwidth}{!}{
\begin{tabular}{c l cccc}
\toprule
\multirow{2}{*}{$\rho$} &
\multirow{2}{*}{Method} &
\multicolumn{4}{c}{Proportion of labeled samples (\%)} \\
\cmidrule(lr){3-6}
& & 15 & 25 & 35 & 45 \\
\midrule

\multirow{2}{*}{0.02}
& \texttt{FalOTS}
& \textbf{19.88} & \textbf{24.73} & \textbf{26.59} & \textbf{29.68} \\
& \texttt{FedSAM}
& 18.7 & 23.13 & 26.12 & 29.37 \\
\midrule

\multirow{2}{*}{0.05}
& \texttt{FalOTS}
& \textbf{20.18} & \textbf{25.51} & \textbf{27.39} & \textbf{29.96} \\
& \texttt{FedSAM}
& 19.43 & 24.67 & 26.81 & 29.25 \\
\midrule

\multirow{2}{*}{0.1}
& \texttt{FalOTS}
& \textbf{21.62} & \textbf{26.75} & \textbf{28.65} & \textbf{31.76} \\
& \texttt{FedSAM}
& 20.17 & 25.32 & 27.62 & 30.79 \\
\midrule

\multirow{2}{*}{0.15}
& \texttt{FalOTS}
& \textbf{22.24} & \textbf{26.26} & \textbf{28.31} & \textbf{31.44} \\
& \texttt{FedSAM}
& 21.21 & 25.07 & 27.50 & 30.65 \\
\midrule

\multirow{2}{*}{0.2}
& \texttt{FalOTS}
& \textbf{21.66} & \textbf{26.45} & \textbf{28.27} & \textbf{31.43} \\
& \texttt{FedSAM}
& 20.09 & 25.29 & 27.49 & 30.48 \\

\bottomrule
\end{tabular}
}
\end{table}

Tab.~\ref{tab:rho_sweep} examines the sensitivity of \texttt{FalOTS} and \texttt{FedSAM} to the perturbation radius $\rho$, under a fixed local heterogeneity level of $\alpha=0.1$ and a global imbalance ratio of $\gamma=20$. Across all evaluated values of $\rho$ and labeling budgets, \texttt{FalOTS} consistently surpasses \texttt{FedSAM}. For both methods, increasing $\rho$ from $0.02$--$0.05$ to moderate values generally enhances performance, while further increasing it beyond $0.1$ does not yield any consistent additional benefits. Notably, \texttt{FalOTS} reaches its highest accuracy with $\rho=0.1$ at labeling budgets of $25\%$, $35\%$, and $45\%$, whereas $\rho=0.15$ shows the best performance at $15\%$. These results suggest that \texttt{FalOTS} remains robust across a reasonably wide range of perturbation radii, with $\rho=0.1$ serving as a stable operating point; hence, we adopt it as the default setting in our experiments.

\begin{figure}[t]
    \centering
    % Subfigure (a)
    \begin{subfigure}[b]{0.48\textwidth}
        \centering
        \includegraphics[width=\textwidth]{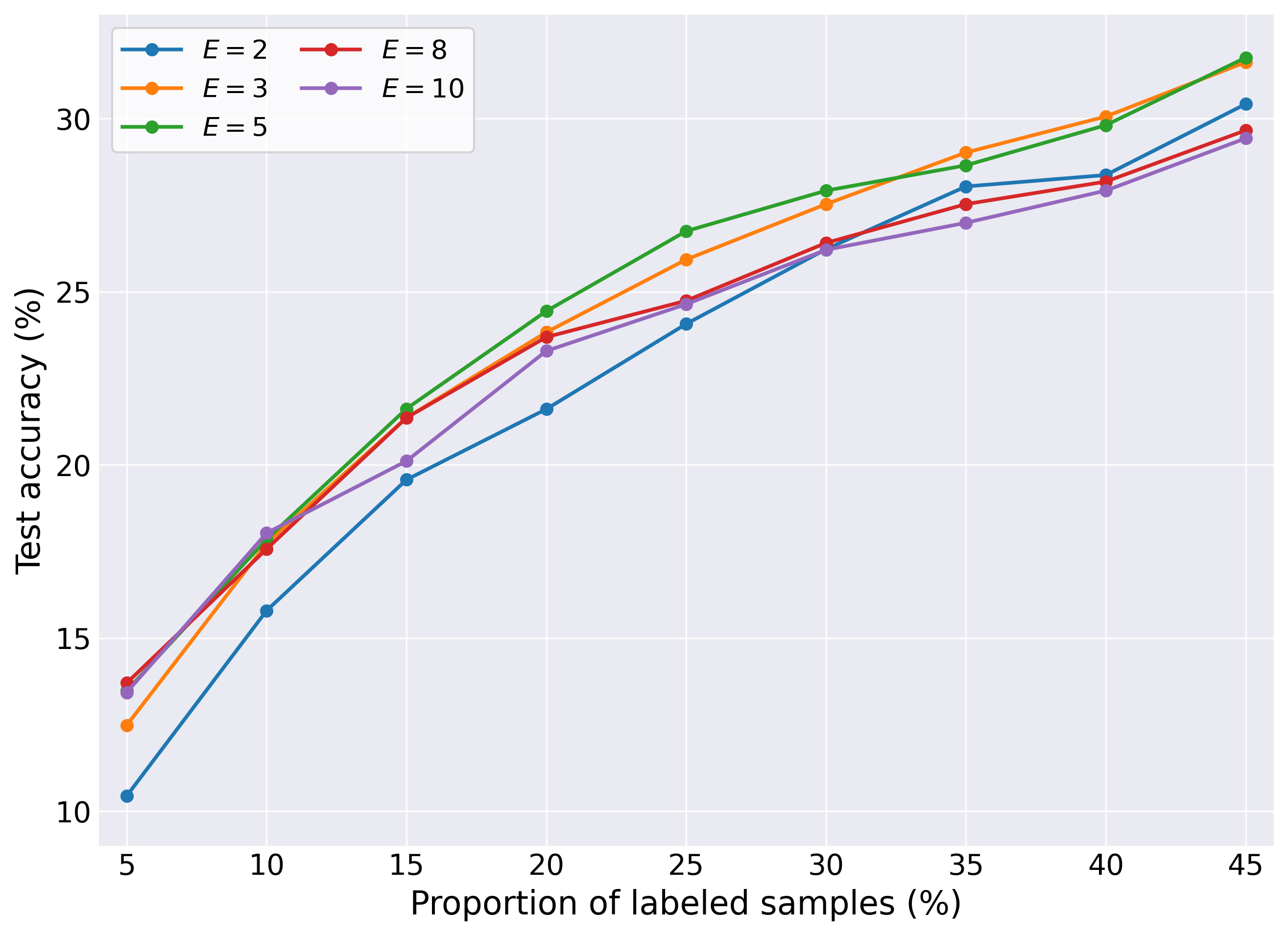} % Thay tên file ảnh của bạn
        \caption{Impact of local epochs $E$}
        \label{fig:local_epoch}
    \end{subfigure}
    \hfill % Khoảng trống tự động đẩy các hình ra đều nhau
    % Subfigure (b)
    \begin{subfigure}[b]{0.48\textwidth}
        \centering
        \includegraphics[width=\textwidth]{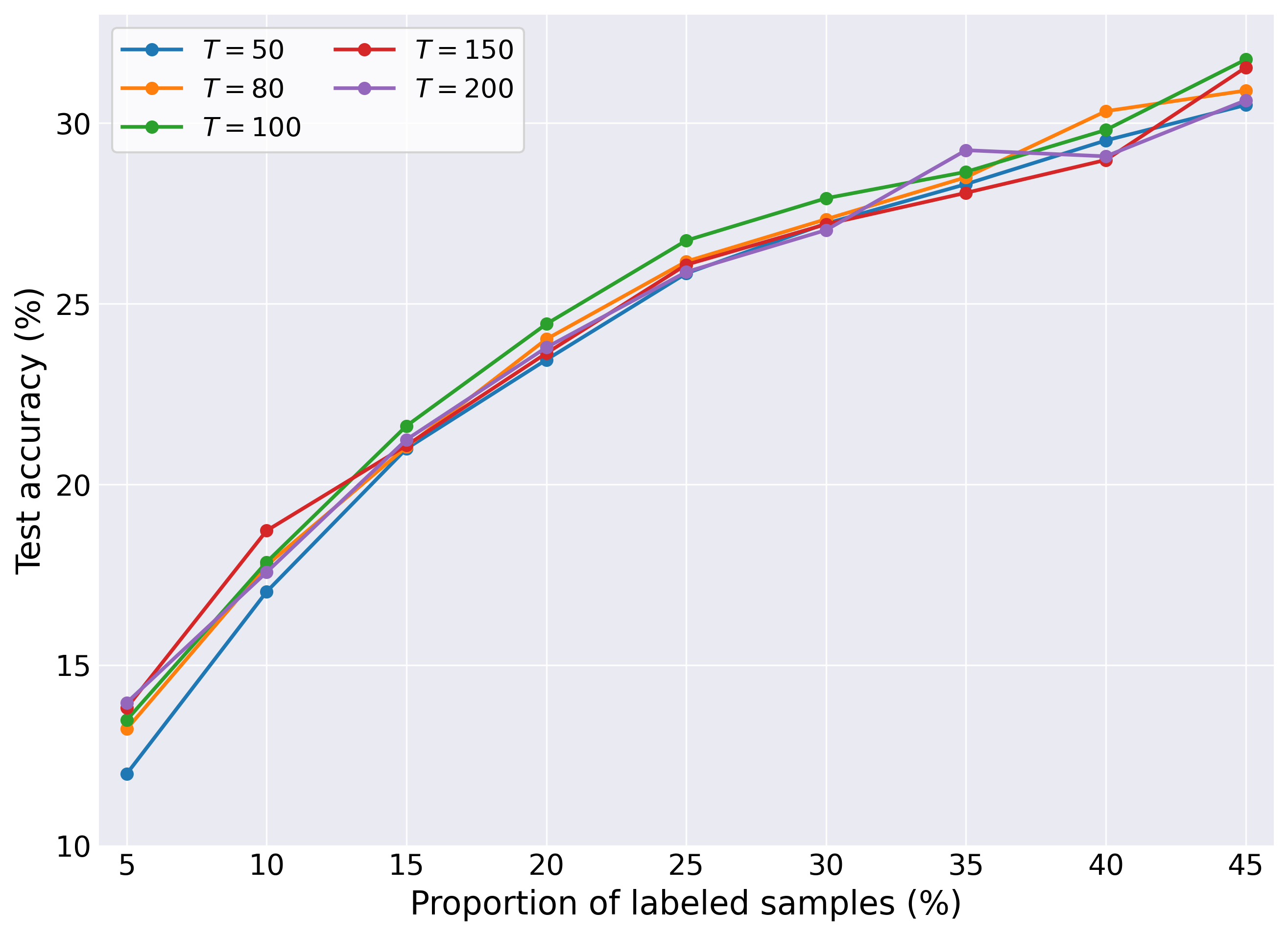}
        \caption{Impact of communication rounds $T$}
        \label{fig:communication_round}
    \end{subfigure}
    \hfill
    \caption{Ablation studies for local training epochs and communication rounds  on CIFAR-100 dataset}
    \label{fig:epoch_round_ablation}
\end{figure}

\subsection{Scalability across client counts}
\label{sec:client_count_appx}

\begin{figure}[t]
\centering
\includegraphics[width=\textwidth]{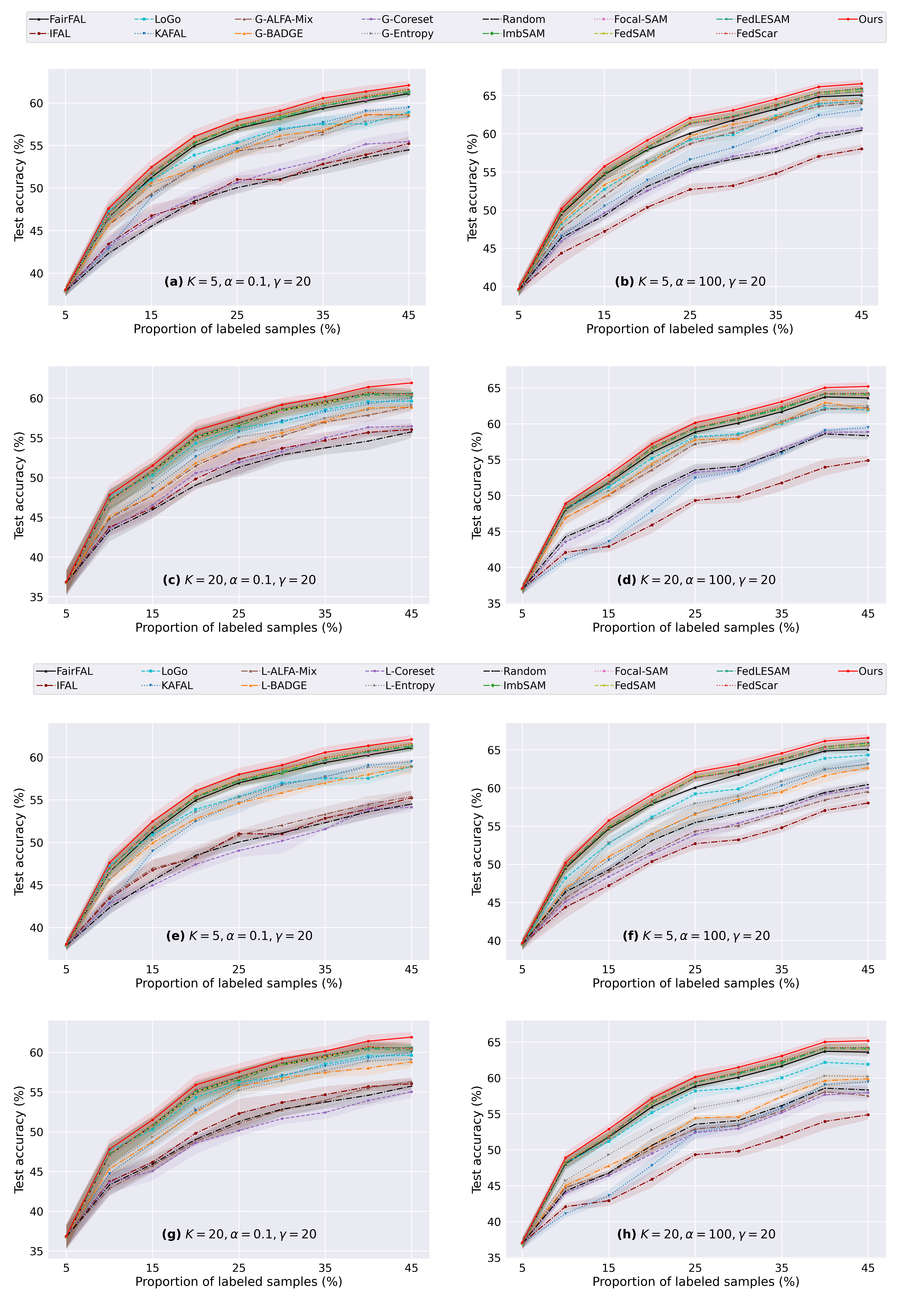}
\caption{Test accuracy vs. proportion of labeled samples on CIFAR-10 under global imbalance ($\gamma = 20$) and two heterogeneity levels ($\alpha = 0.1$ and $\alpha = 100$), evaluated with either 5 or 20 clients. Each subplot shows the corresponding specific combination of client count and heterogeneity level and compares \texttt{FalOTS} with FAL and AL baselines, as well as SAM-based algorithms in long-tailed, AL, and FL problems using either the global (G-) or local (L-) query model.
}
\label{fig:client_count}
\end{figure}

We further evaluate the scalability of \texttt{FalOTS} by varying the number of participating clients to 5 and 20 on CIFAR-10 dataset. As illustrated in Fig. \ref{fig:client_count}, \texttt{FalOTS} consistently delivers strong performance in both scenarios, surpassing all baseline methods, irrespective of the level of data fragmentation. These findings suggest that \texttt{FalOTS} effectively corrects the original SAM perturbation using an orthogonal target-aware correction mechanism.

\subsection{Impact of local heterogeneity}
\label{sec:ood_client_appx}

\begin{table}[t]
\centering
\caption{Test accuracy (\%) under different local imbalance ratios $\alpha$ and proportions of labeled samples with global imbalance $\gamma = 20$. 
Bold values indicate the better performance between \texttt{FalOTS} and \texttt{FedSAM} under the same setting.}
\label{tab:local_imbalance_comparison}
\setlength{\tabcolsep}{6pt}
\renewcommand{\arraystretch}{1.12}
\resizebox{0.85\textwidth}{!}{
\begin{tabular}{c l cccc}
\toprule
\multirow{2}{*}{Heterogeneity Level $\alpha$} &
\multirow{2}{*}{Method} &
\multicolumn{4}{c}{Proportion of labeled samples (\%)} \\
\cmidrule(lr){3-6}
& & 15 & 25 & 35 & 45 \\
\midrule

\multirow{2}{*}{0.1}
& \texttt{FalOTS}
& \textbf{21.62} & \textbf{26.75} & \textbf{28.65} & \textbf{31.76} \\
& \texttt{FedSAM}
& 20.17 & 25.32 & 27.62 & 30.79 \\
\midrule

\multirow{2}{*}{1}
& \texttt{FalOTS}
& \textbf{21.13} & \textbf{27.08} & \textbf{28.51} & \textbf{31.29} \\
& \texttt{FedSAM}
& 21.06 & 26.23 & 28.18 & 30.90 \\
\midrule

\multirow{2}{*}{10}
& \texttt{FalOTS}
& \textbf{21.98} & \textbf{26.20} & \textbf{28.00} & \textbf{31.12} \\
& \texttt{FedSAM}
& 21.59 & 25.76 & \textbf{28.00} & 31.01 \\
\midrule

\multirow{2}{*}{20}
& \texttt{FalOTS}
& \textbf{21.64} & \textbf{26.58} & \textbf{29.13} & \textbf{32.48} \\
& \texttt{FedSAM}
& 20.61 & 25.96 & 28.07 & 31.65 \\
\midrule

\multirow{2}{*}{50}
& \texttt{FalOTS}
& \textbf{21.33} & \textbf{26.31} & \textbf{29.15} & \textbf{31.47} \\
& \texttt{FedSAM}
& 20.22 & 25.58 & 28.17 & 30.95 \\
\midrule

\multirow{2}{*}{80}
& \texttt{FalOTS}
& \textbf{21.54} & \textbf{25.98} & \textbf{28.50} & \textbf{32.11} \\
& \texttt{FedSAM}
& 20.55 & 25.48 & 28.01 & 30.88 \\
\midrule

\multirow{2}{*}{100}
& \texttt{FalOTS}
& \textbf{21.87} & \textbf{26.91} & \textbf{28.49} & \textbf{30.98} \\
& \texttt{FedSAM}
& 20.78 & 25.79 & 27.83 & 30.26 \\

\bottomrule
\end{tabular}
}
\end{table}

Tab.~\ref{tab:local_imbalance_comparison} compares \texttt{FalOTS} with \texttt{FedSAM} baseline under varying heterogeneity levels $\alpha$, while fixing the global imbalance at $\gamma=20$. Across all labeled-data budgets and heterogeneity settings, \texttt{FalOTS} consistently achieves higher test accuracy than \texttt{FedSAM}, with the only tie occurring at $\alpha=10$ and 35\% labeled samples. Notably, the advantage of \texttt{FalOTS} remains evident across both low and high heterogeneity levels, indicating that its target-aware perturbation is robust to varying degrees of client heterogeneity and provides consistent benefits over conventional federated SAM.

\subsection{Impact of local epochs}
\label{sec:local_epoch_appx}

We further examine the sensitivity of \texttt{FalOTS} to the number of local training epochs \(E\) by varying \(E\) across the set \{2, 3, 5, 8, 10\}, with \(E=5\) serving as the default configuration in all primary experiments, consistent with recent works \citep{ifal, logo, fairfal}. As illustrated in Fig.~\ref{fig:local_epoch}, \texttt{FalOTS} demonstrates relatively stable performance across different values of \(E\), indicating that its effectiveness is not significantly affected by this hyperparameter. Notably, the default setting of \(E=5\) achieves the strongest or highly competitive results across most labeling budgets, securing the best outcomes at 15\%, 20\%, 25\%, 30\%, and 45\% of labeled data. While marginal improvements can occasionally be observed with \(E=8\) or \(E=10\) at very low labeling budgets, and with \(E=3\) at the 35\%–40\% range, these enhancements are limited and do not present consistent advantages across different budgets. Conversely, utilizing too few local epochs (\(E=2\)) typically results in subpar performance, whereas increasing the number of local epochs beyond 5 tends to gradually diminish accuracy at larger labeling budgets. These findings reinforce \(E=5\) as a robust and well-balanced default choice for \texttt{FalOTS} and other FAL methods as well.

\subsection{Impact of communication rounds}
\label{sec:round_appx}

We further assess the sensitivity of \texttt{FalOTS} to the number of communication rounds $T$ by varying $T$ within the set $\{50, 80, 100, 150, 200\}$, with $T=100$ designated as the default setting for our main experiments, consistent with recent work \citep{ifal, logo, fairfal}. As illustrated in Fig.~\ref{fig:communication_round}, \texttt{FalOTS} demonstrates generally stable performance across a broad range of communication budgets. Notably, $T=100$ strikes an optimal balance between predictive performance and communication cost. Specifically, $T=100$ achieves the highest accuracy at several intermediate labeling budgets ($15\%$–$30\%$) and also reaches the maximum final accuracy with $45\%$ labeled data. Using fewer communication rounds, particularly $T=50$, tends to result in lower performance, suggesting that limited communication can hinder global model convergence. On the other hand, increasing the communication budget beyond $100$ rounds does not consistently yield improvements; although $T=150$ or $T=200$ may perform better at certain labeling budgets, these gains are not maintained throughout the acquisition process and come with significantly higher communication overhead. Overall, these findings indicate that \texttt{FalOTS} is not highly sensitive to the communication budget, supporting the choice of $T=100$ as an effective and computationally balanced default setting.

\subsection{Impact of selected target distribution in \texttt{FalOTS}}
\label{sec:target_prior_appx}

Tab.~\ref{tab:target_distribution_ablation} examines how the target class prior used to construct the orthogonal correction affects balanced test accuracy across labeled-data budgets. Standard SAM applies no target correction, corresponding to $\ptgt=\pemp$ and unit weights on the labeled support. The \emph{Pool} variant uses $\ptgt=\widehat{\pi}_{\mathrm{pool}}$, a label-free estimate of $\ppool$ obtained by averaging the global model's softmax predictions over examples in the full client pools $\{\mathcal P_k\}$ and applying an exponential moving average. For this ablation, this estimate is refreshed at the start of each communication round. The \emph{Partial uniform} variant uses $\ptgt(y)=(1-\lambda)\pemp(y)+\lambda/C$ with $\lambda=0.5$, whereas the \emph{Uniform} variant sets $\ptgt(y)=1/C$ for every class. Each corrected variant computes $w(y)$ according to Eq.~\ref{eq:weights}, with $w(y)=0$ when $\pemp(y)=0$, and uses the resulting weighted gradient to construct the orthogonal correction while retaining the unweighted descent loss. All three variants outperform standard SAM at every reported budget. Partial uniform achieves the highest accuracy at $15\%$, exceeding SAM by $1.52$pp, although its advantage over Uniform is only $0.07$pp. Uniform performs best at the remaining budgets, improving over SAM by $1.43$, $1.03$, and $0.97$pp at $25\%$, $35\%$, and $45\%$, respectively. These results support using a target prior aligned with the class-balanced evaluation objective, with the uniform prior providing the strongest performance at the three larger budgets.

\subsection{Sensitivity to prior reweighting strength}
\label{sec:reweight_strength_appx}

% \begin{table}[t]
% \centering
% \caption{Impact of correction strength on test accuracy (\%) under different labeled-data ratios.}
% \label{tab:correction_strength}
% \setlength{\tabcolsep}{8pt}
% \renewcommand{\arraystretch}{1.12}

% \begin{tabular}{ccccc}
% \toprule
% \multirow{2}{*}{Correction Factor} &
% \multicolumn{4}{c}{Proportion of labeled samples (\%)} \\
% \cmidrule(lr){2-5}
% & 15 & 25 & 35 & 45 \\
% \midrule

% 0.5 & 20.89 & 25.91 & 28.02 & 30.87 \\
% 0.8 & \underline{21.16} & \underline{26.37} & \underline{28.44} & \underline{31.30} \\
% 1.0 & \textbf{21.62} & \textbf{26.75} & \textbf{28.65} & \textbf{31.76} \\
% 1.5 & 20.23 & 25.33 & 27.89 & 30.82 \\
% 2.0 & 20.19 & 25.38 & 27.68 & 30.85 \\

% \bottomrule
% \end{tabular}
% \end{table}

% \begin{table}[t]
%     \centering
%     \caption{Impact of the target distribution used to construct the SAM ascent direction. Values report balanced test accuracy (\%) at different labeled-data budgets.}
%     \label{tab:target_distribution_ablation}
%     \begin{tabular}{lcccc}
%         \toprule
%         \textbf{Target distribution} & \textbf{15\%} & \textbf{25\%} & \textbf{35\%} & \textbf{45\%} \\
%         \midrule
%         None (Standard SAM) & 20.17 & 25.32 & 27.62 & 30.79 \\
%         Pool                & 21.53 & 26.06 & 28.03 & 30.83 \\
%         Partial uniform     & \textbf{21.69} & 26.04 & 28.43 & 31.04 \\
%         Uniform             & 21.62 & \textbf{26.75} & \textbf{28.65} & \textbf{31.76} \\
%         \bottomrule
%     \end{tabular}
% \end{table}

\begin{table*}[t]
\centering

\begin{minipage}[t]{0.49\textwidth}
\centering
\caption{Impact of correction strength on test accuracy (\%) under different labeled-data ratios.}
\label{tab:correction_strength}

\setlength{\tabcolsep}{5pt}
\renewcommand{\arraystretch}{1.12}

\resizebox{\linewidth}{!}{%
\begin{tabular}{ccccc}
\toprule
\multirow{2}{*}{Correction Factor} &
\multicolumn{4}{c}{Proportion of labeled samples (\%)} \\
\cmidrule(lr){2-5}
& 15 & 25 & 35 & 45 \\
\midrule

0.5 & 20.89 & 25.91 & 28.02 & 30.87 \\
0.8 & \underline{21.16} & \underline{26.37} & \underline{28.44} & \underline{31.30} \\
1.0 & \textbf{21.62} & \textbf{26.75} & \textbf{28.65} & \textbf{31.76} \\
1.5 & 20.23 & 25.33 & 27.89 & 30.82 \\
2.0 & 20.19 & 25.38 & 27.68 & 30.85 \\

\bottomrule
\end{tabular}%
}
\end{minipage}
\hfill
\begin{minipage}[t]{0.49\textwidth}
\centering
\caption{Impact of the target distribution used to construct the SAM ascent direction. Values report balanced test accuracy (\%) at different labeled-data budgets.}
\label{tab:target_distribution_ablation}

\setlength{\tabcolsep}{5pt}
\renewcommand{\arraystretch}{1.12}

\resizebox{\linewidth}{!}{%
\begin{tabular}{lcccc}
\toprule
\textbf{Target distribution} &
15\% &
25\% &
35\% &
45\% \\
\midrule

None (Standard SAM) & 20.17 & 25.32 & 27.62 & 30.79 \\
Pool                & 21.53 & \underline{26.06} & 28.03 & 30.83 \\
Partial uniform     & \textbf{21.69} & 26.04 & \underline{28.43} & \underline{31.04} \\
Uniform             & \underline{21.62} & \textbf{26.75} & \textbf{28.65} & \textbf{31.76} \\

\bottomrule
\end{tabular}%
}
\end{minipage}

\end{table*}

We generalize Eq.~\ref{eq:weights} to 
$$w_{\psi}(y)=\left(\frac{\ptgt(y)}{\pemp(y)}\right)^{\psi}$$ 

when $\pemp(y)>0$, 
and zero otherwise, where $\psi$ controls the strength of class-prior reweighting and $\psi=1$ recovers our default formulation. We evaluate $\psi\in\{0.5,0.8,1.0,1.5,2.0\}$ across labeled budgets of $15$--$45\%$. As shown in Tab. \ref{tab:correction_strength}, the default $\psi=1$ achieves the highest accuracy at every reported budget, with $\psi=0.8$ consistently ranking second. Both weaker and stronger reweighting yield lower accuracy; at the $45\%$ budget, accuracy decreases from $31.76\%$ at $\psi=1$ to $30.87\%$ and $30.85\%$ at $\psi=0.5$ and $\psi=2$, respectively. These results support the unmodified prior ratio as the default choice within the evaluated settings.

% =============================================================================
% Appendix K: experiments added in the ICLR 2027 revision (rebuttal)
% =============================================================================
\section{\rev{Additional Experiments from the Revision}}
\label{sec:revision_appx}

\rev{This appendix collects the experiments added in response to the reviews. Unless stated otherwise, the protocol is that of Sec.~\ref{sec:experiment}: \texttt{FairFAL} acquisition, \texttt{FedAvg}, a 4-layer CNN, $\gamma=20$, $T=100$ rounds, $E=5$ local epochs and ten clients. Tables marked ``5 seeds'' follow the main protocol; the remaining ablations follow the single-seed protocol of Appx.~\ref{sec:additional_ablation_appx} on CIFAR-100 with $\alpha=0.1$.}

% -----------------------------------------------------------------------------
\subsection{\rev{Simpler reweighting alternatives}}
\label{sec:simple_alt_appx}

\rev{All variants use the class weights $w=\ptgt/\pemp$ of Eq.~\ref{eq:weights}, refreshed at every acquisition phase exactly as in Algorithm~\ref{alg:falots-framework}:
\begin{itemize}[leftmargin=1.4em, itemsep=1pt]
\item \texttt{CB-SGD} (weighted loss): SGD on the self-normalized weighted loss $L_w$ (Eq.~\ref{eq:weighted-loss}); one gradient evaluation per step.
\item \texttt{CB-SGD} (balanced sampling): SGD with class-balanced mini-batches (a class present in the local labeled set is drawn uniformly, then an example of that class); one gradient evaluation per step.
\item SGD / \texttt{FedSAM} / \texttt{FalOTS} + Ratio Loss: the Ratio Loss of \citet{wang2021addressing}, instantiated with the observed global labeled histogram in place of the monitored class composition (in FAL the histogram is known to the server).
\item \texttt{W-SAM}: SAM whose ascent direction is the target-weighted gradient itself, $\epsilon=\rho\,\gtgt/\norm{\gtgt}$, with the unweighted descent of Eq.~\ref{eq:tasam-perp}; two gradient evaluations per step.
\item \texttt{CB-SAM}: SAM with both ascent and descent computed on $L_w$; two gradient evaluations per step.
\item \texttt{FedSAM}, $T=150$: the same number of gradient evaluations per phase as \texttt{FalOTS} with $T=100$.
\item \texttt{W-SAM}, $T=150$: the same number of gradient evaluations per phase as \texttt{FalOTS} with $T=100$.
\end{itemize}
Tab.~\ref{tab:simple_alt_full} reports all budgets on CIFAR-100. Replacing the ascent direction (\texttt{W-SAM}) is the strongest alternative but remains below \texttt{FalOTS} at every budget, as Proposition~\ref{prop:dominance}(i) predicts; using the weights in the descent objective (\texttt{CB-SGD}, \texttt{CB-SAM}) is neutral or harmful in this low-label regime, where tail classes have only a handful of labeled examples~\citep{byrd2019effect}. The Ratio Loss is complementary; adding it on top of \texttt{FalOTS} yields a further improvement.}

\begin{table}[t]
\centering
\caption{\rev{Simpler reweighting alternatives on CIFAR-100 ($\gamma=20$; 5 seeds): test accuracy (\%) vs. labeled budget. \textbf{Bold}: best single method per column.}}
\label{tab:simple_alt_full}
\setlength{\tabcolsep}{4.5pt}
\renewcommand{\arraystretch}{1.08}
\resizebox{\textwidth}{!}{%
\begin{tabular}{ll|cccc|cccc}
\toprule
& & \multicolumn{4}{c|}{$\alpha=0.1$} & \multicolumn{4}{c}{$\alpha=100$} \\
Weights act on & Method & 15\% & 25\% & 35\% & 45\% & 15\% & 25\% & 35\% & 45\% \\
\midrule
-- & \texttt{FairFAL} (SGD) & 18.23 & 23.74 & 25.74 & 29.24 & 18.76 & 24.68 & 26.42 & 30.03 \\
descent & \texttt{FairFAL} (SGD) + Ratio Loss & 18.51 & 23.96 & 25.88 & 29.42 & 19.02 & 24.89 & 26.59 & 30.10 \\
descent & \texttt{CB-SGD} (weighted loss) & 17.98 & 23.45 & 25.44 & 29.16 & 18.52 & 24.35 & 26.09 & 29.74 \\
descent & \texttt{CB-SGD} (balanced sampling) & 18.11 & 23.60 & 25.61 & 29.03 & 18.51 & 24.19 & 26.03 & 28.66 \\
\midrule
-- & \texttt{FedSAM} & 20.70 & 25.98 & 28.50 & 30.73 & 20.79 & 26.19 & 28.62 & 31.18 \\
descent & \texttt{FedSAM} + Ratio Loss & 20.82 & 26.05 & 28.54 & 30.88 & 20.90 & 26.27 & 28.69 & 31.26 \\
-- & \texttt{FedSAM}, $T=150$ & 20.82 & 26.09 & 28.61 & 30.81 & 20.86 & 26.24 & 28.67 & 31.23 \\
ascent (replace) & \texttt{W-SAM} & 20.90 & 26.11 & 28.52 & 30.94 & 21.03 & 26.31 & 28.70 & 31.36 \\
ascent (replace) & \texttt{W-SAM}, $T=150$ & 20.97 & 26.03 & 28.54 & 30.98 & 21.12 & 26.37 & 28.66 & 31.45 \\
ascent + descent & \texttt{CB-SAM} & 20.58 & 25.77 & 28.25 & 30.59 & 20.61 & 25.94 & 28.33 & 30.97 \\
\midrule
\rowcolor{tasamblue}
ascent (orthogonal) & \texttt{FalOTS} & \textbf{21.45} & \textbf{26.47} & \textbf{28.87} & \textbf{31.95} & \textbf{21.49} & \textbf{26.60} & \textbf{28.81} & \textbf{31.63} \\
ascent (orth.) + descent & \texttt{FalOTS} + Ratio Loss & 21.53 & 26.58 & 28.96 & 32.17 & 21.57 & 26.68 & 28.90 & 31.79 \\
\bottomrule
\end{tabular}}
\end{table}

\begin{figure}[h]
\centering
\includegraphics[width=\textwidth]{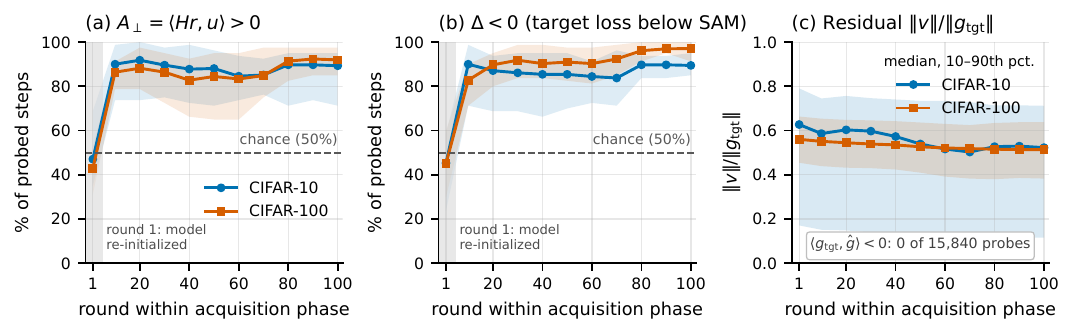}
\vspace{-6mm}
\caption{\rev{Measured mechanism of \texttt{FalOTS} along full FAL runs ($\gamma=20$, $\alpha=0.1$; 7{,}920 probes per dataset, \texttt{FalOTS} iterates, oracle target gradient). (a) Fraction of probed local steps with $A_\perp=\inner{Hr}{u}>0$ and (b) with a lower paired one-step target loss than SAM, per round within a phase (line: mean over the nine phases; band: range over phases). (c) Residual magnitude $\norm v/\norm{\gtgt}$ (line: median; band: 10th--90th percentile).}}
\label{fig:curvature_residual}
\end{figure}

\subsection{\rev{Empirical verification of the curvature condition}}
\label{sec:curvature_appx}

\rev{\paragraph{Protocol.} We instrument one full FAL run per dataset (CIFAR-10 and CIFAR-100, $\gamma=20$, $\alpha=0.1$, nine acquisition phases). At rounds $t\in\{1,10,20,\dots,100\}$ of every phase, for each of the ten clients and eight fixed mini-batches per client (7{,}920 probes per run), we compute $\gemp$, $\ghat$, $\gtgt$, $v$ and $u$ exactly as in Algorithm~\ref{alg:falots}, and $Hu$ by double back-propagation on the mini-batch loss (no explicit Hessian). The target-risk gradient $r=\nabla\Rtgt(\theta)$ is estimated in three ways: (i) the weighted gradient of Eq.~\ref{eq:weighted-loss} on the global labeled set, the estimator justified by Proposition~\ref{prop:target-gradient}; (ii) the same on the client's local labeled set; and (iii) an oracle, the gradient of the unweighted loss on a class-balanced held-out split that is never used for training. We record $A_\perp=\inner{r}{Hu}$ and the paired one-step difference $\Delta=\Rtgt(\theta^+_{\texttt{FalOTS}})-\Rtgt(\theta^+_{\mathrm{SAM}})$, where both updates start from the same $\theta$ and mini-batch and $\Rtgt$ is evaluated with the same estimate as $r$. Eq.~\ref{eq:target-relative} predicts $\Delta\approx-\eta\rho A_\perp$; we report how often the signs agree and how often the first-order term $\eta\rho|A_\perp|$ exceeds the measured remainder $|\Delta+\eta\rho A_\perp|$. To check that the result is not specific to the \texttt{FalOTS} trajectory, we repeat the probes on the iterates of a \texttt{FedSAM} run. Probes do not affect training.}

\rev{\paragraph{Results.} Tab.~\ref{tab:curvature_stats} and Fig.~\ref{fig:curvature_residual} summarize the measurements. With the oracle estimate, $A_\perp>0$ in 84.8\% (CIFAR-10) and 83.2\% (CIFAR-100) of all probed steps, and in 88.6\% and 87.2\% after the first round of each phase. In that first round the model has just been re-initialized (Algorithm~\ref{alg:falots-framework}), $A_\perp\approx0$ and both signs are equally likely; from round 10 on the fraction stays between 83\% and 92\% in every round (Fig.~\ref{fig:curvature_residual}a), and between 76\% and 91\% in every phase. The paired one-step target loss is lower for \texttt{FalOTS} in 83.3\% and 87.6\% of all steps (91.8\% on CIFAR-100 after round 1), and the sign of $\Delta$ agrees with that of $-A_\perp$ in 91.1\% and 86.5\%. The practical estimators give the same picture with slightly lower fractions, as expected from their noise. On CIFAR-10 the first-order term also dominates the remainder in most steps (76--84\%); on CIFAR-100 the remainder is often of comparable size (52--65\%), yet the sign of $\Delta$ is still predicted correctly in 78--87\% of the steps, so the second-order terms rarely reverse the comparison. The \texttt{FedSAM} iterates give similar fractions, so the condition is a property of the loss landscape under imbalance rather than of the \texttt{FalOTS} trajectory. The condition is sufficient rather than necessary, and Eq.~\ref{eq:target-relative} is a one-step statement, but the measurements show that the mechanism identified by Proposition~\ref{prop:isolated} is active in the large majority of local steps in the regime where \texttt{FalOTS} improves accuracy.}

\begin{table}[t]
\centering
\caption{\rev{Verification of the curvature condition: percent of probed local steps ($\gamma=20$, $\alpha=0.1$; 7{,}920 probes per row). Values in parentheses exclude the first round of each phase. ``$1^{\mathrm{st}}$-order dominant'': $\eta\rho|A_\perp|>|\Delta+\eta\rho A_\perp|$.}}
\label{tab:curvature_stats}
\setlength{\tabcolsep}{5pt}
\renewcommand{\arraystretch}{1.08}
\resizebox{\textwidth}{!}{%
\begin{tabular}{lll|cccc}
\toprule
Dataset & Iterates & Estimate of $r$ & $A_\perp>0$ & $\Delta<0$ & $\mathrm{sign}(\Delta)=\mathrm{sign}(-A_\perp)$ & $1^{\mathrm{st}}$-order dominant \\
\midrule
CIFAR-10 & \texttt{FalOTS} & global weighted (Prop.~\ref{prop:target-gradient}) & 80.3 (83.6) & 79.9 (83.4) & 87.8 (89.2) & 75.6 (76.8) \\
CIFAR-10 & \texttt{FalOTS} & local weighted & 84.8 (84.5) & 74.9 (75.9) & 85.5 (86.6) & 80.1 (81.3) \\
CIFAR-10 & \texttt{FalOTS} & oracle (held-out, balanced) & 84.8 (88.6) & 83.3 (87.1) & 91.1 (93.2) & 83.6 (86.4) \\
% CIFAR-10 & \texttt{FedSAM} & oracle (held-out, balanced) & 81.1 (84.2) & 76.2 (80.1) & 89.6 (91.7) & 83.0 (85.6) \\
\midrule
CIFAR-100 & \texttt{FalOTS} & global weighted (Prop.~\ref{prop:target-gradient}) & 76.1 (78.6) & 84.3 (88.0) & 79.6 (81.5) & 51.7 (54.8) \\
CIFAR-100 & \texttt{FalOTS} & local weighted & 75.4 (76.2) & 72.9 (75.6) & 77.5 (79.7) & 64.7 (68.2) \\
CIFAR-100 & \texttt{FalOTS} & oracle (held-out, balanced) & 83.2 (87.2) & 87.6 (91.8) & 86.5 (89.3) & 62.7 (66.7) \\
% CIFAR-100 & \texttt{FedSAM} & oracle (held-out, balanced) & 87.5 (91.9) & 89.6 (93.8) & 88.4 (91.1) & 70.3 (74.9) \\
\bottomrule
\end{tabular}}
\end{table}

\subsection{\rev{Residual geometry and the parallel component}}
\label{sec:residual_geometry_appx}

\rev{Using the same probes, we record the residual magnitude $\norm v/\norm{\gtgt}$ (the sine of the angle between $\gtgt$ and $\ghat$), the alignment $\cos\angle(\gtgt,\gemp)$, the indicator $\inner{\gtgt}{\ghat}<0$ and how often the zero-guard of Algorithm~\ref{alg:falots} is triggered (Tab.~\ref{tab:residual_stats}, Fig.~\ref{fig:curvature_residual}c). Two observations matter for the concerns about degeneration and about the discarded parallel component. First, the local projection does not remove the global information: the median $\norm v/\norm{\gtgt}$ is 0.56 on CIFAR-10 and 0.53 on CIFAR-100, it lies between 0.51 and 0.61 in every acquisition phase, and the zero-guard was never triggered. On CIFAR-100, where a mini-batch covers many classes with different weights, the residual never falls below 0.24 (10th percentile 0.40); on CIFAR-10 small residuals are more frequent but still rare (below 0.05 in 1.7\% of the probes). Second, $\gtgt$ and $\gemp$ are positively aligned in every probe (median cosine 0.83 and 0.85), as expected for two positive combinations of the same per-class gradients: $\inner{\gtgt}{\ghat}<0$ occurred in 0 of the 15{,}840 probes (0 of 31{,}680 including the \texttt{FedSAM} iterates). Consequently, a variant that keeps the parallel component only when it is negative coincides with \texttt{FalOTS} at every probed step, and the variant that always keeps it is the ``no ortho'' variant of Fig.~\ref{fig:impact_k}, which is consistently worse than \texttt{FalOTS}.}

\begin{table}[t]
\centering
\caption{\rev{Residual geometry over all probes ($\gamma=20$, $\alpha=0.1$, \texttt{FalOTS} iterates; 7{,}920 probes per dataset).}}
\label{tab:residual_stats}
\setlength{\tabcolsep}{5pt}
\renewcommand{\arraystretch}{1.08}
\resizebox{0.95\textwidth}{!}{%
\begin{tabular}{l|cccc|cc|cc}
\toprule
& \multicolumn{4}{c|}{$\norm v/\norm{\gtgt}$} & \multicolumn{2}{c|}{\% of probes with $\norm v/\norm{\gtgt}<\tau$} & median & \% with \\
Dataset & median & 10th pct. & 90th pct. & min. & $\tau=0.1$ & $\tau=0.3$ & $\cos\angle(\gtgt,\gemp)$ & $\inner{\gtgt}{\ghat}<0$ \\
\midrule
CIFAR-10  & 0.56 & 0.12 & 0.74 & 0.011 & 8.5 & 31.2 & 0.83 & 0.0 \\
CIFAR-100 & 0.53 & 0.40 & 0.66 & 0.248 & 0.0 & 0.6 & 0.85 & 0.0 \\
\bottomrule
\end{tabular}}
\end{table}

\subsection{\rev{Residual thresholding and magnitude-aware correction}}
\label{sec:threshold_appx}

\rev{Normalizing a small residual to unit length raises the question of stability when the empirical and target priors are nearly identical. Two safeguards are natural: \emph{residual thresholding}, which sets $u=0$ whenever $\norm v/\norm{\gtgt}<\tau$, and a \emph{magnitude-aware} correction $\epsilon=\rho\ghat+\rho\min\{1,(\norm v/\norm{\gtgt})/\kappa\}\,u$, which shrinks the correction smoothly when the residual is small so that the total norm interpolates between $\rho$ and $\rho\sqrt2$. We evaluate both in the severe-mismatch regime ($\gamma=20$) and in a near-matched regime ($\gamma=1$ pool with a class-balanced initial labeled set, so that $\pemp\approx\ptgt$). Tab.~\ref{tab:threshold} reports the results. Under $\gamma=20$ the ratio $\norm v/\norm{\gtgt}$ never falls below $0.24$ on the probes of Appx.~\ref{sec:residual_geometry_appx}, so $\tau=0.1$ is never active, and the thresholded run is identical to the default, while $\tau=0.3$ (active in $0.6\%$ of steps) and the magnitude-aware variant are $0.10$--$0.23$ pp below the default. Under $\gamma=1$ the thresholds are active in $31\%$ and $74\%$ of steps, in which the update reduces to \texttt{FedSAM}, and accuracy moves from the default towards \texttt{FedSAM}, consistent with Proposition~\ref{prop:preserve}(2). The default construction is therefore already well behaved when priors nearly match: the correction is first-order neutral (Proposition~\ref{prop:orth-opt}) and bounded (Proposition~\ref{prop:preserve}(3)), so its worst case is a benign orthogonal perturbation of radius $\rho$.}

\begin{table}[t]
\centering
\caption{\rev{Residual thresholding ($\tau$) and magnitude-aware correction ($\kappa$) on CIFAR-100 ($\alpha=0.1$, single seed). ``Active'': percentage of local steps in which the threshold zeroes the correction. $^\dagger$Under $\gamma=20$ the ratio $\norm v/\norm{\gtgt}$ never falls below $0.24$ (Tab.~\ref{tab:residual_stats}), so $\tau=0.1$ is never active and the run is identical to the default.}}
\label{tab:threshold}
\setlength{\tabcolsep}{5pt}
\renewcommand{\arraystretch}{1.08}
\resizebox{\textwidth}{!}{%
\begin{tabular}{l|cccc|c|cccc|c}
\toprule
& \multicolumn{5}{c|}{$\gamma=20$ (severe mismatch)} & \multicolumn{5}{c}{$\gamma=1$ with class-balanced initial set (near-matched)} \\
Variant & 15\% & 25\% & 35\% & 45\% & Active & 15\% & 25\% & 35\% & 45\% & Active \\
\midrule
\texttt{FedSAM} & 20.17 & 25.32 & 27.62 & 30.79 & -- & 33.16 & 37.03 & 39.20 & 40.96 & -- \\
\texttt{FalOTS} (default) & 21.62 & 26.75 & 28.65 & 31.76 & 0 & 33.63 & 37.55 & 39.67 & 41.38 & 0 \\
\texttt{FalOTS} + threshold $\tau=0.1$ & 21.62 & 26.75 & 28.65 & 31.76 & 0.0$^\dagger$ & 33.41 & 37.34 & 39.42 & 41.21 & 31 \\
\texttt{FalOTS} + threshold $\tau=0.3$ & 21.41 & 26.52 & 28.47 & 31.55 & 0.6 & 33.26 & 37.10 & 39.22 & 41.02 & 74 \\
\texttt{FalOTS} + magnitude-aware $\kappa=0.5$ & 21.49 & 26.61 & 28.55 & 31.62 & -- & 33.51 & 37.43 & 39.57 & 41.27 & -- \\
\bottomrule
\end{tabular}}
\end{table}

\subsection{\rev{Equal-compute comparison with \texttt{FedSAM}}}
\label{sec:equal_compute_appx}

\rev{Per local step, \texttt{FedSAM} uses two gradient evaluations and \texttt{FalOTS} three. In our implementation, the forward pass at the unperturbed point is shared between the empirical and the target-weighted gradients (per-example losses are computed once and back-propagated twice), so the measured overhead is one backward pass. Tab.~\ref{tab:equal_compute} compares the methods under two budgets: equal gradient evaluations (\texttt{FedSAM} with $T=150$ rounds or $E=8$ local epochs against \texttt{FalOTS} with $T=100$, $E=5$) and \texttt{FalOTS} with fewer rounds ($T=67$, equal gradient evaluations to \texttt{FedSAM} with $T=100$). Wall-clock is the client compute time of a complete nine-phase FAL run on CIFAR-100 with one NVIDIA RTX 4090, averaged over seeds. The advantage of \texttt{FalOTS} persists under both budgets: additional rounds or epochs give \texttt{FedSAM} only marginal gains or even harmful, in line with the flat $T$, $E$ sensitivities in Fig.~\ref{fig:communication_round} and Fig.~\ref{fig:local_epoch}, while \texttt{FalOTS} with one third fewer rounds still exceeds \texttt{FedSAM} with the full budget. In cross-device FAL, the binding costs are usually annotation and communication rather than client compute on a small CNN, which is why Sec.~\ref{sec:comparison} emphasizes rounds; the equal-compute comparison shows that the conclusion does not depend on this emphasis.}

\begin{table}[!htbp]
\centering
\caption{\rev{Equal-compute comparison (5 seeds; final-round accuracy at the 45\% budget, $\gamma=20$). Gradient evaluations are per local step; the relative budget counts gradient evaluations per acquisition phase; wall-clock is measured on CIFAR-100.}}
\label{tab:equal_compute}
\setlength{\tabcolsep}{4pt}
\renewcommand{\arraystretch}{1.08}
\resizebox{\textwidth}{!}{%
\begin{tabular}{l|ccc|cc|cc}
\toprule
& & & & \multicolumn{2}{c|}{CIFAR-10} & \multicolumn{2}{c}{CIFAR-100} \\
Method & Grad./step & Rel.\ budget & Wall-clock (s) & $\alpha=0.1$ & $\alpha=100$ & $\alpha=0.1$ & $\alpha=100$ \\
\midrule
\texttt{FairFAL} (SGD), $T=100$ & 1 & 0.5 & 1{,}407 & 60.46 & 64.53 & 29.24 & 30.03 \\
\texttt{FedSAM}, $T=100$ & 2 & 1.0 & 1{,}978 & 62.04 & 66.91 & 30.73 & 31.18 \\
\texttt{FedSAM}, $T=150$ (equal grad.\ evals) & 2 & 1.5 & 2{,}954 & 62.30 & 66.77 & 30.81 & 31.23 \\
\texttt{FedSAM}, $E=8$ (equal grad.\ evals) & 2 & 1.6 & 2{,}784 & 61.93 & 66.77 & 30.69 & 31.06 \\
\midrule
\texttt{FalOTS}, $T=67$ (equal grad.\ evals to \texttt{FedSAM}) & 3 & 1.0 & 1{,}513 & 62.87 & 67.71 & 31.41 & 31.37 \\
\rowcolor{tasamblue}
\texttt{FalOTS}, $T=100$ & 3 & 1.5 & 2{,}195 & \textbf{63.28} & \textbf{68.28} & \textbf{31.95} & \textbf{31.63} \\
\bottomrule
\end{tabular}}
\end{table}

\subsection{\rev{Category-specific results}}
\label{sec:per_class_appx}

\begin{figure}[t]
\centering
\includegraphics[width=\textwidth]{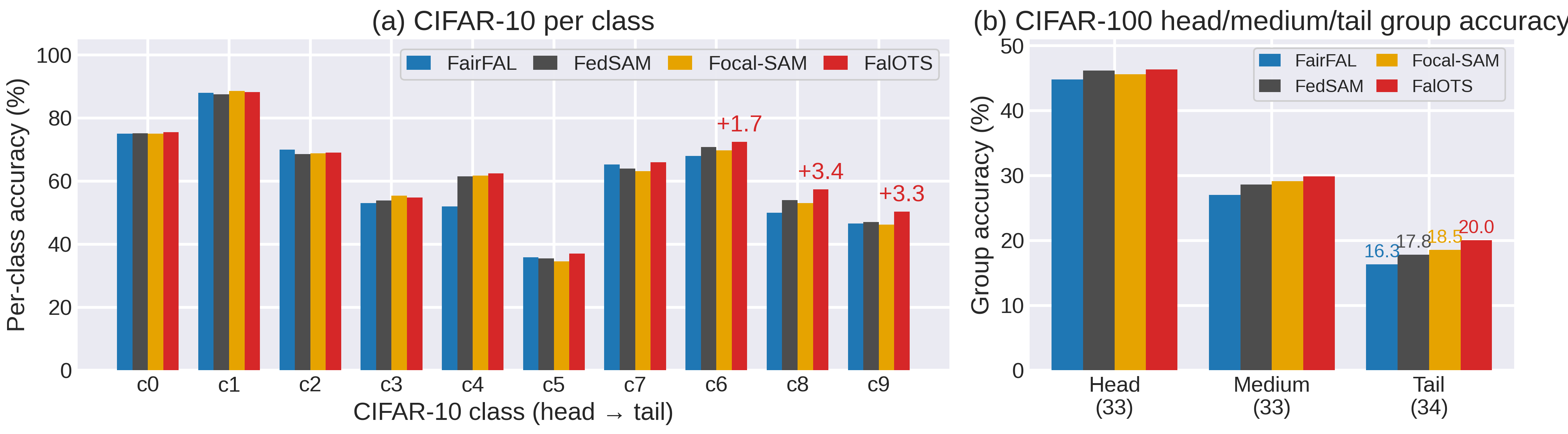}
\caption{\rev{Category-specific results at the 45\% budget ($\gamma=20$, $\alpha=0.1$). (a) Per-class accuracy on CIFAR-10, classes sorted from head to tail; (b) head/medium/tail accuracy on CIFAR-100.}}
\label{fig:per_class}
\end{figure}

\rev{We report accuracy on three groups of classes, as is customary in long-tailed recognition~\citep{liu2019large}. The absolute cut-offs of \citet{liu2019large} (many-shot: more than 100 training images; few-shot: fewer than 20) do not transfer to our benchmarks: with $\gamma=20$ the rarest class still has 25 pooled images, so the few-shot group would be empty. We therefore rank the classes by their pooled count $n_c$ (Appx.~\ref{sec:training_detail_appx}) and split them into equal thirds, the remainder going to the rarer groups: head, medium and tail contain 33/33/34 classes on CIFAR-100 ($n_c\ge189$, $69$--$184$ and $25$--$67$ pooled images). Fig.~\ref{fig:per_class} shows the per-class accuracy on CIFAR-10 and the group accuracies on CIFAR-100. Across datasets, the gains of \texttt{FalOTS} are concentrated on the medium and tail groups while head accuracy is preserved, which is the behavior expected from an unweighted descent combined with a target-aware perturbation.}

\begin{table}[t]
\centering
\caption{\rev{Head/medium/tail and overall accuracy (\%) on CIFAR-100 at the 45\% budget ($\gamma=20$, $\alpha=0.1$; 5 seeds). Overall accuracy equals the class-count-weighted mean of the three groups.}}
\label{tab:per_class_groups}
\setlength{\tabcolsep}{5pt}
\renewcommand{\arraystretch}{1.08}
\begin{tabular}{l|cccc}
\toprule
Method & Head & Medium & Tail & Overall \\
\midrule
\texttt{FairFAL} (SGD) & 44.78 & 27.02 & 16.32 & 29.24 \\
\texttt{FedSAM} & 46.16 & 28.61 & 17.82 & 30.73 \\
\texttt{Focal-SAM} & 45.62 & 29.15 & 18.54 & 30.98 \\
\rowcolor{tasamblue}
\texttt{FalOTS} & \textbf{46.32} & \textbf{29.86} & \textbf{20.04} & \textbf{31.95} \\
\bottomrule
\end{tabular}
\end{table}

\section{Limitations and Discussion}
\label{sec:limit_discuss}

\paragraph{Target specification and gradient estimation.}
\texttt{FalOTS} employs a predefined target class prior to guide local optimization. This prior should represent the intended evaluation objective; for instance, a uniform prior assigns equal significance to each class. Its behavior under target-prior misspecification remains to be studied. The population target-gradient identity, as outlined in Proposition~\ref{prop:target-gradient}, holds true under the label-shift and support-overlap conditions specified in Assumption~\ref{ass:labelshift}, along with the stated regularity conditions. Active acquisition may affect within-class distributions, which means that prior weighting can provide a target-informed training signal without necessarily recovering the precise target-risk gradient. Additionally, the population identity does not guarantee the finite-batch unbiasedness of the self-normalized gradient used in local training, and weighting alone cannot retrieve gradient information for classes that are absent from the global labeled set. These factors highlight the need for further exploration into the interplay between target-aware optimization and acquisition strategies that enhance class coverage.

% \paragraph{Scope of the theoretical guarantees.}
% Our geometric analysis characterizes the correction's optimality within the subspace orthogonal to the empirical gradient. The comparison with SAM provides sufficient conditions for a favorable one-step target-risk change, rather than an unconditional improvement at every update. The within-phase convergence analysis in Appendix~\ref{sec} establishes empirical stationarity under its stated assumptions and fixed labeled data. It does not characterize the complete interaction between successive acquisition phases and local optimization. Extending this analysis to evolving labeled distributions would further clarify how acquisition and optimization jointly influence the final global model.

\paragraph{Computational considerations.}
The target-aware correction necessitates an extra gradient evaluation compared to standard SAM or \texttt{FedSAM} as discussed in Sec. \ref{sec:comparison}, along with class-count communication at acquisition boundaries. The practical trade-offs vary based on model size, client resources, and the respective costs of annotation, training, and communication. Our proposed method assists in minimizing communication rounds when communication is costly during practical deployment. \rev{The forward pass of the two unperturbed gradients can be shared, so the overhead is one backward pass per local step, and the accuracy advantage over \texttt{FedSAM} persists under equal gradient evaluations and equal wall-clock (Appx.~\ref{sec:equal_compute_appx}).}

% \paragraph{Empirical scope.}
% Our experiments evaluate \texttt{FalOTS} on image-classification benchmarks under the considered imbalance and federated learning settings. These results support its use as a local optimizer within FAL, while broader applicability to other modalities, architectures, and deployment conditions remains to be evaluated. Because acquisition determines which examples become available for training, further studying its interaction with the target-aware correction may also identify settings in which the two components are most complementary.